\documentclass{article}
\usepackage[T1]{fontenc}
\usepackage{microtype,graphicx,booktabs,tabularx,array,amsmath,amssymb}
\usepackage{tikz}
\usetikzlibrary{arrows.meta,calc,positioning}
\usepackage[hyperfootnotes=false,bookmarksnumbered=true]{hyperref}
\let\surveycontentsline\addcontentsline
\usepackage[preprint]{icml2026}
\usepackage{flushend}
\let\addcontentsline\surveycontentsline
\definecolor{ink}{HTML}{1B2D40}
\definecolor{navy}{HTML}{174E76}
\definecolor{burnt}{HTML}{AD411A}
\definecolor{slate}{HTML}{47586A}
\definecolor{rulegray}{HTML}{A6B2BB}
\definecolor{gridgray}{HTML}{D4DCE2}
\definecolor{mist}{HTML}{EDF3F7}
\definecolor{warm}{HTML}{F9ECE3}
\newcommand{\plotfont}{\sffamily\fontsize{9}{10.5}\selectfont}
\newcommand{\plottitle}{\sffamily\bfseries\fontsize{9}{10.5}\selectfont}
\tikzset{
  paper/.style={x=1pt,y=1pt,font=\plotfont,text=ink,line width=0.55pt,
    line cap=round,line join=round,inner sep=0pt,outer sep=0pt},
  leftlabel/.style={anchor=west,font=\plottitle},
  chartarr/.style={-{Stealth[length=3pt,width=3pt]},draw=slate,line width=0.7pt}
}
\hypersetup{pdftitle={Looped Transformers: From Parameter Efficiency to Inference-Time Scaling},
  pdfsubject={Parameter sharing, depth generalization, and adaptive computation in looped Transformers},
  colorlinks=true,citecolor=navy,linkcolor=navy,urlcolor=navy}
\icmltitlerunning{Looped Transformers: From Parameter Efficiency to Inference-Time Scaling}
\newcommand{\catalog}{https://github.com/Mrkkew/Awesome-Loop-Transformers}
\makeatletter
\newcommand{\surveyNotice}{%
  \begingroup
    \let\thefootnote\relax
    \footnotetext{\Notice@String}%
  \endgroup
  \global\icml@noticeprintedtrue
}
\makeatother
\newcommand{\mathglyph}[2]{%
  #2}
\newcommand{\Summation}{\mathop{\mathglyph{2211}{\sum}}\displaylimits}
\newcommand{\ProductOp}{\mathop{\mathglyph{220F}{\prod}}\displaylimits}
\newcommand{\openRound}{\mathopen{\mathglyph{0028}{\big(}}}
\newcommand{\closeRound}{\mathclose{\mathglyph{0029}{\big)}}}
\newcommand{\openTall}{\mathopen{\mathglyph{0028}{\bigg(}}}
\newcommand{\closeTall}{\mathclose{\mathglyph{0029}{\bigg)}}}
\newcommand{\openSquare}{\mathopen{\mathglyph{005B}{\big[}}}
\newcommand{\closeSquare}{\mathclose{\mathglyph{005D}{\big]}}}
\newcommand{\openNorm}{\mathopen{\mathglyph{2016}{\Bigg\lVert}}}
\newcommand{\closeNorm}{\mathclose{\mathglyph{2016}{\Bigg\rVert}}}
\newcommand{\absBar}{\mathord{\mathglyph{007C}{\big|}}}
\newcommand{\comparisonlayout}[1][1.20]{%
  \centering\small
  \setlength{\tabcolsep}{4pt}%
  \renewcommand{\arraystretch}{#1}}
\newcolumntype{Y}{>{\raggedright\arraybackslash}X}
\newcolumntype{L}[1]{>{\raggedright\arraybackslash}p{#1}}
\begin{document}
\raggedbottom
\brokenpenalty=10000
\clubpenalty=500
\widowpenalty=10000
\setlength{\dbltextfloatsep}{24pt}
\onecolumn
\pdfbookmark[1]{Abstract}{surveyabstract}
\icmltitle{Looped Transformers:\texorpdfstring{\\}{ }From Parameter Efficiency to Inference-Time Scaling}
\surveyNotice
\begin{icmlauthorlist}
  {\large\icmlauthor{Yulin Li}{}}\\[3pt]
  Innovation Research Institute, Sangfor Technologies Inc.\\[4pt]
  {\small\href{\catalog}{\catalog}}
\end{icmlauthorlist}
\vspace{0.01in}

\begin{center}
\begin{minipage}{0.86\textwidth}
  \fontsize{11}{14.25}\selectfont
  \renewenvironment{abstract}{%
    \centerline{\large\bfseries Abstract}%
    \vskip 3pt
    \setlength{\leftskip}{20pt}\setlength{\rightskip}{20pt}%
    \noindent\ignorespaces
  }{\par\vskip 0.12in}
  \begin{abstract}
Looped Transformers decouple computational depth from parameter count by repeatedly applying the same block of layers. Early work on machine translation used this flexibility to build smaller models and to vary the number of passes per token. Recent work on inference-time scaling asks whether additional passes allow a trained model to solve harder problems. To understand when extra computation helps, this paper examines how architecture and training shape what a model learns to do on each pass. Drawing on evidence from language modeling, computer vision, multimodal reasoning, and embodied control, we distinguish two uses of intermediate results. When a model composes operations, the result of one step may be essential to the next yet reveal little about the final answer. During iterative refinement, each step revises an estimate of the answer itself. This distinction helps explain why supervising every pass against the final target can aid refinement but hinder generalization to longer chains of operations. On tasks that involve both processes, we show how to test for generalization by varying chain length independently of the number of passes.
\end{abstract}
\end{minipage}
\end{center}
\vspace{0.06in}
\noindent\begin{minipage}{\textwidth}
    \captionsetup{type=figure}
    \centering
    \resizebox{\linewidth}{!}{%
\begin{tikzpicture}[paper,y=1.13pt]
  \node[leftlabel] at (0,118) {Design};
  \node[font=\plottitle] at (224,118) {Layers in execution order};
  \node[font=\plottitle,align=center] at (376,118) {Distinct layers};
  \node[font=\plottitle] at (439,118) {Layers run};
  \draw[slate] (0,108) -- (466,108);
  \foreach \row/\height/\length/\depth in {a/95/12/12,b/71/12/12,c/46/4/4,d/28/8/8,e/10/12/12}{
    \foreach \j in {1,...,12}{
      \pgfmathsetmacro{\leftcell}{111+(\j-1)*18.5+4*int((\j-1)/4)}
      \pgfmathtruncatemacro{\idx}{mod(\j-1,4)+1}
      \ifnum\j>\length
        \draw[slate!67,line width=0.8pt] (\leftcell+5,\height) -- ++(6,0);
      \else
        \ifnum\height=95
          \draw[slate,fill=white] (\leftcell,\height-7) rectangle ++(16,14);
          \node at (\leftcell+8,\height) {\j};
        \else
          \draw[navy,fill=navy!11] (\leftcell,\height-7) rectangle ++(16,14);
          \node[text=navy,font=\plottitle] at (\leftcell+8,\height) {\idx};
        \fi
      \fi
    }
    \node at (439,\height) {\depth};
  }
  \foreach \x in {111,189,267}{
    \draw[navy,line width=1.1pt] (\x,80) -- ++(71.5,0);
  }
  \foreach \x/\y in {185/46,263/28,341/10}{
    \draw[burnt,line width=1.65pt] (\x,\y-6.5) -- ++(0,13);
  }
  \foreach \h in {83,59} \draw[gridgray] (0,\h)--(466,\h);
  \node[leftlabel] at (0,95) {(a) Untied stack};
  \node[leftlabel] at (0,71) {(b) Fixed loop};
  \node[leftlabel] at (0,46) {(c) Adaptive};
  \node[leftlabel] at (14,34) {loop};
  \foreach \tok/\h in {1/46,2/28,3/10}
    \node[anchor=east,text=slate] at (103,\h) {Token \tok};
  \node at (376,95) {12};
  \foreach \h in {71,46,28,10}
    \node at (376,\h) {4};
  \draw[slate] (0,0)--(466,0);
\end{tikzpicture}
}
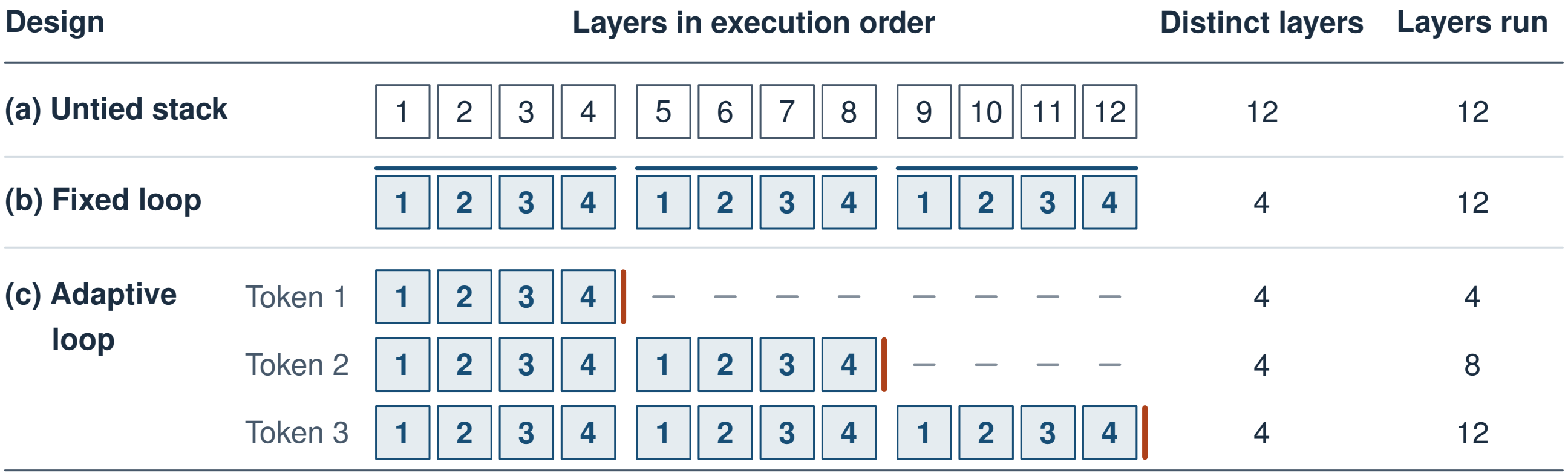
    \caption{\textbf{Parameter sharing and computational depth.}
    Each tile represents one layer evaluation. Within a design, repeated numbers denote shared weights.
    (a) A conventional stack uses twelve distinct layers. (b) Three passes through four layers give the same depth.
    (c) Each token uses one, two, or three passes. A vertical bar marks its final update and readout, and dashes mark skipped layers.
    Input and output layers are omitted.}
    \label{fig:depth}
  \end{minipage}

\clearpage
\pdfbookmark[1]{Contents}{surveycontents}
\begingroup
  \hypersetup{linktoc=all}
  \setlength{\parskip}{0pt}
  \fontsize{10}{17.5}\selectfont
  \tableofcontents
\endgroup
\twocolumn
\section{Introduction}\label{sec:01}
\begin{figure*}[!p]
  \centering
  \resizebox{\linewidth}{!}{%
\begin{tikzpicture}[paper,y=-1pt,
  taxlabel/.style={anchor=base west,text height=6.3pt,text depth=1.8pt},
  taxbranch/.style={font=\sffamily\bfseries\fontsize{9}{10}\selectfont},
  taxwork/.style={font=\plotfont}]
  \hypersetup{citecolor=ink}
  \definecolor{mechanism}{HTML}{5A4986}
  \definecolor{application}{HTML}{196357}
  \definecolor{inference}{HTML}{91451F}
  \def\rowstep{13.45}
  \def\branchgap{2.5}
  \def\familygap{8}
  \def\rowtop{21.5}
  \def\trunk{16.5}
  \def\studyx{293}
  \newcommand{\Work}[2]{\hyperlink{cite.#1}{\textcolor{ink}{#2}}}
  \newcommand{\StudySep}{\kern3.25pt\raisebox{1.8pt}{%
    \textcolor{slate!67!white}{\rule{1.25pt}{1.25pt}}}\kern3.3pt}
  \newcommand{\Byline}[2]{{\fontsize{8.35}{9}\selectfont #1\,%
    {\fontsize{7.6}{8}\selectfont (#2 et al.)}}}
  \newcommand{\CheckWidth}[2]{%
    \sbox0{#2}\ifdim\wd0>#1pt%
      \PackageWarning{taxonomy}{Column wider than #1pt at line \the\inputlineno: \the\wd0}%
    \fi\usebox0}
  \newcommand{\Family}[4]{%
    \colorlet{tone}{#1}
    \pgfmathsetmacro{\midfamily}{\rowtop+(#2*\rowstep+(#3-1)*\branchgap)/2}
    \draw[rulegray,line width=.65pt] (3,\trunk) |- (9,\midfamily);
    \let\trunk\midfamily
    \path[fill=tone!11,rounded corners=1.4pt]
      (9,\midfamily-17) rectangle (79,\midfamily+17);
    \path[fill=tone] (9,\midfamily-17) rectangle (10.6,\midfamily+17);
    \node[align=center,font=\plottitle,text=tone] at (44.6,\midfamily) {#4};
    \draw[tone!65,line width=.65pt] (79,\midfamily) -- (84,\midfamily);}
  \newcommand{\Branch}[2]{%
    \pgfmathsetmacro{\midbranch}{\rowtop+#1*\rowstep/2}
    \draw[tone!65,line width=.65pt] (84,\midfamily) |- (90,\midbranch);
    \node[align=center,taxbranch,text=tone,fill=tone!6,minimum width=61pt,
      minimum height=17pt,inner ysep=2.2pt,rounded corners=1pt]
      at (120.5,\midbranch) {#2};
    \draw[tone!65,line width=.6pt] (151,\midbranch) -- (157,\midbranch)
      (157,\rowtop+\rowstep/2) -- (157,\rowtop+#1*\rowstep-\rowstep/2);}
  \newcommand{\Topic}[3]{%
    \pgfmathsetmacro{\midrow}{\rowtop+\rowstep/2}
    \draw[tone!65,line width=.6pt] (157,\midrow) -- (162,\midrow);
    \node[taxlabel] at (166,\midrow+2.35) {\CheckWidth{99}{\hyperlink{subsection.#1}{\textcolor{ink}{#2}}}};
    \node[taxlabel,taxwork] at (\studyx,\midrow+2.35) {\CheckWidth{192}{#3}};
    \node[taxlabel,taxwork,anchor=base] at (276,\midrow+2.35)
      {\hyperlink{subsection.#1}{\textcolor{tone}{#1}}};
    \pgfmathsetmacro{\rowtop}{\rowtop+\rowstep}}
  \newcommand{\NextBranch}{%
    \draw[tone!21,line width=.42pt] (166,\rowtop+\branchgap/2) -- (487,\rowtop+\branchgap/2);
    \pgfmathsetmacro{\rowtop}{\rowtop+\branchgap}}
  \newcommand{\NextFamily}{%
    \draw[rulegray,line width=.48pt] (10,\rowtop+\familygap/2) -- (487,\rowtop+\familygap/2);
    \pgfmathsetmacro{\rowtop}{\rowtop+\familygap}}

  \begin{scope}[every node/.append style={taxlabel,taxbranch}]
    \node[anchor=base] at (44,8.5) {Research area};
    \node[anchor=base] at (120.5,8.5) {Subarea};
    \node at (166,8.5) {Topic};
    \node[anchor=base] at (276,8.5) {Sec.};
    \node at (\studyx,8.5) {Representative models and studies};
  \end{scope}
  \draw[ink,line width=.55pt] (0,\trunk) -- (487,\trunk);

  \Family{navy}{8}{3}{Model design\\and training}
  \Branch{2}{Parameter\\sharing}
  \Topic{2.3}{Tied layer weights}
    {\Work{p180705353}{Recurrent stacking}\StudySep{}\Work{p190911942}{ALBERT}}
  \Topic{3.1}{Shared experts}
    {\Work{p240516039}{MoEUT}\StudySep{}\Work{p260918176}{MoRE}\StudySep{}\Work{p261213385}{MiMiMo}}
  \NextBranch
  \Branch{2}{Information\\flow}
  \Topic{3.2}{Input and state access}
    {\Work{p250205171}{Huginn}\StudySep{}\Work{p260121582}{Dreamer}\StudySep{}\Work{p261011570}{InfiLoop}}
  \Topic{3.2}{Depth signals}
    {\Work{p180703819}{Universal Transformer}\StudySep{}\Work{p260211451}{LoopFormer}}
  \NextBranch
  \Branch{4}{Training}
  \Topic{3.3}{Adapting checkpoints}
    {\citet{p241020672}\StudySep{}\citet{p251107384}}
  \Topic{3.3}{Gradient truncation}
    {\citet{p261028871}\StudySep{}\citet{p261026030}}
  \Topic{3.4}{Credit assignment}
    {\Work{p260210520}{RLTT}\StudySep{}\Work{p260319714}{LoopRPT}\StudySep{}\Work{p261010623}{LoopOPD}}
  \Topic{3.6}{Scaling at fixed compute}
    {\Work{p260901343}{SMELT}\StudySep{}\citet{p261134276}}
  \NextFamily

  \Family{mechanism}{8}{3}{Computation\\across passes}
  \Branch{3}{Capabilities}
  \Topic{4.1}{Expressive power}
    {\citet{p250303961}\StudySep{}\citet{p261212433}}
  \Topic{4.2}{In-context learning}
    {\citet{p231112424}\StudySep{}\citet{p241008292}}
  \Topic{4.4}{Length generalization}
    {\citet{p240915647}\StudySep{}\citet{p261129171}}
  \NextBranch
  \Branch{3}{Composition}
  \Topic{4.5}{Graph traversal}
    {\citet{p261024135}}
  \Topic{5.2}{Two-hop retrieval}
    {\Work{p261121921}{Baton}\StudySep{}\citet{p261034639}}
  \Topic{6.4}{Relative rotations}
    {\citet{p261210865}}
  \NextBranch
  \Branch{2}{Refinement}
  \Topic{6.3}{Segmentation masks}
    {\Work{p261129180}{loopxDINO}}
  \Topic{6.4}{Camera pose estimation}
    {\Work{p260530215}{D\'ej\`aView}\StudySep{}\Work{p261212494}{LoFT}}
  \NextFamily

  \Family{application}{14}{5}{Applications}
  \Branch{5}{Language}
  \Topic{5.1}{Document retrieval}
    {\Work{p261207682}{Loop2Vec}}
  \Topic{5.1}{Recommendation}
    {\Work{p261034157}{LoopGR}}
  \Topic{5.3}{Mathematical reasoning}
    {\Work{p251025741}{Ouro}\StudySep{}\Work{p260936636}{BaseLoop}}
  \Topic{5.5}{Code generation}
    {\Work{ploopcoder2026}{LoopCoder}\StudySep{}\Work{p260618023}{LoopCoder-v2}}
  \Topic{5.6}{Tool use}
    {\citet{p260818171}\StudySep{}\Work{p261213385}{MiMiMo}}
  \NextBranch
  \Branch{3}{Vision}
  \Topic{6.1}{Image encoding}
    {\Work{p211105297}{SReT}\StudySep{}\Work{p260510661}{bViT}\StudySep{}\Work{p260700774}{SoftMoR}}
  \Topic{6.2}{Visual reasoning}
    {\Work{p260202156}{LoopViT}\StudySep{}\Work{p261128575}{LoopSight}}
  \Topic{6.5}{Image generation}
    {\Work{p260940305}{Looped-DiT}\StudySep{}\Work{p260409168}{ELT}\StudySep{}\Work{p261017877}{LoopREG}\StudySep{}\Work{p261209152}{LoopHR}}
  \NextBranch
  \Branch{2}{Multimodal\\and audio}
  \Topic{7.1}{Vision and language}
    {\Work{p261030824}{LoopLook}\StudySep{}\Work{p260938426}{LoopVL}\StudySep{}\Work{p261008830}{MoR-MLLM}}
  \Topic{7.2}{Speech and audio}
    {\Work{zhao2020ust}{UST}\StudySep{}\Work{p260604678}{LARM}\StudySep{}\Work{p261006949}{AdaLoop}}
  \NextBranch
  \Branch{2}{Embodied\\control}
  \Topic{7.3}{Action prediction}
    {\Work{p260207845}{RD-VLA}\StudySep{}\Work{p261139287}{VeloLoop}\StudySep{}\Work{p261206316}{LoopDrive}}
  \Topic{7.3}{World action models}
    {\Work{p261125595}{\Byline{LoopedWAM}{Dao}}\StudySep{}\Work{p261136219}{\Byline{Looped-WAM}{Yang}}}
  \NextBranch
  \Branch{2}{Scientific\\models}
  \Topic{7.4}{Molecular sequences}
    {\Work{p261026747}{recAMPLIFY}\StudySep{}\Work{p261013106}{Eco-RNA}}
  \Topic{7.4}{MRI reconstruction}
    {\Work{p261114947}{LoopMR}}
  \NextFamily

  \Family{inference}{10}{4}{Inference-time\\scaling}
  \Branch{3}{Depth\\selection}
  \Topic{3.4}{Learned halting}
    {\Work{p251025741}{Ouro}\StudySep{}\citet{p260720519}}
  \Topic{3.5}{Per-token depth}
    {\Work{p180703819}{Universal Transformer}\StudySep{}\Work{p250710524}{Mixture-of-Recursions}}
  \Topic{5.4}{Depth vs. token count}
    {\citet{p260935748}\StudySep{}\citet{p261011472}}
  \NextBranch
  \Branch{2}{Policy\\evaluation}
  \Topic{7.5}{Matched mean depth}
    {\Work{p261030824}{LoopLook on visual questions}}
  \Topic{8.2}{Routing overhead}
    {\Work{p261034639}{Ouro on two-hop questions}}
  \NextBranch
  \Branch{3}{Serving}
  \Topic{8.4}{KV cache compression}
    {\Work{p260715456}{Looped Latent Attention}\StudySep{}\Work{p261010381}{ResidualQuant}}
  \Topic{8.5}{Batch scheduling}
    {\Work{p260809444}{Continuous depth batching}\StudySep{}\Work{p261215467}{MixLoop}}
  \Topic{8.6}{Decoding strategies}
    {\Work{p251024824}{Parallel Loop Transformer}\StudySep{}\Work{p261130205}{PackLoop}}
  \NextBranch
  \Branch{2}{Reliability}
  \Topic{4.6}{Prediction stability}
    {\citet{p261019768}\StudySep{}\citet{p260921383}}
  \Topic{9.5}{Safety across exits}
    {\citet{p261015218}\StudySep{}\citet{p261010625}}
  \path (487,\rowtop);
\end{tikzpicture}%
}
  \caption{\textbf{A taxonomy of looped Transformer research.}
  We group studies by research question, so some appear in several branches.
  Section numbers link to the discussion of each topic.}
  \label{fig:overview}
\end{figure*}

In a conventional Transformer, each additional layer increases both computational depth and the number of parameters \citep{p170603762}. Early work on machine translation explored a way to increase depth while keeping the model small \citep{p180705353,p180703819}. By feeding the output of a block of layers back into the same block, a \emph{looped Transformer} can reuse its weights at successive depths. Each application of the block is a \emph{pass}. Three passes through a four-layer block, for example, give a computational depth of twelve layers with only four sets of weights (Figure~\ref{fig:depth}).

Sharing weights also allows the number of passes to vary within a sentence. The adaptive Universal Transformer learned to update some tokens for more passes than others \citep{p180703819}. In language models, this flexibility offers a way to scale computation at inference time. A model that generates a chain of thought spends more computation on a problem by writing out intermediate steps \citep{p220111903}. A looped model can also devote more computation to each step by running the shared block again before predicting the next token \citep{p250205171,p251025741}.

The challenge is to learn an update that remains useful as the number of passes grows. Training a model to predict an answer after a fixed number of passes gives it little incentive to improve that answer on the next pass. In translation and image segmentation, some looped models approach the accuracy of equally deep models with distinct weights but lose accuracy beyond their training depth \citep{p180705353,p261129180}. On some reasoning tasks, however, accuracy continues to improve over a wide range of depths \citep{p250205171,p260936636}. What accounts for this difference?

\subsection{What additional passes accomplish}

The role of an intermediate result varies with the task. In two-hop question answering, the first lookup may identify the entity to search for in the second \citep{p261121921,p261212433}. Using that entity to guide the next lookup lets a model \emph{compose} two relations and connect entities that the input never links directly. In image segmentation, the first pass may already yield a plausible outline of the object. Later passes can use that outline to direct attention as they \emph{refine} the boundary \citep{p261129180}.

\newpage
A single task can require both operations. Consider two cameras with no landmarks in common. If each shares landmarks with a third camera, we can estimate their relative orientation by composing two rotations \citep{p261210865}. Other paths between the same two views can yield different estimates. Reconciling them can improve accuracy \citep{p261212494}, as Figure~\ref{fig:map} illustrates.

The example suggests two tests of \emph{depth generalization}. Increasing the number of views needed to connect the cameras tests whether a model can compose longer chains of rotations \citep{p261210865}. Increasing the pass count on the same views tests whether more computation improves its estimate. A model can succeed on the second test without solving a longer problem \citep{p240915647}. If the pass count varies during training, even a test depth well above the mean may still lie within the training range \citep{p250205171}.

\subsection{Scope and contributions}

Previous surveys have examined how architecture, training, and inference interact \citep{p261135712}, compared models under different resource constraints \citep{azizi2026}, and assessed the evidence for reusable computation \citep{lu2026}. We organize the evidence around how models use intermediate results to compose operations and refine estimates (Figure~\ref{fig:overview}).

The distinction matters for training. We can compare an early segmentation mask directly with the target mask. Judging the first lookup by how well it predicts the answer, however, may penalize a model for retrieving the entity it needs for the next lookup. Sections~\ref{sec:02}--\ref{sec:04} examine how architecture and training shape intermediate states and how to test which operations the model has learned.

At inference time, the value of another pass also depends on the alternatives. A language model could generate another token \citep{p260935748}, an image generator could take another denoising step \citep{p260940305}, and a robot could act before the scene changes \citep{p260207845}. We compare how models use depth in these settings (Sections~\ref{sec:05}--\ref{sec:07}) and how to measure quality and cost over a complete task (Section~\ref{sec:08}).

In visual and textual question answering, we reanalyze published results to estimate the benefit of choosing a depth for each question under a fixed computational budget (Sections~\ref{sec:adaptation} and~\ref{sec:replay}). We conclude with open questions about how to learn reusable operations, allocate computation, and decide when to seek new evidence (Section~\ref{sec:09}).

\newpage
\section{Origins and Evolution}\label{sec:02}

Two machine translation studies released in July 2018 illustrate the different aims of early work on weight sharing \citep[Sec.~4.1]{azizi2026}. Recurrent stacking reduced model size by repeatedly applying one layer in the encoder and another in the decoder \citep{p180705353}. The adaptive Universal Transformer used the same principle to vary the computation devoted to each token, learning to stop updating some tokens while continuing to process others \citep{p180703819}.

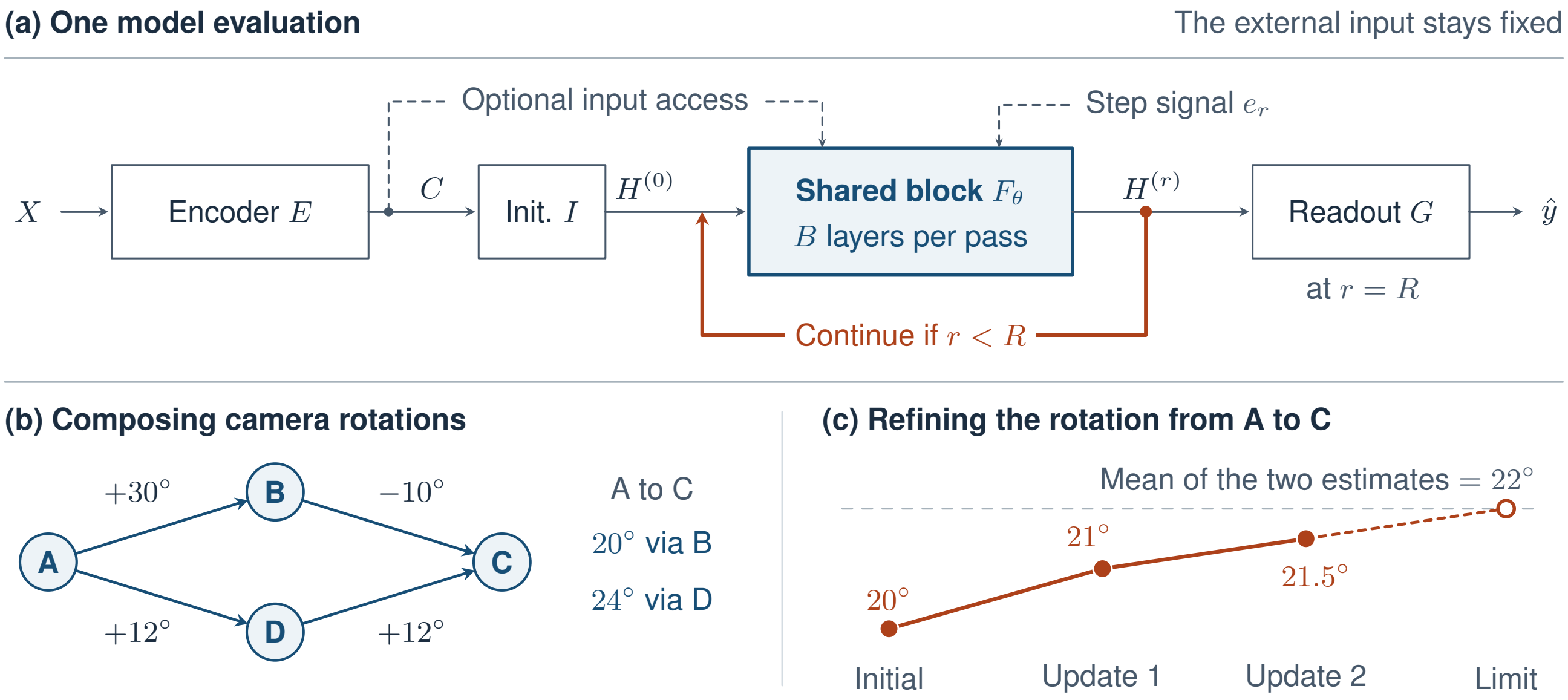
\begin{figure*}[t]
\centering
\resizebox{\linewidth}{!}{%
\begin{tikzpicture}[paper]
  \node[anchor=west,font=\plottitle] at (0,152) {(a) One model evaluation};
  \node[anchor=east,text=slate] at (467,152) {The external input stays fixed};
  \draw[rulegray] (0,142) -- (467,142);
  \node[text=ink] at (7,96) {$X$};
  \draw[chartarr] (17,96)--(31,96);
  \draw[slate] (32,82) rectangle (109,110);
  \node at (70.5,96) {Encoder $E$};
  \draw[chartarr] (109,96)--(141,96);
  \node at (128,103) {$C$};
  \fill[slate] (115,96) circle[radius=1.4pt];
  \draw[slate] (142,82) rectangle (180,110);
  \node at (161,96) {Init. $I$};
  \draw[chartarr] (180,96)--(222,96);
  \node at (192,104) {$H^{(0)}$};
  \filldraw[fill=mist,draw=navy,line width=1pt] (223,77) rectangle (320,115);
  \node[text=navy,font=\plottitle] at (271.5,102) {Shared block $F_\theta$};
  \node[text=navy] at (271.5,88) {$B$ layers per pass};
  \draw[slate,dash pattern=on 2.4pt off 1.9pt,-{Stealth[length=3pt]}]
    (115,96)--(115,129)--(245,129)--(245,115);
  \node[fill=white,inner xsep=4pt,text=slate] at (180,129) {Optional input access};
  \node[anchor=west,text=slate] at (324,128) {Step signal $e_r$};
  \draw[slate,dash pattern=on 2.4pt off 1.9pt,-{Stealth[length=3pt]}]
    (319,128)--(298,128)--(298,115);
  \draw[chartarr] (320,96)--(373,96);
  \node at (344,104) {$H^{(r)}$};
  \fill[burnt] (342,96) circle[radius=1.8pt];
  \draw[burnt,line width=1.1pt,-{Stealth[length=4pt,width=4pt]}]
    (342,96)--(342,59)--(209,59)--(209,96);
  \node[text=burnt,fill=white,inner xsep=3pt] at (271.5,59) {Continue if $r<R$};
  \draw[slate] (374,82) rectangle (439,110);
  \node at (406.5,96) {Readout $G$};
  \node[text=slate] at (407,73) {at $r=R$};
  \draw[chartarr] (439,96)--(455,96);
  \node at (463,96) {$\hat y$};

  \draw[rulegray] (0,45)--(467,45);
  \node[leftlabel] at (0,33) {(b) Composing camera rotations};
  \node[leftlabel] at (245,33) {(c) Refining the rotation from A to C};
  \draw[gridgray] (233,36)--(233,-46);
  \tikzset{camera/.style={circle,draw=navy,fill=mist,line width=.75pt,
                            minimum size=17pt,text=navy,font=\plottitle},
    stepedge/.style={draw=navy,line width=.82pt,-{Stealth[length=3.8pt,width=4pt]}}}
  \node[camera] (a) at (13,-9) {A};
  \node[camera] (b) at (81,12) {B};
  \node[camera] (d) at (81,-30) {D};
  \node[camera] (c) at (149,-9) {C};
  \draw[stepedge] (a)--(b);
  \draw[stepedge] (b)--(c);
  \draw[stepedge] (a)--(d);
  \draw[stepedge] (d)--(c);
  \node at (40,12) {$+30^\circ$};
  \node at (122,12) {$-10^\circ$};
  \node at (40,-30) {$+12^\circ$};
  \node at (122,-30) {$+12^\circ$};
  \node[text=slate] at (194,13) {A to C};
  \node[text=navy] at (194,-3) {$20^\circ$ via B};
  \node[text=navy] at (194,-20) {$24^\circ$ via D};
  \draw[rulegray,dashed] (251,7)--(459,7);
  \node[anchor=east,text=slate] at (459,16) {Mean of the two estimates $=22^\circ$};
  \draw[burnt,line width=1.15pt] (265,-29)--(329,-11)--(390,-2);
  \draw[burnt,dash pattern=on 2pt off 2pt,line width=.9pt] (390,-2)--(450,7);
  \foreach \x/\y/\anglevalue/\stepname in {265/-29/20/Initial,329/-11/21/Update 1,390/-2/21.5/Update 2}{
    \filldraw[fill=burnt,draw=white,line width=.55pt] (\x,\y) circle[radius=2.8pt];
    \node[text=slate] at (\x,-44) {\stepname};
  }
  \node[text=burnt] at (265,-20) {$20^\circ$};
  \node[text=burnt] at (325,-1) {$21^\circ$};
  \node[text=burnt] at (393,-13) {$21.5^\circ$};
  \draw[burnt,fill=white,line width=1pt] (450,7) circle[radius=2.45pt];
  \node[text=slate] at (450,-44) {Limit};
\end{tikzpicture}
}
\caption{\textbf{How one block can compose relations and refine an estimate.}
(a) The model applies the shared block $R$ times before readout. Dashed arrows mark optional inputs (Equation~\eqref{eq:transition}).
(b) Adding planar rotations along the paths through B and D gives two estimates of the rotation from A to C.
(c) Starting at $20^\circ$, each update moves halfway toward their mean of $22^\circ$. The angles and update rule are illustrative.}
\label{fig:map}
\end{figure*}

\begin{figure*}[t]
\centering
\resizebox{\linewidth}{!}{%
\begin{tikzpicture}[paper]
  \path[use as bounding box] (0,-1) rectangle (467,200);
  \foreach \i in {0,...,10}{
    \pgfmathtruncatemacro{\yr}{2016+\i}
    \draw[gridgray,line width=.4pt] (94+33.7*\i,3) -- (94+33.7*\i,184);
    \node[text=slate,font=\plottitle] at (94+33.7*\i,194) {\yr};
  }
  \foreach \y/\a/\b in {162/Sharing/parameters,116/Allocating/computation,70/Algorithmic/tasks,24/Beyond/language}{
    \node[leftlabel] at (0,\y+5) {\a};
    \node[leftlabel] at (0,\y-5) {\b};
    \draw[rulegray,line width=.65pt] (86,\y) -- (450,\y);
  }
  \newcommand{\markyear}[6][navy]{%
    \filldraw[draw=navy,fill=#1,line width=.85pt] (94+33.7*#2,#3) circle[radius=2.6pt];
    \node[fill=white,inner xsep=2pt,inner ysep=1.25pt] at (94+33.7*#2,#3+#4)
      {\hyperlink{cite.#5}{\textcolor{ink}{#6}}};}
  \markyear{2}{162}{11}{p180705353}{Recurrent stacking}
  \markyear{3}{162}{-11}{p190911942}{ALBERT}
  \markyear{8}{162}{11}{p241020672}{Low-rank corrections}
  \markyear{10}{162}{-11}{p261213385}{MiMiMo}
  \markyear[white]{0}{116}{11}{p160308983}{ACT}
  \markyear{2}{116}{-11}{p180703819}{Universal Transformer}
  \markyear[white]{5}{116}{11}{p210705407}{PonderNet}
  \markyear{9}{116}{11}{p250205171}{Huginn}
  \markyear{9}{116}{-11}{p251025741}{Ouro}
  \markyear[white]{5}{70}{-11}{p210604537}{Easy-to-hard transfer}
  \markyear{7}{70}{11}{p230113196}{Program execution}
  \markyear{8}{70}{-11}{p240915647}{Longer inputs}
  \markyear{10}{70}{11}{p261212889}{Operand selection}
  \markyear{4}{24}{11}{zhao2020ust}{UST (speech)}
  \markyear{5}{24}{-11}{p211105297}{SReT (vision)}
  \markyear{10}{24}{11}{p260207845}{RD-VLA}
  \markyear{10}{24}{-11}{p260940305}{Looped-DiT}
\end{tikzpicture}
}
\caption{\textbf{Selected milestones in recurrent computation.}
Open circles mark related work on recurrent networks, including Adaptive Computation Time (ACT), PonderNet, and transfer from easy to hard problems. Years indicate first public release, except for the Universal Speech Transformer (UST), shown by conference year.}
\label{fig:history}
\end{figure*}
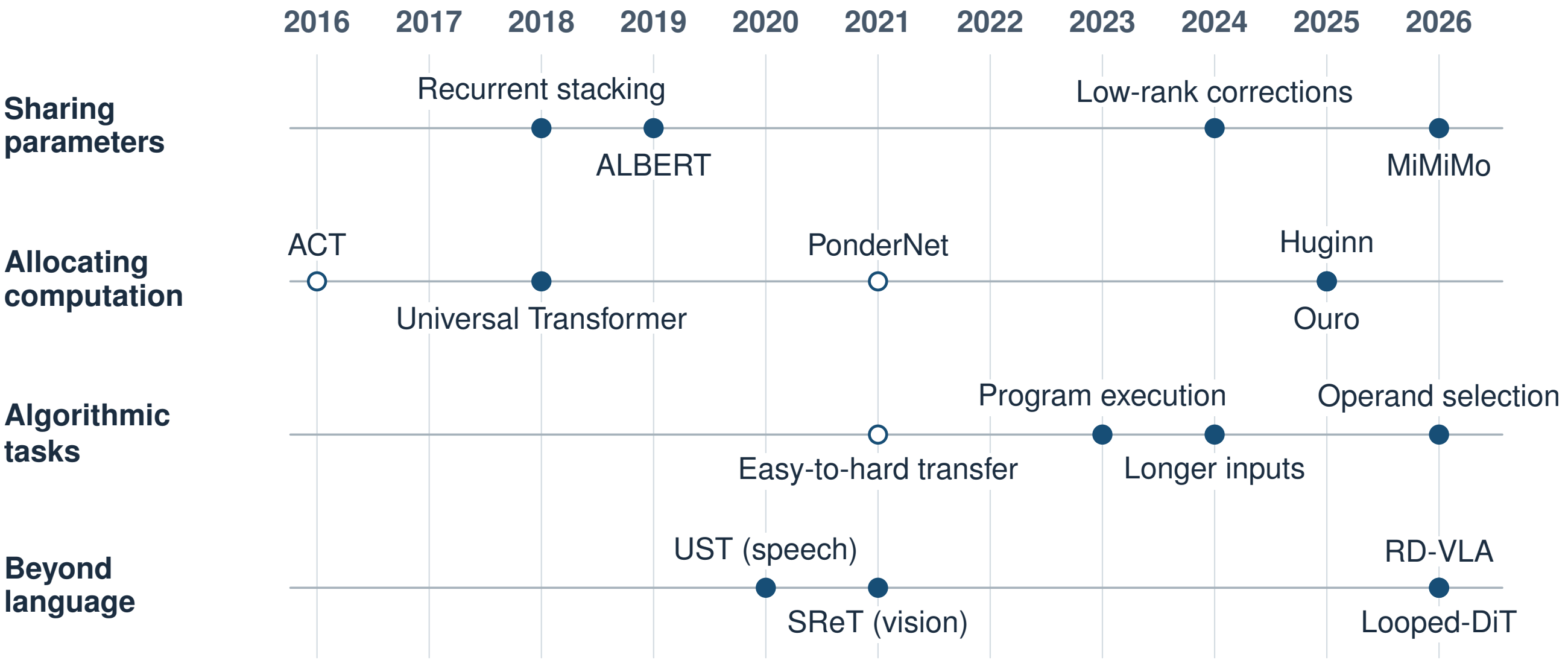

Weight sharing raises a further possibility. If each pass performs one step of an algorithm, additional passes could allow the model to solve problems that require more steps. We first describe how a pass updates the model state (Figure~\ref{fig:map}), then trace how research on model size, adaptive computation, and generalization developed in parallel (Figure~\ref{fig:history}).

\subsection{Recurrent computation and effective depth}\label{sec:notation}

Within one evaluation, a looped Transformer updates its state repeatedly while the external input $X$ stays fixed. The input might be a prefix of tokens, a set of image patches, or a noisy sample and its conditioning information at one diffusion step. The state can occupy the input positions or a separate set of \emph{latent slots} for intermediate results.

For a fully shared block with deterministic initialization, we adapt the notation of \citet[App.~A.1]{p261135712} and write
\begin{equation}
\begin{aligned}
 C       &= E(X), \qquad H^{(0)} = I(C),\\
 H^{(r)} &= F_\theta\openRound H^{(r-1)}, C, e_r\closeRound , \quad 1\leq r\leq R,\\
 \hat y  &= G\openRound H^{(R)}\closeRound .
\end{aligned}
\label{eq:transition}
\end{equation}
The encoder $E$ constructs a fixed representation $C$ of the input, from which $I$ initializes the state. At pass $r$, the shared block $F_\theta$ updates that state using the same parameters $\theta$ as on every other pass. The state $H^{(r)}$ may include a separate memory for a provisional answer. After $R$ passes, $G$ maps the final state to a prediction.

The shared block can still distinguish one pass from another if it receives a signal $e_r$ encoding the pass index, as in the Universal Transformer \citep{p180703819}. If $e_r$ specifies the requested depth $R$ as well, short and long runs can differ from the first update. Access to the input is a separate design choice. Huginn supplies the encoded input $C$ on every pass and allows the initial state to be random \citep{p250205171}.

A block that cannot revisit $C$ must retain any information it will need from the input. With continued access to $C$, it can instead devote more of its state to a partial solution. In Figure~\ref{fig:map}b, for instance, two paths give different estimates of the same rotation. The block can consult both paths on each pass as it refines the estimate stored in its state (Figure~\ref{fig:map}c).

For partial sharing, write $F_{\theta,\phi_r}$ with shared weights $\theta$ and pass-specific weights $\phi_r$. If each pass has its own adapter, running beyond the last assigned pass requires a rule for reusing or extending the adapters \citep[Sec.~2.3]{lu2026}.

\paragraph{Parameter sharing and computational cost.}
Following \citet{azizi2026}, let $P$ and $Q$ count the unshared layers before and after a block of $B$ distinct layers. If every position executes $R$ passes through that block, the number of distinct layers $L$ and the executed depth $D$ are
\begin{equation}
 L=P+B+Q,\qquad D=P+BR+Q .
 \label{eq:counts}
\end{equation}
With variable depth, a model may have to keep updating a position after predicting its token because later positions need keys and values from a deeper pass (Section~\ref{sec:cache-readout}). Let $E_i$ denote the pass used for prediction at position $i$, or the last contributing pass if the prediction combines several states. We count all passes executed at that position in $R_i$, including those needed by other positions. For consecutive updates starting at pass one, $E_i\leq R_i$.

Suppose each outside layer runs once per position and each active pass visits all $B$ layers. Position $i$ then executes $D_i=P+BR_i+Q$ layers. Across $n$ positions the total number of position--layer evaluations is
\begin{equation}
 W=n(P+Q)+B\Summation_{i=1}^{n}R_i.
 \label{eq:active-depth}
\end{equation}
In Figure~\ref{fig:depth}c, three tokens take one, two, and three passes through four layers ($P=Q=0$). Assigning two passes to every token would give the same total of $W=24$ evaluations. The two schedules differ, however, in the number of synchronous rounds they require (three versus two) and may also differ in the number of query--key pairs processed by attention.

Neither layer count in Equation~\eqref{eq:counts} fully describes the computation. If position $i$ attends to a deeper state elsewhere, its prediction can depend on a chain of operations longer than $D_i$. Similarly, the number of distinct layers $L$ is a poor proxy for storage when only part of a layer recurs or several layers share a bank of experts (Section~\ref{sec:03}).

\subsection{From recurrence in time to recurrence in depth}

The distinction between reading a new input and updating an existing state predates the Transformer. In a conventional recurrent encoder, each update processes the next word in the source sequence \citep{p14093215}. Adaptive Computation Time (ACT) allowed the network to update its state several times before moving on \citep{p160308983}. A learned halting rule determined when to advance, and a penalty discouraged unnecessary updates.

In a Transformer, repeated updates also let each position retrieve information from other positions \citep{p170603762}. The attention mask determines which positions are visible. Even with fixed projection matrices, the queries and keys change as the representations evolve, so the result of one lookup can guide the next.

The adaptive Universal Transformer retains a token's state when it stops updating that token, leaving the state available to other positions \citep{p180703819}. Freezing the state limits what they can retrieve, however. A token may already have enough information for its own prediction while still needing another update to supply information to a later token.

A learned stopping rule must balance the value of a later prediction against the cost of reaching it. PonderNet combines the expected prediction loss with a penalty for deviating from a prior distribution over stopping times \citep{p210705407}. Section~\ref{sec:03} examines how the choice of prior affects training.

\subsection{Sharing parameters under a storage constraint}

Table~\ref{tab:translation} reports BLEU scores for translation models that reuse one encoder layer and one decoder layer \citep{p180705353}. With this design, additional passes increase computational depth while the number of parameters in each stack stays fixed. Each row corresponds to a different training depth, and the pass counts apply separately to the encoder and decoder. Along the diagonal, increasing both training and test depth from one pass to six raises BLEU from 23.89 to 25.84. A Transformer with six distinct layers on each side scores 26.22.

\begin{table}[t]
\caption{English-to-Japanese translation on the Global Communication Plan corpus \citep[Fig.~3(1), AAAI version]{p180705353}. Bold scores give BLEU at the depth used for training. Each row holds the weights fixed.}
\label{tab:translation}
\comparisonlayout[1.24]
\begin{tabular*}{\linewidth}{@{\extracolsep{\fill}}lrrrr@{}}
\toprule
& \multicolumn{4}{c}{\textbf{Passes at test time}} \\
\cmidrule(l){2-5}
\textbf{Training passes} & \textbf{1} & \textbf{3} & \textbf{6} & \textbf{8} \\
\midrule
1 & \textbf{23.89} & 12.33 & 0.88 & 0.21 \\
3 & 11.32 & \textbf{25.02} & 22.63 & 20.03 \\
6 & 2.56 & 20.61 & \textbf{25.84} & 24.87 \\
\bottomrule
\end{tabular*}
\end{table}

Within a row, only the test depth changes. The model trained for one pass scores just 0.88 BLEU when run for six. Even the model trained for six passes falls to 24.87 at eight passes and 2.56 at one. Despite sharing weights, each model performs best at its training depth.

\paragraph{Which weights to share.}
The savings from sharing depend on which parts of a layer carry the most parameters. ALBERT factorized the embedding matrix and tested several ways of sharing the remaining weights across depth \citep[Table~4]{p190911942}. With 128-dimensional embeddings and distinct layers, ALBERT-base had 89 million parameters and a mean score of 81.6 across five benchmarks. Sharing attention alone saved 25 million parameters with little change in score (81.7). Sharing only the feedforward layers saved 51 million and reduced the score to 80.2. With both shared, the 12-million-parameter model scored 80.1.

ALBERT learns shared transformations from the outset. Introducing weight sharing into a pretrained model is harder because its layers may already serve distinct purposes. Relaxed Recursive Transformers preserve some of that specialization by adding depth-specific corrections to a shared matrix \citep{p241020672}. Sparse models can share experts while learning separate parameters to select and combine them \citep{p260918176,p261213385}. Section~\ref{sec:order} examines how these choices interact with the order in which the layers run.

\subsection{Learning a repeatable computation}

The translation results also raise a question about what the shared layers learn. For which tasks would repeating the same operation be enough to solve a longer problem? In a maze, a solver can start by marking the entrance and then mark every cell it can reach from a marked neighbor without crossing a wall. Reaching a more distant cell requires more rounds of the same update. \citet{p210604537} studied whether recurrent convolutional networks trained on easy instances could exploit such regularities to solve harder ones.

The operation can be as general as executing an instruction. In the construction of \citet{p230113196}, each pass reads the next instruction in a program and updates the machine state. A model trained on input--output examples must instead infer a procedure, and several procedures may agree on every training example yet diverge on harder inputs.

The model's intermediate states can help distinguish candidate procedures. \citet{p231112424} trained looped Transformers to predict function values from examples in a prompt. Some models continued to make stable predictions beyond the training depth. By fitting auxiliary predictors, or \emph{probes}, to the hidden states, the authors recovered quantities used in least-squares estimation. Several algorithms could produce those quantities. For a simpler linear-attention model, \citet{p241008292} identify conditions under which training yields a particular algorithm, a form of preconditioned gradient descent.

For discrete tasks, a candidate algorithm often makes predictions about individual steps. An addition algorithm specifies the carry at each step \citep{p240915647}, while an algorithm for evaluating arithmetic expressions specifies where to find the operands. The experiments in Section~\ref{sec:operands} direct attention to those positions and leave the model to compute the values \citep{p261212889}.

\subsection{Recurrent language models at inference time}

A language model can record a partial result in text or retain it in a hidden state \citep[Sec.~3.6]{azizi2026}. Generating a chain of thought adds tokens that later positions can read \citep{p220111903}. Coconut also advances to a new position, but passes the preceding hidden state directly to that position \citep{p241206769}. A looped block updates existing positions. Unless it caches earlier states, the block must preserve any information it still needs in the evolving representation or recover it from the input.

The choice of depth can fall to the user or to the model. Huginn samples the number of passes through a recurrent middle block during pretraining, then lets the user choose a depth at inference \citep{p250205171}. Ouro learns a distribution over \emph{exits}, the points at which the model can return a prediction \citep{p251025741}. Mixture-of-Recursions routes individual tokens through shared layers \citep{p250710524}. When tokens take different paths, the architecture must specify which versions of their keys and values remain visible to other tokens.

\subsection{Representations of intermediate results}

Whatever determines the depth, the model needs a way to pass intermediate results from one step to the next \citep{p250516782}. Three common choices are to reserve extra positions for these results, feed a distribution over tokens back to the same positions, or keep a working state separate from the current answer.

\paragraph{Additional sequence positions.}
Even identical filler tokens give a model distinct positions in which to store intermediate results. In experiments on two synthetic tasks, 3SUM and 2SUM-Transform, \citet{p240415758} found that the benefit varied with the training examples. On 3SUM, for instance, the advantage over answering immediately disappeared when the demonstrations showed the steps in sequence.

\paragraph{Feedback through the vocabulary.}
PonderLM keeps the tokens fixed and uses the next-token distribution to revise their input embeddings \citep[Eqs.~4--7 and footnote~1]{p250520674}. For probabilities $p_v$ and token embeddings $u_v$, the full-vocabulary feedback vector is $\Summation_v p_v u_v$. The main experiments restrict this sum to the 100 most probable tokens at each position and add the resulting vectors to the running input embeddings. Including the initial prediction, $s$ feedback steps require $s+1$ model calls.

If nearly all the probability mass lies on one token, the feedback vector approaches that token's embedding. Otherwise, redistributing mass among alternatives can change the update without changing the most likely token. The Baton models in Section~\ref{sec:composition} use this property to carry evidence about a candidate entity across lookups.

\paragraph{Latent state and answer refinement.}
In the Hierarchical Reasoning Model, a lower module updates its state several times before an upper module updates its own \citep{p250621734}. The Tiny Recursive Model (TRM) uses a single network for two distinct updates \citep{p251004871}. Given the problem and a provisional answer, the network first refines a latent state over several iterations. Only then does it use that state to revise the answer. This schedule lets the model preserve a prediction while computing a correction.

TRM implements the same schedule with either attention or a multilayer perceptron to mix information across positions. Only the attention-based variant is a looped Transformer.

\subsection{Depth beyond language}

In speech and vision, the positions that hold intermediate results may correspond to acoustic frames, image patches, or latent features. A speech encoder can stop updating some frames while it continues to process others \citep{zhao2020ust}. A vision encoder can keep every patch active but change which patches exchange information on each pass \citep{p211105297}. A third option is to move the computation to a smaller set of latent positions that can repeatedly consult the image \citep{p210303206}.

The information carried from one pass to the next can include features used to predict a grid \citep{p261128575} or an explicit estimate of camera pose \citep{p261212494}. In generation and control, several passes may precede a single change in the external input. A denoiser can revise its image and text representations before the sampler updates the noisy image \citep{p260940305}. A robot can revise a proposed action sequence before it moves \citep{p260207845}.

\subsection{Boundaries of the model family}\label{sec:boundary}

\paragraph{Partial weight sharing.}
We call a Transformer \emph{looped} when it repeatedly updates states at existing positions or latent slots while the external input stays fixed. At least part of the transformation must be shared across passes. Tying the input embeddings to the output classifier falls outside this definition because the two uses of the weights do not form a recurrent update.

\paragraph{Iteration across model evaluations.}
A model may generate a token, edit a sequence by inserting or deleting tokens \citep{p190511006}, or receive the result of a tool call. In each case the next evaluation begins with a changed input. Similarly, a diffusion sampler can change both the sample and the noise level. For $S$ denoiser evaluations with $R_s$ internal passes in evaluation $s$, the total is $\Summation_{s=1}^{S}R_s$. Two schedules with the same total can produce different outputs because only the sampler changes the noisy input.

\paragraph{Equilibrium models.}
A deep equilibrium model defines its output through a solution of $H^\star=F_\theta(H^\star,C)$ \citep{p190901377}. To find that solution, a numerical solver may combine residuals from earlier steps and evaluate the transition several times per iteration. In Equation~\eqref{eq:transition}, the last state in a prescribed sequence defines the prediction. A finite sequence can yield a useful answer before the state converges (Section~\ref{sec:freezing}).
\section{Designing and Training Looped Transformers}\label{sec:03}

The recurrence in Section~\ref{sec:02} specifies how a shared block updates its state. It leaves open which layers to repeat, what information to supply on each pass, and when to read out a prediction. Table~\ref{tab:repeated-operators} shows how existing models make these choices. We begin with the order of the layers, since even two models that execute the same layers equally often can compute different functions.

\begin{table*}[!t]
\caption{How looped Transformers share weights, update their states, and produce predictions.}
\label{tab:repeated-operators}
\comparisonlayout[1.11]
\setlength{\tabcolsep}{4.5pt}
\begin{tabularx}{\linewidth}{@{}L{.225\linewidth}L{.206\linewidth}YY@{}}
\toprule
\textbf{Model} & \textbf{Shared component} & \textbf{Inputs to each pass} & \textbf{Readout or stopping rule} \\
\midrule
\multicolumn{4}{@{}l}{\textit{Full and partial weight sharing}}\\
\addlinespace[2pt]
\textbf{Recurrent stacking}\par\citep{p180705353}
& One encoder layer and one decoder layer
& Token states and, for decoding, encoder outputs
& Fixed depth on each side \\
\addlinespace[3pt]
\textbf{ALBERT}\par\citep{p190911942}
& Entire encoder layer
& Bidirectional token states
& Fixed encoder depth \\
\addlinespace[3pt]
\textbf{Relaxed Recursive Transformers}\par\citep{p241020672}
& Base matrices with separate low-rank corrections
& States from the preceding adapted~layer
& Same depth as the original model \\
\addlinespace[3pt]
\textbf{MiMiMo}\par\citep{p261213385}
& Experts in 22 layers
& Token states after pass-specific attention and routing
& Two passes, then the unshared~layers \\
\midrule
\multicolumn{4}{@{}l}{\textit{Control of recurrent depth}}\\
\addlinespace[2pt]
\textbf{Universal Transformer}\par\citep{p180703819}
& Attention and transition
& Token states, positions, and step~index
& Fixed depth or a separate exit for each token \\
\addlinespace[3pt]
\textbf{Huginn}\par\citep{p250205171}
& Middle block
& Current state and fixed encoding of the input
& Final layers after a specified number of passes \\
\addlinespace[3pt]
\textbf{Ouro}\par\citep{p251025741}
& Language model stack
& Updated residual stream
& Fixed depth or a per-token gate \\
\addlinespace[3pt]
\textbf{Mixture-of-Recursions}\par\citep{p250710524}
& Stack for selected tokens
& Active states or all visible first-pass keys and values
& A single routing decision or one per pass \\
\addlinespace[3pt]
\textbf{LoopFormer}\par\citep{p260211451}
& Time-conditioned block
& State, normalized time, and step~size
& End of the chosen schedule \\
\midrule
\multicolumn{4}{@{}l}{\textit{Retention of intermediate results}}\\
\addlinespace[2pt]
\textbf{PonderLM}\par\citep{p250520674}
& Language model
& Input embeddings with accumulated feedback
& Next-token prediction after a fixed number of updates \\
\addlinespace[3pt]
\textbf{Dreamer}\par\citep{p260121582}
& Block with attention across~passes
& Context and earlier states of the same token
& Readout at a chosen depth \\
\addlinespace[3pt]
\textbf{TRM with attention}\par\citep{p251004871}
& Network for both updates
& Problem, working state, and current answer state
& Answer revision after several internal updates \\
\midrule
\multicolumn{4}{@{}l}{\textit{Task-specific refinement}}\\
\addlinespace[2pt]
\textbf{LoopSight}\par\citep{p261128575}
& Visual reasoning block
& Visual features and a memory of past~predictions
& Grid read from memory \\
\addlinespace[3pt]
\textbf{Looped-DiT}\par\citep{p260940305}
& Five denoiser blocks
& Image and text states at a fixed diffusion time
& Four passes before the final denoiser blocks \\
\addlinespace[3pt]
\textbf{LoopLook}\par\citep{p261030824}
& Visual layers
& Visual features conditioned on the~question
& Shared exit for all tokens, with per-token fusion \\
\addlinespace[3pt]
\textbf{RD-VLA}\par\citep{p260207845}
& Action prediction head
& Observation context and evolving action features
& Small change in predicted actions or a depth limit \\
\bottomrule
\end{tabularx}
\end{table*}

\subsection{Order of execution and parameter sharing}\label{sec:order}

Suppose layer $U$ retrieves candidate answers and layer $V$ compares them. In the terminology of \citet{takase2023}, a \emph{cycle} applies the layers in the order $U,V,U,V$, whereas a \emph{sequence} uses $U,U,V,V$. The cycle lets the first comparison guide the second search. In the sequence, both searches finish before the first comparison. Even for linear maps, the products $VUVU$ and $V^2U^2$ generally differ.

In English-to-German translation, neither order consistently yielded higher BLEU \citep[Table~1]{takase2023}. With six distinct layers per stack and twelve layer evaluations, the sequence narrowly outperformed the cycle (27.13 versus 27.04). At eighteen evaluations, the sequence scored 27.02 and the cycle 27.25. Each score averages three runs and seven test sets.

\paragraph{Selective weight sharing.}
The two schedules differed more sharply in the \mbox{MiMiMo} experiments on software engineering \citep[Fig.~3 and Table~E.1]{p261213385}. The pretrained mixture-of-experts (MoE) decoder has 47 layers numbered 0 through 46. Repeating layers 2 through 23 gives 69 layer evaluations in either order. After fine-tuning on 67 billion tokens of agent trajectories with full weight sharing, the model trained with the cyclic schedule achieved a validation loss of 0.560 and a DeepSWE pass rate of 38.9\%. Applying each layer twice in succession gave a loss of 0.587 and a pass rate of 22.7\%.

A second experiment held the cyclic order fixed and varied which parameters the two passes shared. After 87 billion tokens, the DeepSWE pass rate was 37.2\% with full sharing and 45.1\% with independent copies \citep[Sec.~3 and Table~E.1]{p261213385}. \mbox{MiMiMo} shared only the experts, giving each pass its own attention, routing, and normalization parameters. Its pass rate of 44.0\% recovered 6.8 of the 7.9 percentage points gained by duplicating the entire block.

Because experts account for 98\% of the parameters in the repeated layers, sharing them limited the increase in model size to 0.74\%, compared with 38\% for independent copies.

\paragraph{Routing through shared experts.}
How can two passes specialize if they share the same experts? The router selects the experts that process a token and determines how to combine their outputs. For a token with representation $h$ at pass $r$, the selected experts contribute
\begin{equation}
    M_r(h) = \Summation_{j\in S_r(h)} w_{rj}(h)\,f_j(h).
    \label{eq:expert-access}
\end{equation}
Here $S_r(h)$ indexes the selected experts $f_j$, and $w_{rj}(h)$ is the weight assigned to expert $j$. As $h$ evolves, even a shared router can select different experts. Comparing pass-specific routers on the same representation isolates the effect of changing the router itself.

The Sparse Universal Transformer extends routing to attention. Its attention experts use distinct query projections and share the key and value projections \citep{sut2023}. MoEUT also routes both attention and feedforward computation, grouping several layers into one recurrent unit \citep{p240516039}. In MoRE, adjacent layers draw on a common expert pool using separate routers and learned depth information \citep{p260918176}.

\subsection{Information available across passes}\label{sec:preserve}

\paragraph{Persistent access to the input.}
The information available at the start of each pass shapes both routing and attention. If a block can reread the input, it can recover details lost in earlier updates. In Huginn, a short stack called the \emph{prelude} computes the context $C$ in Equation~\eqref{eq:transition} once. A linear adapter combines $C$ with the current state on each pass, and a final stack, the \emph{coda}, transforms the result for prediction \citep{p250205171}.

A recurrent block between a prelude and a coda need not have repeated access to the input. To see why the distinction matters, consider two models with 112 layer evaluations, 28 distinct layers, about 730 million parameters, and 336 billion training tokens \citep[Table~2]{p261023036}. Repeating the full stack four times ($28\times4$) gives 20.8\% on MATH500. Repeating twelve middle layers eight times, with eight independent layers on either side ($8+12\times8+8$), gives 32.8\%. Both the placement of the recurrent block and the number of passes change.

With the $8+12\times8+8$ layout fixed, a second experiment varies only whether the block can reread the output of the prelude \citep[Table~3]{p261023036}. Restoring access on each pass raises HumanEval+ pass@1 from 28.66\% to 34.15\% but lowers MATH500 accuracy from 32.8\% to 29.2\%. The recurrent middle block still outperforms the repeated full stack on MATH500, even though rereading the input reduces accuracy on that task.

\paragraph{Access to earlier states.}
Rereading the input may recover a fact, but reconstructing an intermediate result can take several passes. Dreamer lets a token attend directly to its own earlier states, so a later query can select the state it needs \citep[Sec.~3.3]{p260121582}. Storing these states takes more memory as depth increases. Once the decoder finishes processing the token, it can release them while retaining the keys and values that later tokens need for causal attention.

To keep memory use independent of depth, InfiLoop stores a weighted average of past states, scoring each state as it arrives and discounting earlier contributions geometrically \citep[Sec.~3]{p261011570}. A vector and a scalar per position suffice to update the average exactly, at the cost of some flexibility. Once two states enter the average, each later pass discounts them by the same factor, fixing their relative weight before the next query arrives.

\paragraph{Depth and budget information.}
Without a step signal or pass-specific weights, a deterministic block produces the same update whenever it receives the same state and context. To make its behavior depend on which pass it is executing, the Universal Transformer encodes the step index separately from token position \citep{p180703819}. A pass-specific adapter can serve a similar purpose.

Some models also receive the planned depth. LoopFormer supplies a normalized time and a step size, and its training objective encourages short and long runs to agree on the final prediction \citep{p260211451}. A run planned for four passes can therefore differ from the first four passes of an eight-pass run. Comparing predictions at passes four and eight within the longer run measures the benefit of continuing. Comparing the final predictions of the two runs measures the effect of setting the budget in advance.

\subsection{Initializing and optimizing repeated layers}

\paragraph{Training depth and supervision.}
The \emph{forward horizon} specifies how many passes the model executes during training. For a given horizon, we can choose where to apply the loss and how far its gradient propagates through the recurrent state. We call the latter distance the \emph{backward horizon}. Even a loss applied only at the final pass can send gradients through every preceding pass.

Huginn varies the forward horizon by drawing the pass count as one plus a Poisson random variable with a lognormally distributed rate \citep{p250205171}. Short runs are common, but the distribution has a long tail. A test depth well above the mean may still be familiar to the model. At a fixed training budget, raising the mean also reduces the number of tokens the model can process.

\paragraph{Depth curricula.}
One way to limit this cost is to introduce variable depth late in training. In experiments on 200M-parameter models trained on 2.52 billion tokens, \citet{p261014252} use two passes for the first 67\% of training and then sample uniformly from one to 16 passes. Compared with uniform sampling throughout, this schedule reduces estimated training computation by 45.3\%. Mean negative log likelihood over evaluation depths 1 through 16 stays within 0.5\% of the baseline \citep[Fig.~2]{p261014252}.

For a service where most requests finish early, the average over all depths can obscure the most relevant differences. With the same switch at 67\%, starting with one pass gives a better first prediction than starting with two or four. From the third pass onward, the advantage shifts to the models that started with longer runs.

\paragraph{Adapting a pretrained stack.}
When training a looped model from scratch, we can choose the depth schedule from the outset. Adapting a pretrained stack also requires deciding how to combine layers that have already specialized. For matrices $W_1,\ldots,W_R$ of the same shape, the mean $\bar W$ minimizes $\Summation_r\|W_r-W\|_F^2$ over $W$. This criterion weights all directions equally, including those the inputs rarely activate. It also treats each error separately, although changing one layer changes the inputs to the next.

Relaxed Recursive Transformers combine a shared matrix with low-rank, depth-specific corrections \citep{p241020672}. One initialization truncates the singular value decomposition of $W_r-\bar W$ and stores the resulting low-rank approximation as a product $A_rD_r$. The effective matrix $\bar W+A_rD_r$ preserves the leading singular directions of the residual at the cost of storing a pair of factors for each layer.

The availability of low-rank corrections also changes which initialization works best. Among strictly tied variants of Gemma, TinyLlama, and Pythia, selecting layers at intervals through the original stack gave the best mean few-shot performance after further training on SlimPajama \citep[Sec.~3.4]{p241020672}. With low-rank corrections, initializing from the mean and approximating the residual could outperform layer selection. Adding corrections to the selected layers sometimes reduced accuracy.

\paragraph{Extending the depth of a pretrained model.}
To add depth while retaining the existing layers, \citet{p251107384} gradually increase the mean pass count during continued training. A training-free alternative scales the change in state at each pass \citep[Eq.~10]{p260523872}. For a frozen block $g$ applied $R$ times, a damped Euler update replaces $h\leftarrow g(h)$ with
\begin{equation}
   h\ \leftarrow\ h + \frac{g(h)-h}{R}.
   \label{eq:damped}
\end{equation}
If $g(h)-h$ stays constant, the $R$ updates together give exactly the result of applying $g$ once. In general, the residual changes at each step and the total displacement equals the mean of the $R$ residuals. Changing $R$ alters the first step and can affect every subsequent residual.

\paragraph{Gradient propagation across passes.}
During training, the cost of additional forward passes can be offset by shortening backpropagation. To see what this omits, consider a fixed sequence of differentiable updates with a terminal loss $\ell_R$ that depends on $\theta$ only through $H^{(R)}$. Assume $C$, $H^{(0)}$, and all $e_r$ are independent of $\theta$. For vectorized states, let $J_r=\partial H^{(r)}/\partial H^{(r-1)}$, and let $K_r$ be the derivative of $F_\theta$ with respect to $\theta$ at pass $r$ with the incoming state held fixed. The chain rule gives
\begin{equation}
 \nabla_{\theta}\ell_R=
 \Summation_{r=1}^R K_r^\top J_{r+1}^\top \cdots J_R^\top
 \nabla_{H^{(R)}}\ell_R .
 \label{eq:shared-gradient}
\end{equation}
Each term gives the contribution of one use of the shared weights. For $r=R$, the empty product of state Jacobians is the identity. Detaching the state before the last $k$ passes removes all terms with $r\le R-k$. The earlier passes still determine the state that enters the last $k$ passes, but gradients no longer propagate through those earlier updates. If a separate encoder produces $C$, the final passes can still train it through their direct access to $C$, as in Huginn's prelude \citep{p250205171}.

The discrepancy between the full gradient $g$ and its truncated counterpart $g_k$ can be large. \citet[Sec.~2 and Table~1]{p261028871} measures $\|g-g_k\|_2/\|g\|_2$ over all model parameters, one sequence at a time. For Ouro-1.4B with four forward passes and $k=2$, the median discrepancy is 0.81 over 16 held-out GSM8K sequences. The estimate comes from a terminal loss at a fixed checkpoint, whereas Ouro also supervises earlier predictions during training.

The effect of truncation on the trained model depends on how the computational savings are used. \citet[Fig.~10]{p261026030} study models with four or eight forward passes. At either depth, their fitted loss curves favor backpropagating through the last two passes and using part of the savings to train a larger model.

The authors also tested whether the savings could pay for more forward passes at fixed model size. If backpropagating through a pass costs twice as much as executing it, eight forward passes with gradients through the last two cost as much as four with full backpropagation. At the nominal 240M scale after 17.2 billion tokens, the four-pass model achieved a validation loss of 2.2642 nats per token, compared with 2.2778 for the eight-pass model. The four-pass schedule yielded lower loss in all five comparisons at matched model size, token count, and training FLOPs \citep[Table~6]{p261026030}. These constraints still allow differences in activation memory and inference cost.

\paragraph{Accumulation of residual updates.}
Sharing weights can also affect the scale of the state during the forward computation. Even small residual updates can accumulate rapidly if they point in similar directions. For increments $\delta_1,\ldots,\delta_R$ at one position,
\begin{equation}
 \openNorm \Summation_{r=1}^{R}\delta_r\closeNorm ^{2}
 = \Summation_{r=1}^{R}\lVert\delta_r\rVert^2
   +2\Summation_{r<s}\langle\delta_r,\delta_s\rangle.
 \label{eq:alignment}
\end{equation}
If the increments have norms bounded above and away from zero and the cross term is negligible relative to the sum of squared norms, the norm of the sum grows as $\sqrt{R}$. Even weak alignment can change this rate. For unit increments with mean pairwise inner product $\epsilon>0$, the squared norm is $R+\epsilon R(R-1)$. For fixed $\epsilon$, the quadratic term eventually dominates and the norm grows linearly with $R$.

At initialization, \citet{p260618524} observe positive alignment in a tied model and much weaker correlations in an untied counterpart. Their approach scales updates during training according to both the number of distinct layers and the number of repetitions. The damping in Equation~\eqref{eq:damped} instead rescales an update after training.

\paragraph{Local stability.}
The Jacobians that carry gradients backward also determine whether successive passes amplify or attenuate a small perturbation to the recurrent state.

Parcae controls how much of the preceding state enters the residual stream through a linear term with a negative diagonal matrix in continuous time \citep{p260412946}. Discretizing this term with positive step sizes gives multipliers $\exp(-a_j\Delta_j)$ with $a_j,\Delta_j>0$. Each multiplier lies between zero and one, so this path attenuates perturbations. The nonlinear Transformer layers can still amplify them enough to offset that effect.

STARS penalizes instability in the learned transition at sampled depths \citep{p260526733}. For a differentiable update shared across steps, a fixed point is locally attracting if every eigenvalue of the Jacobian there has modulus below one. Even near such a point, a perturbation can grow for several passes before decaying. STARS estimates the local dynamics with one power iteration using a Jacobian--vector product. A single iteration can miss directions of transient growth, and the sampled states may be far from a fixed point.

The effect on a prediction also depends on the readout. Let $J_{r\to R}=J_R\cdots J_{r+1}$, whose transpose appears in Equation~\eqref{eq:shared-gradient}. To first order, a perturbation $\Delta H$ at pass $r$ changes the terminal state by $J_{r\to R}\Delta H$ and the loss by the inner product of this vector with the terminal loss gradient. Even a small displacement can have a large effect along a direction to which the readout is sensitive. Conversely, a block that suppresses perturbations can erase an intermediate result needed to complete the computation.

\subsection{Intermediate supervision and learned halting}

A stable sequence of states can still yield poor early predictions if only the last pass receives supervision. To train several exits, one can assign a fixed weight to each loss or learn a gate that weights the losses during training and selects an exit at inference time.

\paragraph{Supervision at multiple depths.}
For a common target $y$, let $\ell_r$ denote the loss at pass $r$. With fixed nonnegative weights $a_r$ summing to one, the objective $\Summation_r a_r\ell_r$ supervises each exit for which $a_r>0$. Matching the predictions at two exits still leaves the model free to represent those predictions in different ways.

Suppose the readout uses only the direction $h/\|h\|_2$ of a nonzero state $h$. Doubling $h$ leaves the prediction unchanged but halves the relative size of a fixed residual update, so a later pass may have less influence on the prediction. \citet{p260624898} demonstrate this effect in pre-normalized residual networks without normalization between passes. They compare changes to the readout, norm penalties, and alternative state transitions.

\paragraph{Learning a distribution over exits.}
PonderNet and Ouro allow the training loss to depend on the probability of exiting at each pass \citep{p210705407,p251025741}. Let $q_r$ be the conditional probability of stopping upon reaching pass $r$. Under the convention that any remaining probability goes to the last pass ($q_R=1$), the probability of first exit at $r$ is
\begin{equation}
    \pi_r = q_r \ProductOp_{s<r}(1-q_s).
    \label{eq:exit-mass}
\end{equation}
With four passes and $q_1=q_2=q_3=1/2$, only one-eighth of the mass reaches the fourth pass. If $\pi_r$ also determines the weight of $\ell_r$, an exit that performs well early in training can attract still more supervision.

A penalty for departing from a reference distribution can preserve the training signal at other exits. For a single example, hold the losses fixed, let $u$ be a positive reference distribution over exits, and let $\beta>0$ set the strength of the penalty. Minimizing $\Summation_r\pi_r\ell_r+\beta\,\mathrm{KL}(\pi\|u)$ over all exit distributions gives
\begin{equation}
 \pi_r^\star =
 \frac{u_r\exp(-\ell_r/\beta)}
      {\Summation_{j=1}^{R}u_j\exp(-\ell_j/\beta)} .
 \label{eq:exit-prior}
\end{equation}
The optimum favors exits with low loss or high prior probability. To see why, expand $\beta\,\mathrm{KL}(\pi\|\pi^\star)$. The result is the objective plus a constant independent of $\pi$, and the divergence vanishes at $\pi=\pi^\star$. At inference, the gate must estimate which exits to favor from the available states without knowing the target.

PonderNet uses a truncated geometric prior and samples an exit \citep[Secs.~2.3--2.5]{p210705407}. Ouro subtracts a multiple of the entropy of $\pi$ from the expected loss \citep[Sec.~3.3]{p251025741}. For fixed $R$, this is equivalent up to a constant to using a uniform $u$ in Equation~\eqref{eq:exit-prior}. At the optimum, two exits with equal losses then receive equal mass, even if one takes many more passes to reach. Encouraging a spread of exit depths need not encourage early exits.

\paragraph{When to continue.}
A gate has to anticipate what another pass might accomplish. In a later training stage, Ouro freezes the language model and fits its gate to changes in token loss. For $r\geq2$, the soft target for continuing increases with $\max(0,\ell_{r-1}-\ell_r)$ \citep[Eqs.~5--6]{p251025741}. The target reflects the reduction in loss on the pass just completed, which can be a poor guide to future gains. In a two-hop question, the first lookup may identify the right entity without reducing the answer loss. The loss may fall only when the next pass retrieves the requested fact.

At inference, Ouro reads out its answer at the first pass where the cumulative exit probability reaches a threshold. On MMLU the refitted gate performs best among the reported rules at comparable mean depths, although a threshold on changes in hidden states is competitive at intermediate budgets \citep[Fig.~5]{p251025741}. The resulting depths describe when the decoder reads out its predictions. Whether it can omit the remaining updates is a separate question (Section~\ref{sec:cache-readout}).

Training a gate jointly with a model can change the very predictions the gate learns to select. To separate these effects on the MANO modular arithmetic task, \citet[Sec.~5.4]{p260720519} freeze the backbone and prediction head before fitting a new gate. The new gate recovers useful early exits when the model was originally trained with a fixed prior. Refitting yields little further improvement when the original gate and model were trained together.

Simple stopping rules can also compete with a learned gate. The same authors calibrate thresholds on validation data and compare the rules on fixed Ouro trajectories \citep[Table~3]{p260720519}. On held-out HellaSwag questions, a threshold on the Euclidean distance between successive hidden states gives Ouro-1.4B 72.9\% accuracy at a mean readout depth of 3.13. The gate achieves 72.8\% at 3.94. On MMLU the gate slightly outperforms a cosine rule (67.6\% versus 67.3\%). For Ouro-2.6B on MMLU, a threshold on the highest predicted probability gives 74.7\% at 3.30, close to the gate's 74.4\% at 3.33.

\paragraph{Assigning credit to intermediate predictions.}
When the training signal comes from a completed solution, it can be difficult to tell which passes contributed to success. RLTT assigns a single advantage to the whole solution based on its reward \citep{p260210520}. Applying this advantage to the log probabilities of the emitted tokens at several depths can reinforce predictions at several exits, even if only one of them changed the answer.

LoopRPT instead assigns each pass a reward during continued pretraining \citep[Sec.~3.3]{p260319714}. A teacher formed by averaging past model weights selects a reference depth for each token. At every pass, the reward compares the student's log probability for the target token with the teacher's at the reference depth. A second term favors earlier predictions and penalizes later ones, with a magnitude that scales with distance from the reference depth and a weight set by the teacher's uncertainty.

Compared with continued next-token training from the same checkpoint, LoopRPT raises MATH500 accuracy from 29.4\% to 37.0\% at 1.4B parameters and from 43.2\% to 43.5\% at 2.6B \citep[Table~3]{p260319714}. The runs use the same data and number of steps, but generating the teacher's predictions and the noisy training trajectories also costs computation.

LoopOPD uses the final pass as the teacher. On prefixes generated by the student, it distills the final next-token distribution into earlier passes. One variant freezes the teacher and another updates it during training \citep{p261010623}. To judge the value of this target, it helps to know how often the last pass corrects an earlier error and how often it overturns a correct answer. The two changes can largely cancel in the mean accuracy (Section~\ref{sec:freezing}).

\subsection{Token-level routing and context access}

Stopping updates at one token changes the context available to others. In the adaptive Universal Transformer, other positions can still attend to the state a token retains when it stops \citep{p180703819}. Mixture-of-Recursions separates the selection of active positions from the choice of which states they can read.

Under \emph{token-choice} routing, each position selects its depth at the outset. Under \emph{expert-choice} routing, each depth receives a fixed number of positions \citep{p250710524}. The latter makes batch sizes predictable but can leak information about future tokens during autoregressive training. If only the highest-scoring token receives a second pass, a later token can displace an earlier one even with a causal attention mask. Auxiliary routing and regularization help the model approximate these selections at inference without reading future tokens.

At each depth, a query can attend only to active positions or draw on first-pass keys and values from all causally available positions. The second policy preserves a wider context at the cost of relying on earlier features and potentially computing more attention scores (Section~\ref{sec:08}).

In the 360M-scale ablation of \citet[Fig.~4c]{p250710524}, sharing first-pass keys and values raises negative log likelihood under expert-choice routing but lowers it under token-choice routing. Wider access to earlier context may compensate for routing errors, as the authors suggest. Because the cache policy also applies during training, it can change which routes the model learns in the first place.

One way to test whether the router chooses the right tokens is to shuffle their assigned depths while preserving the number of tokens at each depth. For a 140M-parameter model supervised at each pass, shuffling raises loss from 1.2202 to 1.2285 bits per byte \citep[Table~5]{p261032246}. The difference of 0.0083 bits per byte includes any effect on the context available to other positions.

\subsection{Scaling under resource constraints}

Within a model, routing determines how much of the network each token uses. Across models, a related question concerns the value of the parameters saved by sharing. How much capacity does repeating a block provide, and where should the remaining parameters go?

One approach fits validation loss as a function of data and a proxy for model capacity. In comparisons at a fixed execution depth, \citet{p260421106} use the proxy
\begin{equation}
   N_{\mathrm{eff}} = N_{\mathrm{once}} + R^\varphi N_{\mathrm{rec}},
   \label{eq:equivalent}
\end{equation}
where $N_{\mathrm{rec}}$ counts distinct parameters in the recurrent component, including those used for input injection, and $N_{\mathrm{once}}$ counts the remaining non-embedding parameters. For the dense models in this study, $\varphi=0.46$. With four passes, the recurrent block contributes $4^{0.46}\simeq 1.89$ times its parameter count to the fitted capacity. The model still stores one copy of the block and executes it four times.

Weight sharing can make room for additional experts. The SMELT study varies the width, expert count, and recurrent middle stack to approximately match a conventional MoE in operations per token, non-embedding parameters, and cache size \citep{p260901343}. The authors estimate a lower limit on the loss for each architecture and subtract it from the observed loss. This excess loss falls more steeply with training compute for the recurrent design. The estimated slope is sensitive to the assumed lower limit and the narrow range of training budgets. As \citet[Sec.~6.6]{lu2026} emphasize, the comparison also changes how the model uses the capacity freed by weight sharing.

At similar parameter and operation budgets, \citet[Tables~1--2]{p261134276} compare three ways to allocate capacity. Relative to adding experts, adjusting depth and width lowers mean loss by 0.0007 across 20 validation sets, whereas redistributing capacity between attention and feedforward layers raises it by 0.0112. The ranking varies across datasets.

In larger runs trained on a trillion tokens, two architectures improve mean scores across four benchmarks by 1.16 and 2.29 percentage points over their respective nonrecurrent baselines. Both introduce additional experts, gated recurrent updates, and a residual connection between stages, so the experiments cannot isolate the contribution of any one change.

\paragraph{Data-limited training.}
With limited data, a model can spend additional computation on each example or make more passes through the corpus. \citet[Table~1]{p260826973} compare two models with factorized embeddings over ten epochs on a 10\% subset of the 100-million-word BabyLM corpus. A 27.6M-parameter model with 16 passes averages 45.80 across BLiMP, COMPS, and LAMBADA pass@5, compared with 45.07 for a 28.7M standard model. Extending the standard model to 146 epochs to match the estimated training cost of the recursive model reduces its score to 41.47 \citep[Table~6]{p260826973}. On this small corpus, spending more computation on each example proved more effective than rereading the data.

Scaling curves describe how loss changes on average as models grow. Explaining why an extra pass helps on one task and hurts on another requires a closer look at the operations the block learns.
\section{Capabilities and Mechanisms}\label{sec:04}

\begin{figure*}[t]
\centering
\resizebox{\linewidth}{!}{%
\begin{tikzpicture}[paper]
  \node[leftlabel] at (0,163) {(a) Traversing a fixed list};
  \node[anchor=east,text=slate] at (466,163) {Eight sequential lookups};
  \foreach \j/\letter in {0/A,1/B,2/C,3/D,4/E,5/F,6/G,7/H,8/I}{
     \pgfmathsetmacro{\px}{10+55.75*\j}
     \ifnum\j=8
       \node[draw=navy,fill=mist,circle,minimum size=16pt,font=\plottitle,text=navy] at (\px,143) {\letter};
     \else
       \node[draw=slate,circle,minimum size=16pt] at (\px,143) {\letter};
       \draw[chartarr] (\px+8,143)--++(38.75,0);
     \fi
  }
  \draw[rulegray] (0,128)--(466,128);
  \node[leftlabel] at (0,117) {(b) Building shortcuts in parallel};
  \node[anchor=east,text=slate] at (466,117) {Three rounds of updates};
  \foreach \y/\labelrow/\hops in {95/Input/1,66/Round 1/2,37/Round 2/4,8/Round 3/8}{
    \node[anchor=west,font=\plottitle] at (0,\y) {\labelrow};
    \ifnum\hops=1
        \node[anchor=east,text=slate] at (89,\y) {1 hop};
    \else
        \node[anchor=east,text=slate] at (89,\y) {\hops\ hops};
    \fi
  }
  \foreach \x/\y/\dx in {128/95/22.5,218/95/22.5,308/95/22.5,398/95/22.5,150.5/66/45,330.5/66/45,195.5/37/90}{
     \draw[slate] (\x,\y-8) -- (\x,\y-14) -- (\x+2*\dx,\y-14)--(\x+2*\dx,\y-8);
     \draw[chartarr] (\x+\dx,\y-14)--(\x+\dx,\y-20.5);
  }
  \foreach \x/\y/\a/\b in {
    128/95/A/B,173/95/B/C,218/95/C/D,263/95/D/E,308/95/E/F,353/95/F/G,398/95/G/H,443/95/H/I,
    150.5/66/A/C,240.5/66/C/E,330.5/66/E/G,420.5/66/G/I,195.5/37/A/E,375.5/37/E/I,285.5/8/A/I}{
     \ifnum\y=95
        \draw[slate] (\x-19,\y-8) rectangle ++(38,16);
     \else
       \filldraw[draw=navy,fill=mist,line width=0.8pt] (\x-19,\y-8) rectangle ++(38,16);
     \fi
     \node at (\x,\y) {\a\,$\to$\,\b};
  }
\end{tikzpicture}
}
\caption{\textbf{Two ways to find the eighth successor of A.}
(a) With fixed links, a query follows eight pointers to reach I.
(b) Each record copies the pointer at its current destination (Equation~\eqref{eq:jump}). Three parallel rounds link A directly to I. We show only the updates needed for this link. A separate query following the changing pointers from A reaches I in four passes.}
\label{fig:pointers}
\end{figure*}
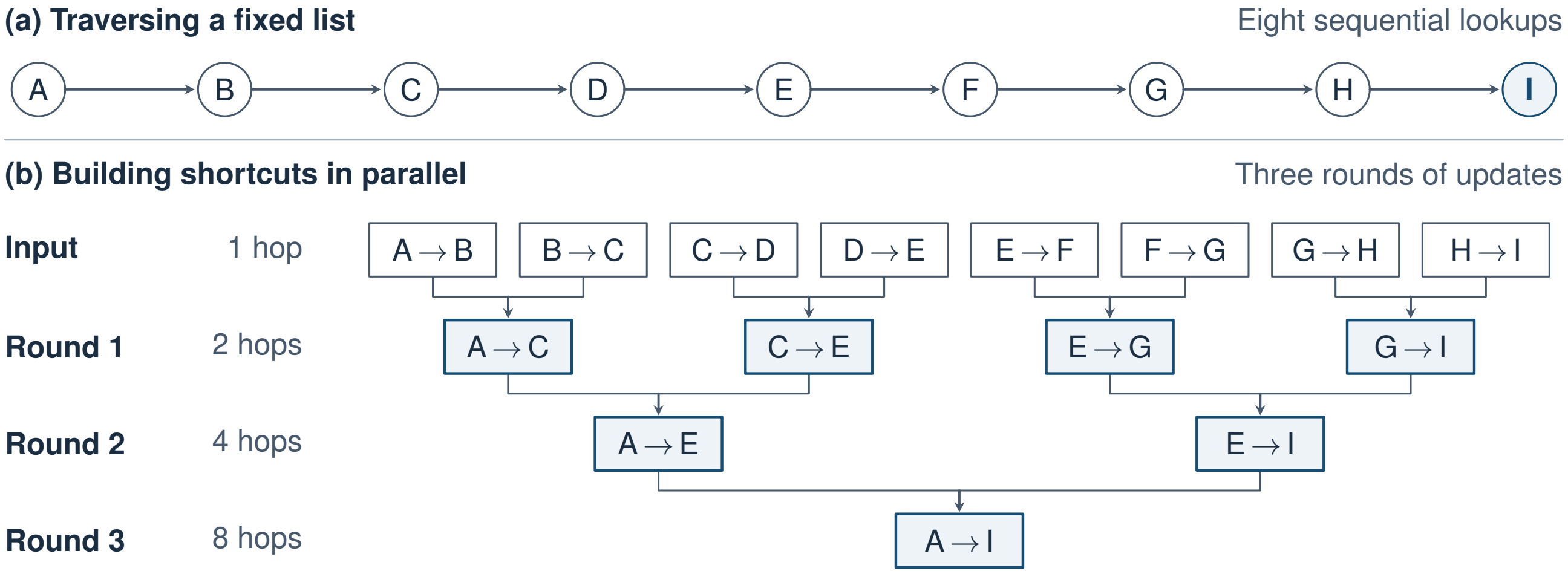

The number of passes needed to solve a problem depends on the algorithm and on which parts of the input the model can update. To find the eighth successor of A in a linked list, a query can follow eight links in sequence (Figure~\ref{fig:pointers}). If the records are mutable, each can instead replace its pointer with the pointer stored at its destination. Updating all records in parallel doubles the number of links covered by each pointer in every round. After three rounds, the pointer at A leads directly to the answer.

Freezing the records rules out the parallel algorithm while leaving sequential traversal intact. We can use such differences in resource requirements to distinguish procedures that would otherwise produce the same answers. We first examine which algorithms a model can implement under constraints on computation and memory, then consider how interventions on intermediate states can reveal which procedure it learned.

\subsection{Expressivity under computational constraints}\label{sec:theory}

\begin{table*}[t]
\caption{Computational resources and assumptions behind theoretical results on looped Transformers.}
\label{tab:resources}
\comparisonlayout[1.1]
\setlength{\tabcolsep}{5pt}
\begin{tabularx}{\linewidth}{@{}L{.278\linewidth}L{.317\linewidth}Y@{}}
\toprule
\textbf{Problem} & \textbf{Result} & \textbf{Assumptions and costs} \\
\midrule
\textbf{Graph algorithms}\par\citep{p240201107}
& A fixed-width block can simulate graph search and shortest-path algorithms.
& Extra heads read the adjacency matrix or its transpose. Numerical precision limits the instances the model can represent. \\
\addlinespace
\textbf{Reachability}\par\citep{p250303961}
& For $n$ vertices, 17 initial layers, $\lceil\log_2 n\rceil$ passes through two layers, and one final layer suffice.
& The model uses $n^3$ extra positions, causal and unrestricted heads, averaging over ties, and masked pre-normalization. \\
\addlinespace
\textbf{Computation graphs}\par\citep{p250519245}
& A looped model can approximate the output of a polynomial-size graph of depth $d_G$ in $O(d_G)$ passes.
& At logarithmic precision, $O(Sf)$ parameters suffice for $S$ nodes if $f$ parameters suffice to approximate each operation. \\
\addlinespace
\textbf{Layered pointer chasing}\par\citep{p261212433}
& For $k$ hops, $\lceil\log_2(k+1)\rceil$ parallel passes suffice. A frozen context can require $k$ passes.
& The lower bound assumes bidirectional attention, limited communication, one evolving query, and records with no prior contextualization. \\
\addlinespace
\textbf{State compression}\par\citep{p260530757}
& Simulating $R$ passes on a read-only input of length $n$ with $M$ mutable bits takes $O(M+\log n+\log R)$ bits.
& The bound assumes uniformity, logarithmic precision, and space-efficient arithmetic. \\
\addlinespace
\textbf{Machine simulation}\par\citep{p261025998}
& For a machine using space $s$, $R$ passes per token can reduce the window to $O(s/R)$ under the conditions in Section~\ref{sec:theory}.
& Each pass has its own cache. Together the caches occupy $\Theta(s)$ bits under a specialized prompt encoding. \\
\bottomrule
\end{tabularx}
\end{table*}

\paragraph{State-dependent control flow.}
A shared block can execute different instructions on successive passes. In the construction of \citet{p230113196}, attention retrieves an instruction and its operands by address. The block updates memory and advances a program counter that identifies the next instruction. The weights implement an interpreter, while the program supplied in the input determines which operations it performs.

How the block retrieves an operand depends on the input format. In a construction for graph algorithms, \citet{p240201107} give additional attention heads access to the adjacency matrix and its transpose, making each edge directly accessible. Subject to limits on numerical precision and graph size, the resulting constant-width block can simulate breadth-first search, depth-first search, and Dijkstra's algorithm.

\paragraph{Parallel work and sequential depth.}
The number of operations in a computation can greatly exceed its sequential depth. A balanced expression tree with $n$ leaves and a binary operation at every internal node contains $n-1$ operations. With enough storage, a model can evaluate all nodes at one level in parallel and finish in $O(\log n)$ stages. Writing out every intermediate result takes $O(n)$ steps. In a chain evaluated in its prescribed order, each operation needs the preceding result, precluding such parallelism.

For polynomial-size computation graphs, \citet[Theorems~3.5--3.6]{p250519245} quantify the cost of evaluating a level in parallel. Suppose a network with at most $f$ parameters can approximate each node operation to the required accuracy at logarithmic precision, where $f$ is polynomial in input length and inverse error. On a graph of size $S$ and depth $d_G$, a chain-of-thought model with $O(f)$ parameters can simulate one node at a time in $O(S)$ steps. The looped construction devotes $O(Sf)$ parameters to processing entire levels and finishes in $O(d_G)$ passes. These are sufficient resource bounds, and both constructions allow a different model at each input length.

Another way to process more operations at once is to add positions while keeping the width fixed. To decide whether one vertex can reach another in a graph with $n$ vertices, \citet[Theorem~2]{p250303961} use the adjacency matrix, unary encodings of the two vertices, and $n^3$ extra positions. The model maintains a matrix of known connections, initially linking each vertex to itself and its immediate neighbors. Position $(i,k,j)$ tests whether the matrix records paths from $i$ to $k$ and from $k$ to $j$. Taking the logical OR over $k$ doubles the maximum path length covered by the matrix. With 17 initial layers, a two-layer block repeated $\lceil\log_2 n\rceil$ times, and one final layer, Equation~\eqref{eq:counts} gives $D=18+2\lceil\log_2 n\rceil$.

The number of passes grows logarithmically with $n$, but the workspace grows cubically. Table~\ref{tab:resources} summarizes how different constructions trade space and computation within a pass for fewer sequential steps.

\paragraph{Mutable and read-only context.}
In the list example, let $f$ map each record to its successor and let the last record point to itself. Write $a_r(i)$ for the destination stored at record $i$ after $r$ rounds. Starting from $a_0(i)=f(i)$, the parallel update is
\begin{equation}
    a_{r+1}(i) = a_r\openRound a_r(i)\closeRound .
    \label{eq:jump}
\end{equation}
By induction, $a_r(i)=f^{\circ 2^r}(i)$, where the exponent counts successive applications of $f$. In Figure~\ref{fig:pointers}b, A initially points to B. In the first round, A reads B's pointer to C while C builds a shortcut to E. The second round brings A's pointer to E and the third to I.

A separate query starting at A needs one more round to reach I. On its first pass the query reads A's original pointer to B. By the end of that pass, each record points two hops ahead. The query can now advance two hops from B to D on its second pass and four more to H on its third. On the fourth pass it follows the eight-hop pointer at H. One hop reaches I and the remaining seven stay there because I points to itself. To stop at an interior record, the query would have to limit the length of its jumps.

For layered pointer chasing with bidirectional attention, \citet[Theorems~4--5]{p261212433} prove that allowing the model to update the records can reduce the required depth. In $R$ passes, a query can cover up to $2^R-1$ edges if all records update in parallel. A constant-width, single-head model at logarithmic precision can then traverse $k$ hops in $\lceil\log_2(k+1)\rceil$ passes. With a frozen cache, only the query changes. At least $k$ passes are necessary if the records have not been contextualized and communication satisfies the authors' bandwidth bound for finite-precision tiled softmax.

For any \mbox{$0\leq u\leq\lceil\log_2(k+1)\rceil$}, the model can freeze the records after $u$ passes and reach the target in at most $\lfloor k/2^u\rfloor$ additional passes \citep[Corollary~4]{p261212433}. In our example, two full passes take the query to D. Two jumps of up to four hops each take it to H and then I. Keeping all records active would also take four rounds.

In this example, freezing the records halfway through reduces the work per round. For $n$ positions including the query, dense attention evaluates $2n^2+2n$ query--key pairs per head with freezing and $4n^2$ with four full passes. More generally, freezing after $u$ rounds gives $O(un^2+n\lfloor k/2^u\rfloor)$ scores per head. The schedule with the fewest rounds need not minimize total work.

The bandwidth assumption limits the scope of the lower bound. In the training experiments from the same study, each layer has only ten vertices, so the asymptotic bound need not apply. The argument also excludes causal decoders whose prefixes already encode relations among records.

\paragraph{Working memory and generated tokens.}
In the pointer example, freezing the records also removes space that the model could use to store intermediate results. The query can still read the entire list but can now change only its own state. A model that writes out a derivation, in contrast, gains a new storage location with every token it generates.

Consider a read-only input of length $n$ and $m$ mutable slots of width $d$, each coordinate stored in $b$ bits. Under logspace uniformity, logarithmic precision, and arithmetic using $O(b)$ space on $b$-bit values, a deterministic simulation needs $O(mdb+\log n+\log R)$ bits of working space \citep[Theorems~4.2 and~4.4]{p260530757}. The three terms account for the contents of the slots, a position in the input, and a counter for the passes.

If $mdb$ and $\log R$ are polylogarithmic in $n$, so is the space used by the simulation. Under the assumption that some polynomial-time problems require more space, the compressed model cannot solve a P-complete problem such as Boolean circuit evaluation. If it could, logspace reductions would put every polynomial-time problem within the same space bound. A chain-of-thought model can evaluate the circuit by writing a trace of polynomial length. A recurrent model with $ndb$ mutable bits across all input positions also falls outside the compressed regime.

With a larger memory budget, a complementary result trades generated tokens for internal computation. \citet[Theorem~4.3, Corollary~4.5, and Proposition~5.1]{p261025998} simulate a multitape Turing machine running for $t$ steps in space $s$ with a constant-precision looped Transformer. For fixed integer $k\geq1$ and $R=O(s^{1/k})$, the construction uses a context window of size $O(s/R)$ and generates $O(ts^{1/k}/R)$ tokens under a specific prompt encoding. The hardmax construction extends to the authors' finite-precision softmax implementation because scores sufficiently far below the maximum receive exactly zero weight.

The shorter window shifts storage into the caches. Each pass retains a separate cache, and together they still occupy $\Theta(s)$ bits. The encoded prompt itself has $\Theta(s)$ tokens. For practical decoders, too, the visible sequence length can be a poor guide to the memory needed to serve a request (Section~\ref{sec:08}).

\paragraph{Sampling during a computation.}
A written derivation also allows random choices made early in a calculation to influence later steps. Sampling only the final answer leaves the preceding computation unchanged. \citet[Sec.~4 and Lemma~C.17]{p250519245} study this difference on the problem of estimating the number of valid completions of a prefix. Both models use a single parameter set across input lengths, logarithmic precision, and polynomially many steps. The chain-of-thought model samples intermediate tokens, while the recurrent model is deterministic until the final draw.

The comparison concerns the estimate available to a linear readout before the final draw. The authors consider self-reducible counting problems, in which fixing a prefix gives a smaller instance of the same problem. They assume that some such problems admit a fully polynomial randomized approximation scheme but no fully polynomial deterministic approximation scheme. Under this assumption, intermediate samples give the chain-of-thought model an approximation guarantee unavailable to the deterministic loop. Whether fresh random samples on each recurrent pass would close this gap remains open.

\paragraph{Approximation of continuous functions.}
For inputs of a fixed length, another way to measure expressivity is to ask how closely a model can approximate a target function. \citet{p241001405} establish density in the $L^p$ norm for continuous permutation-equivariant maps on a unit cube. Their construction allows real-valued weights to vary with the desired accuracy and considers scaling factors that change with the pass index. A more accurate approximation at greater depth may therefore require new weights.

An expressivity result establishes that some choice of weights implements a procedure within a given budget. When several procedures fit that budget, we need evidence from training or from the model's intermediate states to tell them apart.

\subsection{From representability to learnability}

Linear regression offers a way to test a proposed learning algorithm pass by pass. Let $X$ be a design matrix with $n$ examples as rows and $y$ the vector of targets. For the least-squares loss $\|Xw-y\|_2^2/(2n)$, a preconditioned gradient step with the step size absorbed into the matrix $A$ takes the form
\begin{equation}
    w_{r+1}=w_r-\frac{1}{n}A X^\top(Xw_r-y),
    \label{eq:precond}
\end{equation}
where $A$ rescales and mixes directions in coefficient space. The data stay fixed while the residual $Xw_r-y$ changes with each estimate. A network can represent the residuals and the prediction at a query point without explicitly returning the coefficients.

For a restricted class of looped linear-attention models, \citet[Theorems~3.2--3.4]{p241008292} construct weights that implement several such updates. Under Gaussian assumptions and a condition relating sample size, dimension, and depth, they characterize an optimum of the population risk whose preconditioner approximates the inverse population covariance. Their separate bound on the loss reached by gradient flow requires isotropy and a restricted parameterization. The optimization guarantee therefore does not directly extend to softmax attention.

A related problem makes the effect of refinement explicit. In the vector generation task of \citet[Theorems~4.2, 4.5, and~5.8]{p241011268}, $X$ is a real $n\times d$ matrix of full column rank with $n>d$, and $y=X\theta^\star$ for a hidden unit vector $\theta^\star$. Given a nonzero scalar $\alpha$, the model must find a vector $v_R$ whose inner product with $\theta^\star$ approximates~$\alpha$.

Starting from $w_0=0$, the linear-attention construction returns $v_R=\alpha w_R$ after $R$ updates of Equation~\eqref{eq:precond} with $A=nI/\lambda_{\max}(X^\top X)$. Write $\kappa=\lambda_{\max}/\lambda_{\min}$ for the condition number of $X^\top X$. Along an eigenvector with eigenvalue $\lambda_j$, one update multiplies the coefficient error by $1-\lambda_j/\lambda_{\max}$. Each of these factors lies between zero and $1-1/\kappa$. Since $\theta^\star$ has unit norm, the resulting prediction error satisfies
\begin{equation}
 \absBar \langle v_R,\theta^\star\rangle-\alpha\absBar
 \leq |\alpha|\,\|w_R-\theta^\star\|_2
 \leq |\alpha|\,e^{-R/\kappa}.
 \label{eq:incontext}
\end{equation}
The final inequality follows from $(1-1/\kappa)^R\leq e^{-R/\kappa}$. For the stated step size, this decay factor is tighter than the factor $e^{-R/(2\kappa)}$ in \citet[Theorem~4.5]{p241011268}. Both bounds concern the error after a given number of updates with fixed weights. The time needed to learn those weights is a separate question.

The dependence on $\kappa$ explains why two inputs of the same length can require different depths. When $\lambda_j$ is small relative to $\lambda_{\max}$, the error along that direction can persist long after the other components have nearly vanished.

Measuring the decay rate along each eigenvector could test whether a trained model applies this particular update. An experiment that varies access to the prompt is harder to interpret. \citet[Fig.~3]{p231112424} train models with and without repeated access to the prompt. Beyond the training depth, prediction error grows rapidly in the model trained without this access. Many algorithms could benefit from rereading the prompt, and a model that retained $X^\top X$ and $X^\top y$ could implement Equation~\eqref{eq:precond} without rereading $X$.

\subsection{Evidence from tasks with known dependencies}\label{sec:known-dependencies}

Even when the learned algorithm is unknown, comparisons with two kinds of control can help separate the effects of depth and parameter count. \citet{p250217416} compare a repeated two-layer block with two separately trained models. The shallow control applies two layers once. The deep control matches the recurrent model's execution depth but uses distinct weights at each layer. Across four experiments, the recurrent model outperforms the shallow control by 19.6--60.7 percentage points and scores within half a point of the deep control (Table~\ref{tab:matched-controls}).

\begin{table*}[t]
\caption{Accuracy at matched block size or matched execution depth \citep[Table~1 and App.~B.1, ICLR version]{p250217416}. The three models are trained separately. The shallow model has two layers, the repeated model applies two layers $D/2$ times, and the deep model has $D$ distinct layers. For addition, the authors select the best of three seeds per model by mean accuracy. Differences are in percentage points (pp).}
\label{tab:matched-controls}
\comparisonlayout
\begin{tabular*}{\linewidth}{@{\extracolsep{\fill}}lrrrrrr@{}}
\toprule
& & \multicolumn{3}{c}{\textbf{Accuracy (\%)}} & \multicolumn{2}{c}{\textbf{Difference (pp)}} \\
\cmidrule(lr){3-5}\cmidrule(l){6-7}
\textbf{Task} & \textbf{Depth} $D$ & Shallow & Repeated & Deep & Repeated $-$ shallow & Repeated $-$ deep \\
\midrule
Addition, 24 operands & 12 & 49.3 & 99.7 & 100.0 & $+50.4$ & $-0.3$ \\
Addition, 32 operands & 12 & 38.8 & 99.5 & 100.0 & $+60.7$ & $-0.5$ \\
Induction, 32 hops & 6 & 59.4 & 99.8 & 99.6 & $+40.4$ & $+0.2$ \\
Symbolic i-GSM & 8 & 54.0 & 73.6 & 73.2 & $+19.6$ & $+0.4$ \\
\bottomrule
\end{tabular*}
\end{table*}

For addition, the training data contain sums of 2, 4, 8, 16, and 32 three-digit operands. The 24-operand test measures interpolation between two training sizes. A test of generalization to longer sums would require more than 32 operands.

In the induction task, each hop retrieves the symbol following the most recent earlier occurrence of the current symbol. The generator supplies a valid chain in a sequence of length 256 over four symbols. The recurrent model achieves 99.8\% accuracy on 32-hop problems with just three passes through a two-layer block. Counting hops in the reference solution would greatly overestimate the number of passes needed here. In the final task, symbolic i-GSM, the model evaluates arithmetic expressions modulo seven on dependency graphs of depth four.

The synthetic tasks supply all the facts needed for a solution. The advantage of sharing can change when a language model must recall facts from its weights. After training on 250 billion tokens from the Pile, a twelve-layer block applied twice scores 51.2 on the reasoning primitives of \citet[Table~2, ICLR version]{p250217416}, compared with 47.5 for 24 independent layers. On closed-book question answering, the ordering reverses, with scores of 9.3 for the shared model and 11.2 for the untied model.

\subsection{Depth generalization and operand selection}\label{sec:operands}

High accuracy on 32-hop problems tells us little about performance on chains longer than those seen in training. A test of extrapolation must also distinguish dependency length from input length. Reshaping a balanced expression tree into a chain can increase the number of dependent steps without adding an operation. Conversely, inserting distractors can make the operands harder to find without adding a step. Table~\ref{tab:gen-diagnostics} summarizes experiments that separate these demands and test whether a model retains earlier results.

\begin{table*}[t]
\caption{Experiments that distinguish rule execution, operand selection, and retention of intermediate results.}
\label{tab:gen-diagnostics}
\comparisonlayout[1.1]
\setlength{\tabcolsep}{5pt}
\begin{tabularx}{\linewidth}{@{}L{.219\linewidth}YY@{}}
\toprule
\textbf{Property} & \textbf{What changes in the experiment} & \textbf{What the comparison reveals} \\
\midrule
\textbf{Rule reuse}\par\citep{p240915647}
& Increase the number of operations while keeping the input format and the rule for assigning steps fixed.
& Errors can accumulate even when the model executes individual operations accurately. \\
\addlinespace
\textbf{Input encoding}\par\citep{p261129171}
& Express each operation with a single symbol or a longer template. Keep the number of updates per operation fixed.
& How an operation is written can change how hard it is to locate its arguments. \\
\addlinespace
\textbf{Operand selection}\par\citep{p261212889}
& Restrict attention to the correct operand positions or to an equal number of positions selected by attention score.
& A model can benefit from knowing where to look even when its weights and iteration limit stay fixed. \\
\addlinespace
\textbf{Prediction retention}\par\citep{p261019768}
& Read the answer at the trained exit and again after further passes on the same input.
& A correct answer can become incorrect as the state evolves. \\
\addlinespace
\textbf{State freezing}\par\citep{p261019768}
& Save a copy of the answer or freeze the hidden state that produced it.
& A state may still need to evolve to support predictions at other positions. \\
\bottomrule
\end{tabularx}
\end{table*}

\paragraph{Generalization at prescribed depths.}
To isolate the ability to execute a rule, \citet{p240915647} specify the number of steps for each training example in copying, parity, and addition but withhold the intermediate results. The main evaluations also supply the step count, testing whether the model can solve a longer problem given a suitable budget. Selecting the most confident prediction across passes dispenses with a prespecified exit, although the model must still execute every pass to find it.

\paragraph{Serialization and positional information.}
Even with a known sequence of operations, the model must identify the arguments of each one. In the state-tracking task of \citet{p261129171}, a series of swaps changes the assignment of values to five slots. The model must recover all five final values. A swap can be encoded by a single token or described by several tokens that identify the operation and its participants. The update rule is the same in both cases, but the model has to extract its arguments from different input formats.

Positional encodings affect generalization even when each swap occupies a single token. With or without sinusoidal encodings, a recurrent layer of width 128 trained to make one pass per swap solves every example with 2--10 swaps. On 11--19 swaps, mean exact match over three seeds falls to 18.0\% with absolute sinusoidal encodings but remains at 90.6\% without them. On 20--40 swaps, even the latter model recovers all five values in just 4.6\% of examples, although it recovers 36.1\% of individual values \citep[Table~1]{p261129171}.

Extra passes recover some of the lost accuracy over a limited range of problem sizes. Consider a two-layer block of width 256 trained with one pass per swap and no explicit position encoding. On $N=20$--$40$ swaps, increasing the budget from $N$ to $\lceil1.25N\rceil$ passes raises exact match from 20.0\% to 29.4\%. Tripling the original budget yields 24.4\%. On 40--80 swaps, none of the five budgets tested in this run gives more than 0.2\% exact match \citep[Table~D.1]{p261129171}.

\paragraph{Structural dependencies.}
In a sequential scan, each operation combines the running result with the next input. A short attention window can suffice if the two are close together.

In a tree, the distance to an operand depends on the structure of the expression. For example, the postfix form of $(a+b)(c+d)$ is $a\,b\,{+}\,c\,d\,{+}\,{\times}$, with each operator following its operands. If the model stores each sum at its plus sign, it must read both positions to multiply the sums. Extending the sum on the right moves the stored value of $a+b$ farther from the multiplication sign, while the last addition still immediately precedes multiplication.

\citet[Fig.~4]{p261212889} test the importance of operand location on tasks that compose permutations. They restrict attention to the positions a reference algorithm would read without supplying the values it would compute. On scans of depth 32, the reference mask raises accuracy from 21\% to 95\%. Selecting the same number of positions by attention score leaves accuracy at 21\%. A window over recent tokens also achieves 95\% because the operands in these scans are nearby.

On complete trees of depth five, supplying the correct positions raises accuracy from 10\% to 63\%. By depth eight, the model achieves close to 12\% with or without the mask. At that depth, identifying the operands no longer suffices to solve the task.

These comparisons hold the weights and iteration limit fixed but allow early stopping. In a separate experiment with early stopping disabled, the unmodified model reaches 55\% accuracy at 16 iterations on scans with distractors and falls to 41\% at 128 \citep[Fig.~5 and App.~D.1]{p261212889}. The decline in accuracy leaves open whether the model repeatedly selects the wrong operands or loses a result it computed correctly.

\subsection{Decoding and intervening on intermediate states}

\paragraph{Evidence from readouts.}
A written solution suggests which intermediate values to look for in a model's state. If a value cannot be read out, the model may have lost it, encoded it in a form the readout cannot interpret, or solved the problem without ever computing it.

In Huginn, the ease of recovering numerical tokens varies across layers and depends on whether the output head reads the state directly or after the coda \citep{p250702199}. The authors find little evidence for a sequence of readable numbers matching the steps of a written calculation. Even if a probe recovered every expected value, we would still need to establish whether later passes use those values. Interventions test whether changing an intermediate value changes the answer in the predicted way.

\paragraph{Permutation traversal.}
Each node in a permutation walk has a unique successor, so the starting node determines the correct node at every hop. On eight-hop walks, \citet[Fig.~5]{p261024135} fit linear probes to predict these nodes. They measure selectivity by subtracting the held-out accuracy of a probe trained on shuffled labels from that of one trained on true labels. Both architectures in the comparison use 32 layer evaluations. Of five runs per architecture, three with a four-layer block and two with an eight-layer block met the 95\% answer accuracy threshold for inclusion.

The probes reveal no consistent correspondence between passes and hops. With four layers repeated eight times, selectivity for the first successor typically reaches 0.5 after about two passes. Two later successors can cross that threshold in a single pass. With eight layers repeated four times, several nodes become readable in the same pass.

To test what information passes between steps, the authors transfer states between two \emph{six-hop} walks in the four-layer model. They first pair walks that use the same permutation but start at different nodes. Given the correct preceding answers, they replace states at the readout position and the first answer digit of one walk with those from the other. In three of five runs, late transfers elicit the donor's answer on all 2,000 queries, five per prompt pair. A fourth run reaches at least 99.8\% at late passes. In the fifth, rates vary from 46\% to 70\% across intervention depths \citep[Fig.~6 and App.~C]{p261024135}.

When both walks use the same permutation, transferring an intermediate node and copying the donor's final answer can yield the same result. The authors distinguish these explanations by pairing walks with different permutations. If the model advances one hop per pass, a transfer after pass five should leave one edge to follow in the recipient's permutation. The evaluation retains cases where following that edge gives an answer different from both original answers. In one run, the transfer produced the answer predicted by the one-hop hypothesis in 19\% of the retained cases, above the $1/16$ chance level. The rate was at most 6\% in the other runs \citep[Fig.~A6 and App.~C]{p261024135}. A model that combines several hops per pass could use intermediate nodes and still fail a test that assumes one hop per pass.

\paragraph{Transfer of attention queries.}
A two-hop retrieval task makes it possible to separate three kinds of information that might guide the second lookup. In the synthetic scenes of \citet{p261034639}, a person is associated with a box and the box has a color. A model asked for the color might carry the identity of the box, the location of the line that describes it, or the color itself. On the original prompt all three lead to the same answer.

The authors transfer attention queries at the final prompt position from the third pass on one scene (the donor) to the first pass on another (the recipient). Suppose a person holds a yellow box A in the donor scene and a blue box B in the recipient scene. In the recipient scene, A is red, and the line that described A in the donor scene now describes a green box. A query that identifies A should elicit red, whereas one that points to the same line should elicit green. Copying the donor's answer would give yellow, and solving the recipient's task would give blue.

Across 600 pairs, transferring the query in Ouro-2.6B raises the share of answers consistent with the box's identity from 10.3\% to 48.0\%. The model chooses the color at the donor's line position in 34.8\% of cases, the donor's answer in 8.2\%, and the recipient's answer in 9.0\% \citep[Table~3]{p261034639}. Following the box identity is also the most frequent outcome for Ouro-1.4B (45.0\%). It accounts for fewer than half the responses in either model. For Ouro-2.6B, the proportion consistent with the donor's line position also exceeds the 25\% chance level. Section~\ref{sec:composition} examines a version of this test for natural language questions.

\subsection{Convergence, correctness, and stopping}\label{sec:freezing}

\paragraph{Convergence across layers.}
An answer can stabilize long before the state that produced it. For a deterministic block with fixed context and no varying step signal, the state stops changing once $H^\star=F_\theta(H^\star,C)$. A fixed readout then gives the same answer on every subsequent pass. Each layer repeats its own output from pass to pass, although different layers can produce different outputs.

To test for convergence, \citet{p260411791} compare each layer's state with its own state at pass 128. The distance necessarily reaches zero at pass 128. Evidence of convergence comes from a distance that becomes small well before that point and stays small. Three of four models approach stable layer-specific states over the observed range, while Ouro continues to drift.

Equilibrium models explicitly solve a fixed-point equation and differentiate the solution implicitly \citep{p190901377}. A model trained for a finite number of passes may reach its best prediction at a transient state. A root finder is a viable substitute only if the prediction is still accurate at the fixed point it reaches.

\paragraph{Dependence on the input.}
Suppose the prompt affects only the initial state and the same contraction on a complete metric space governs every subsequent update. The map has a unique fixed point. A readout of that point would give the same answer to every prompt, even if the trajectories differ at every finite depth.

Conditioning the transition on $C$ allows the fixed point to vary across inputs. A map with several attracting fixed points can also preserve information about its initialization if different prompts place the initial state in different basins of attraction. \citet{p260415259} studies how access to the input and the choice of normalization affect local attraction and sensitivity to the prompt. For models with early exits, a related question is whether a correct prediction survives further updates.

\paragraph{Prediction retention and state freezing.}
To test how long correct predictions persist, \citet{p261019768} train models to simulate a Mealy machine. At each input position, the model predicts the machine's output symbol and next state, both supplied by a simulator for evaluation. An answer that is correct at the prescribed exit can become wrong several passes later. Sampling a position uniformly from the sequence and supervising it at the final pass can improve retention. It exposes the model to more prefixes than training on the last position alone.

Saving a prediction and freezing the state that produced it have different consequences. On sequences of length 32, the authors record the answer at position $k$ after pass $k$. When all states continue to evolve, all twelve models in \citet[Fig.~4b]{p261019768} predict the correct pairs at all 32 positions. Freezing each position's hidden state as soon as its answer is recorded leaves at most 2\% of sequences entirely correct.

The effect first appears at position three. On its third pass, this position reads the pass-two states of positions one through three. Freezing prevents the second update at position one, so the model now reads an earlier state there even though the other two states are unchanged. For models trained solely on the final position, accuracy at position three falls to 68\% \citep[Fig.~4c]{p261019768}.

A separate experiment delays freezing at position $k$ to pass $k+d$ and scores the last position at pass $32+d$. With prefix sampling, accuracy reaches 99.8\% at \mbox{$d=2$}. Models trained with an additional loss at a random exit and gradients through all preceding passes reach that level at $d=4$ \citep[Fig.~4d and App.~D.3]{p261019768}.

Allowing a state to evolve briefly after its own answer is available helps later positions. An early exit in a language model raises the same issue when it limits which representations future tokens can retrieve from the cache (Section~\ref{sec:cache-readout}).

\paragraph{Corrections and new errors.}
The oracle in Think-at-Hard allocates extra computation to initially incorrect token predictions \citep{p251108577}. A policy without access to the target risks revising answers that were already correct. Following \citet[Eq.~21]{p260921383}, let $C_r$ denote a correct prediction at pass $r$ and let $A_r=\Pr(C_r)$. For predictions scored on the same items and targets,
\begin{equation}
    A_s-A_r =
    \Pr(\neg C_r,C_s)-\Pr(C_r,\neg C_s),
    \label{eq:answer-turnover}
\end{equation}
where the first term is the fraction of items corrected and the second is the fraction with new errors. On 128 ARC-Challenge questions scored by option label, Huginn-3.5B answered 27 correctly at pass 24 and 27 at pass 32 \citep[Table~7]{p260921383}. Yet eleven answers changed. Three errors were corrected, three correct answers became wrong, and five answers switched between incorrect options. A policy that kept the three correct answers at risk and continued on all three questions that benefited could reach $30/128$ across these exits.

The two terms in Equation~\eqref{eq:answer-turnover} also explain why extra passes help one model and hurt another. Between passes one and six, Ouro-1.4B and its Thinking variant both correct 7.0\% of next-token predictions, but they introduce errors at 2.4\% and 9.1\% of positions, respectively \citep[Table~6]{p261018127}. Each rate uses all scored positions within a prompt set and then averages over five sets. The resulting changes of $+4.6$ and $-2.1$ percentage points describe predictions given the true prefix. In free generation, an early change can also alter the inputs to every subsequent prediction.
\section{Language, Reasoning, and Agents}\label{sec:05}

The effect of an extra pass is easiest to isolate when a language model scores a fixed set of answers in the same context. During generation, a change to one token alters the context for every token that follows. If the model uses tools, a different call can also change the evidence it receives.

We begin with predictions from a fixed context, then turn to complete solutions and interactions with an environment. Table~\ref{tab:language-contrasts} distinguishes experiments that vary inference depth from those that change how the model learns or represents a solution.

\begin{table*}[t]
\caption{Experimental designs for studying how language models use additional depth.}
\label{tab:language-contrasts}
\comparisonlayout[1.10]
\setlength{\tabcolsep}{5pt}
\begin{tabularx}{\linewidth}{@{}L{.207\linewidth}YY@{}}
\toprule
\textbf{Model} & \textbf{Experimental comparison} & \textbf{Question addressed} \\
\midrule
\textbf{Huginn}\par\citep{p250205171}
& Vary depth and the number of examples in the ARC-Challenge prompt.
& How do examples in the prompt affect the depth at which accuracy levels off? \\
\addlinespace
\textbf{Ouro}\par\citep{p261034639}
& Replace early attention queries with later ones from the same or a different two-hop question.
& Can a later query correct an error or redirect retrieval to a particular entity? \\
\addlinespace
\textbf{LOTUS}\par\citep{p260631779}
& Train on GSM8K derivations represented in parallel latent positions or in words.
& How do training and the representation of a solution affect accuracy and latency? \\
\addlinespace
\textbf{LoopCoder-v2}\par\citep{p260618023}
& Train and evaluate a separate model at each depth on software tasks.
& Which model solves the most tasks when training and test depths match? \\
\addlinespace
\textbf{MiMiMo}\par\citep{p261213385}
& On DeepSWE, share experts across passes or use separate experts at the same execution depth.
& At fixed depth per token, how does sharing affect success when response lengths can vary? \\
\bottomrule
\end{tabularx}
\end{table*}

\subsection{Language modeling and the use of context}

On a multiple-choice question, an extra pass can raise the probability of the correct answer without changing the top choice. Accuracy improves across questions only if the correct answer moves into first place more often than it loses that position.

On ARC-Challenge, the number of passes can determine which of two models scores higher. A conventional Transformer and Huginn were each trained on 180 billion tokens. The conventional model scores 26.96\%, while Huginn scores 23.72\% with one pass and 29.18\% with 32 \citep[Table~4]{p250205171}. Comparing the two depths within Huginn isolates the effect of extra passes. The comparison across models also changes the architecture and potentially the training cost per token.

How long the gains persist depends on the prompt. In a separate analysis of unnormalized accuracy on ARC-Challenge, Huginn's performance levels off after roughly 8--12 passes with no examples, after 20 with one example, and after 32 with 25--50 examples \citep[Fig.~9]{p250205171}. Adding demonstrations gives the model both more examples to draw on and more text to search. Either could increase the value of another pass.

\paragraph{Retrieval and recommendation.}
In document retrieval, a written reasoning trace can supply information that an encoder might otherwise have to infer from the query. Loop2Vec tests whether this extra text helps a single-pass encoder more than a multipass encoder. On Bright, the authors measure the quality of the top ten results using nDCG@10. Adding a trace raises the score by 0.0485 for a contrastively trained single-pass Ouro-1.4B encoder and by 0.0140 for its separately trained multipass counterpart. With trace distillation, the corresponding changes are $+0.0220$ and $-0.0088$ \citep[Tables~2 and~5]{p261207682}. In both settings, the 95\% bootstrap interval includes zero for the multipass gain but excludes it for the difference in gains.

As \citet{p261207682} point out, the recurrent encoder may already infer much of the trace's content, or it may struggle to use additional text. One way to distinguish these explanations would be to supply an essential fact only in the added text and test whether changing that fact changes which document ranks first.

In recommendation, the model can generate its own query to search a user's history. LoopGR predicts a likely next item and uses that prediction to revise its representation of past interactions \citep[Sec.~4]{p261034157}. A student trained to run for fewer cycles can learn these revisions from a teacher that runs for longer. On Sports and Outdoors, a four-cycle student distilled from a 16-cycle teacher achieves a Recall@10 of 0.0479, compared with 0.0456 for the teacher \citep[Table~6]{p261034157}. At a batch size of one, the student takes 49.82\,ms and the teacher 211.08\,ms. Evaluating the teacher at four cycles would help separate the effect of distillation from that of running fewer cycles.

\subsection{Composing facts and executing algorithms}\label{sec:composition}

In LoopGR, a tentative prediction guides a second look at the same history. In multi-hop retrieval, the result of one search determines which fact to retrieve next. A model may know both $a\to b$ and $b\to c$ yet fail to retrieve $c$ when asked about $a$. The distinction between storing facts and combining them is evident in two synthetic tasks. On CAPO, recurrent and conventional models of comparable size store similar numbers of individual facts \citep[Sec.~6]{p251025741}. The recurrent models have a clearer advantage on MANO, where a small set of arithmetic operations generates many chains of dependent computations.

\paragraph{Learning to use an intermediate result.}
To test whether a model can combine familiar facts in new ways, \citet{p261121921} withhold selected intermediate entities from two-hop training examples but retain the individual facts. Their Baton models use the distribution from the first lookup to form a weighted average of token embeddings for the second. Even when the distribution concentrates on the correct entity, the next step can fail to use its embedding to retrieve the answer.

The training objective affects how reliably Baton-Q0 uses the intermediate entity. With absolute positions and a loss on the answer alone, both peak and final accuracy on held-out compositions average 99\% across six seeds. With next-token training, accuracy averages 78\% at its peak and 49\% at the end \citep[Table~2]{p261121921}. The authors measure the peak using a 250-epoch moving average and the final score over the last 500 epochs. Supplying the correct intermediate embedding does not prevent the decline \citep[Sec.~5.3]{p261121921}.

\paragraph{When the question names the intermediate entity.}
The distinction between finding an entity and using it also matters for natural language questions. In a two-hop question, the first lookup identifies an intermediate entity, often called the \emph{bridge}, and the second retrieves a fact about it. If extra passes help mainly with the first lookup, naming the bridge in the question should remove much of the gain.

We test this prediction using the initial Ouro-2.6B results released by \citet[Sec.~7]{p261034639} for 2WikiMultiHopQA and MuSiQue. Each original question comes with a reformulation intended to supply the bridge. The two versions have the same two passages in the same order and the same four candidate answers. We rank the candidates by mean log probability per answer token and score the top choice against the released key.

\begin{table*}[t]
\caption{Ouro-2.6B accuracy (\%) on paired questions after one and three passes \citep[Sec.~7]{p261034639}. Each reformulation aims to name the intermediate entity. We report gains in percentage points and compute the difference (original minus reformulated) before rounding. Pointwise 95\% percentile intervals use 10,000 paired bootstrap samples. Some pairs share passages or wording.}
\label{tab:paired-bridge}
\comparisonlayout[1.22]
\setlength{\tabcolsep}{3.5pt}
\begin{tabular*}{\linewidth}{@{\extracolsep{\fill}}lr rrr rrr rr@{}}
\toprule
& & \multicolumn{3}{c}{\textbf{Original question}} & \multicolumn{3}{c}{\textbf{Reformulation}} & \multicolumn{2}{c}{\textbf{Difference in gains}} \\
\cmidrule(lr){3-5}\cmidrule(lr){6-8}\cmidrule(l){9-10}
\textbf{Dataset} & \textbf{Pairs} & Pass 1 & Pass 3 & Gain & Pass 1 & Pass 3 & Gain & Estimate & 95\% CI \\
\midrule
2WikiMultiHopQA & 644 & 79.81 & 92.55 & 12.73 & 81.52 & 95.03 & 13.51 & $-0.78$ & $[-2.95,\,1.40]$ \\
MuSiQue & 461 & 87.20 & 96.96 & 9.76 & 91.32 & 97.83 & 6.51 & $+3.25$ & $[1.30,\,5.42]$ \\
\bottomrule
\end{tabular*}
\end{table*}

On both datasets, three passes outperform one on the original questions and on their reformulations (Table~\ref{tab:paired-bridge}). The same questions often benefit in both forms. Of the 87 original 2WikiMultiHopQA questions on which the third pass corrects a first-pass error, 64 also show a correction on the reformulation. On MuSiQue, the same pattern holds for 27 of the 47 corrected originals.

The gain on MuSiQue is 3.25 percentage points larger for the original questions, partly because they leave more room for improvement. The model initially misses 59 originals and 40 reformulations. Among the 39 pairs it misses in both forms, the third pass corrects 28 originals and 29 reformulations. The difference comes mainly from the 20 pairs in which the first pass misses only the original. The third pass corrects 19 of those errors. The reverse situation, a first-pass error on the reformulation alone, occurs in just one pair.

Some reformulations also change what the question asks. One MuSiQue item asks about term limits in the original and the length of a term in the reformulation, yet both versions share an answer key. We therefore examined 191 pairs in 2WikiMultiHopQA in which a passage title replaces a single span and all surrounding text is identical. The model answers 166 questions correctly in each version at pass one. By pass three, it answers 182 originals and 181 reformulations correctly. Even in this narrower comparison, much of the gain persists when the question names the bridge.

\paragraph{What does a later query encode?}
Reformulating a question changes the information available to the model. Transferring attention queries, as in Section~\ref{sec:04}, tests what the model actually carries from one lookup to the next. \citet{p261034639} first ask whether a query from pass three can correct an error when inserted into pass one. If the query encodes the bridge, transferring it to a different question should also direct retrieval toward the donor question's intermediate entity.

For the first test, the authors select questions the model answers incorrectly at pass one and correctly at pass three. At the final prompt position in every layer, they replace first-pass queries with third-pass queries from the same question or from a randomly reassigned question. Of the initial 1,105 questions, 134 meet the selection criterion for Ouro-2.6B and 176 for Ouro-1.4B. Using queries from the same question raises the correction rate over random reassignment by 14.2 percentage points for the larger model and 1.1 points for the smaller one \citep[Table~6]{p261034639}.

Among 646 additional 2WikiMultiHopQA questions, 110 meet the criterion for the larger model. Queries from the same question correct 31.8\% of these errors, compared with 23.6\% for reassigned queries. The difference is 8.2 percentage points (Bonferroni-adjusted 95\% interval $[1.8,15.5]$).

For the second test, the authors pair questions that Ouro-2.6B answers correctly at pass three. They add the donor's second passage to the recipient's prompt and replace the answer in that passage. Following the donor's bridge, copying its original answer, and answering the recipient's question now lead to distinct candidates.

Across 711 pairs, the model selects the replacement answer 25.7\% of the time with the edited passage alone, 26.2\% with queries from an unrelated question, and 27.7\% with the donor's queries \citep[Sec.~7]{p261034639}. The estimated advantage of donor queries over unrelated queries is 1.5 percentage points, with a Bonferroni-adjusted 95\% interval from $-0.1$ to $3.2$ points. The evidence is stronger for correcting an earlier error on the same question than for transferring the identity of the bridge between questions.

\paragraph{From relations to computational steps.}
The model can attend to both facts on its first pass through a two-hop question, making it difficult to infer when it retrieves each one. A graph task can impose a strict order. In the experiments of \citet{p260321676}, an attention mask allows evidence to move at most one edge per pass. On a ten-edge path, the answer position cannot receive evidence from the far end in the first few passes. Requiring a correct answer this early can interfere with learning to propagate the evidence. At width 256, mean accuracy over five runs on unseen ten-hop paths is 84\% with final supervision, 51\% with supervision at every step, and 50\% with intermediate losses weighted by 0.1 \citep[Table~4]{p260321676}.

A written solution imposes an order on the steps of a calculation. A model that can attend to several facts at once may combine them in a different order or process some in parallel. The length of a derivation can therefore be a poor guide to the depth needed to produce it.

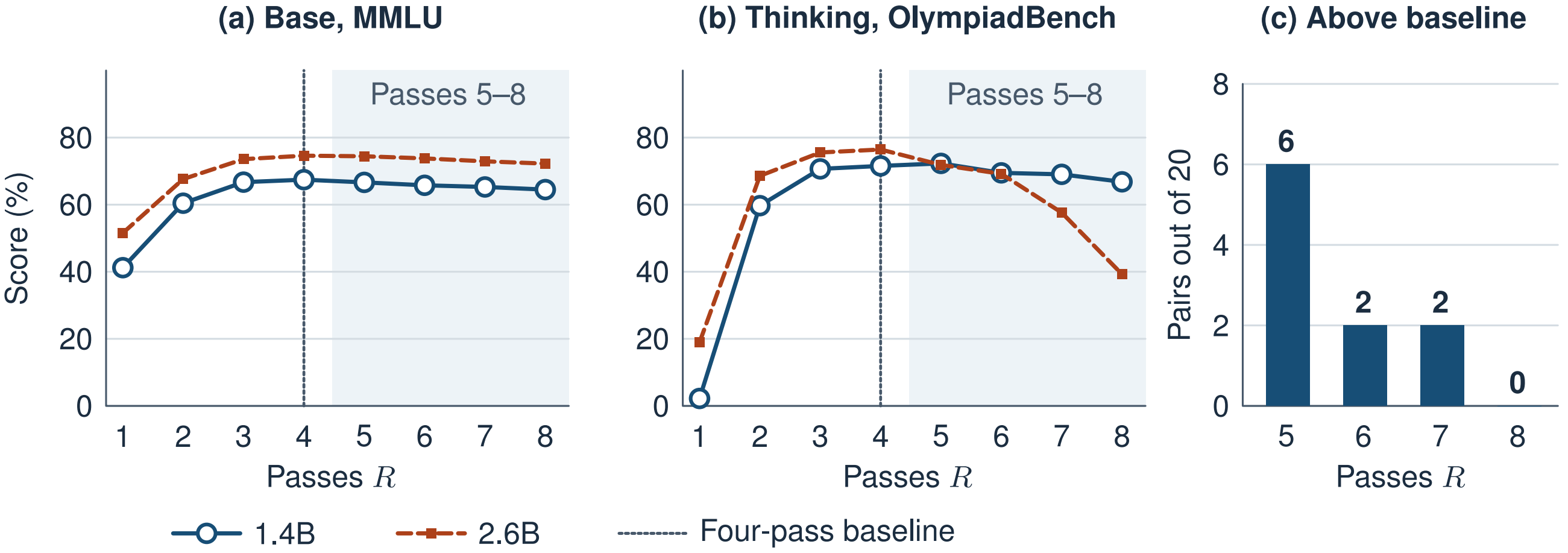
\begin{figure*}[t]
\centering
\resizebox{\linewidth}{!}{%
\begin{tikzpicture}[paper]
\begin{scope}[shift={(27,32)}]
\node[font=\plottitle] at (67,115) {(a) Base, MMLU};
\fill[mist] (67.5,0) rectangle (138,100);
\node[text=slate] at (102,93) {Passes 5--8};
\draw[gridgray] (0,0) -- (138,0);
\node[anchor=east] at (-4,0) {0};
\draw[gridgray] (0,20) -- (138,20);
\node[anchor=east] at (-4,20) {20};
\draw[gridgray] (0,40) -- (138,40);
\node[anchor=east] at (-4,40) {40};
\draw[gridgray] (0,60) -- (138,60);
\node[anchor=east] at (-4,60) {60};
\draw[gridgray] (0,80) -- (138,80);
\node[anchor=east] at (-4,80) {80};
\draw[slate] (0,100)--(0,0)--(138,0);
\draw[slate,densely dotted,line width=.85pt] (59,0)--(59,100);
\node at (5,-9) {1};
\node at (23,-9) {2};
\node at (41,-9) {3};
\node at (59,-9) {4};
\node at (77,-9) {5};
\node at (95,-9) {6};
\node at (113,-9) {7};
\node at (131,-9) {8};
\node at (67,-21) {Passes $R$};
\draw[navy,line width=1.25pt,solid] (5,41.21)--(23,60.43)--(41,66.71)--(59,67.45)--(77,66.64)--(95,65.77)--(113,65.28)--(131,64.49);
\filldraw[draw=navy,fill=white,line width=1.1pt] (5,41.21) circle [radius=2.65pt];
\filldraw[draw=navy,fill=white,line width=1.1pt] (23,60.43) circle [radius=2.65pt];
\filldraw[draw=navy,fill=white,line width=1.1pt] (41,66.71) circle [radius=2.65pt];
\filldraw[draw=navy,fill=white,line width=1.1pt] (59,67.45) circle [radius=2.65pt];
\filldraw[draw=navy,fill=white,line width=1.1pt] (77,66.64) circle [radius=2.65pt];
\filldraw[draw=navy,fill=white,line width=1.1pt] (95,65.77) circle [radius=2.65pt];
\filldraw[draw=navy,fill=white,line width=1.1pt] (113,65.28) circle [radius=2.65pt];
\filldraw[draw=navy,fill=white,line width=1.1pt] (131,64.49) circle [radius=2.65pt];
\draw[burnt,line width=1.25pt,dash pattern=on 4pt off 2pt] (5,51.55)--(23,67.63)--(41,73.57)--(59,74.60)--(77,74.43)--(95,73.79)--(113,72.92)--(131,72.24);
\fill[burnt] (5,51.55) ++(-1.5,-1.5) rectangle ++(3,3);
\fill[burnt] (23,67.63) ++(-1.5,-1.5) rectangle ++(3,3);
\fill[burnt] (41,73.57) ++(-1.5,-1.5) rectangle ++(3,3);
\fill[burnt] (59,74.60) ++(-1.5,-1.5) rectangle ++(3,3);
\fill[burnt] (77,74.43) ++(-1.5,-1.5) rectangle ++(3,3);
\fill[burnt] (95,73.79) ++(-1.5,-1.5) rectangle ++(3,3);
\fill[burnt] (113,72.92) ++(-1.5,-1.5) rectangle ++(3,3);
\fill[burnt] (131,72.24) ++(-1.5,-1.5) rectangle ++(3,3);
\end{scope}
\begin{scope}[shift={(199,32)}]
\node[font=\plottitle] at (67,115) {(b) Thinking, OlympiadBench};
\fill[mist] (67.5,0) rectangle (138,100);
\node[text=slate] at (102,93) {Passes 5--8};
\draw[gridgray] (0,0) -- (138,0);
\node[anchor=east] at (-4,0) {0};
\draw[gridgray] (0,20) -- (138,20);
\node[anchor=east] at (-4,20) {20};
\draw[gridgray] (0,40) -- (138,40);
\node[anchor=east] at (-4,40) {40};
\draw[gridgray] (0,60) -- (138,60);
\node[anchor=east] at (-4,60) {60};
\draw[gridgray] (0,80) -- (138,80);
\node[anchor=east] at (-4,80) {80};
\draw[slate] (0,100)--(0,0)--(138,0);
\draw[slate,densely dotted,line width=.85pt] (59,0)--(59,100);
\node at (5,-9) {1};
\node at (23,-9) {2};
\node at (41,-9) {3};
\node at (59,-9) {4};
\node at (77,-9) {5};
\node at (95,-9) {6};
\node at (113,-9) {7};
\node at (131,-9) {8};
\node at (67,-21) {Passes $R$};
\draw[navy,line width=1.25pt,solid] (5,2.22)--(23,59.70)--(41,70.67)--(59,71.55)--(77,72.30)--(95,69.48)--(113,69.04)--(131,66.81);
\filldraw[draw=navy,fill=white,line width=1.1pt] (5,2.22) circle [radius=2.65pt];
\filldraw[draw=navy,fill=white,line width=1.1pt] (23,59.70) circle [radius=2.65pt];
\filldraw[draw=navy,fill=white,line width=1.1pt] (41,70.67) circle [radius=2.65pt];
\filldraw[draw=navy,fill=white,line width=1.1pt] (59,71.55) circle [radius=2.65pt];
\filldraw[draw=navy,fill=white,line width=1.1pt] (77,72.30) circle [radius=2.65pt];
\filldraw[draw=navy,fill=white,line width=1.1pt] (95,69.48) circle [radius=2.65pt];
\filldraw[draw=navy,fill=white,line width=1.1pt] (113,69.04) circle [radius=2.65pt];
\filldraw[draw=navy,fill=white,line width=1.1pt] (131,66.81) circle [radius=2.65pt];
\draw[burnt,line width=1.25pt,dash pattern=on 4pt off 2pt] (5,18.96)--(23,68.59)--(41,75.56)--(59,76.44)--(77,71.85)--(95,69.19)--(113,57.63)--(131,39.26);
\fill[burnt] (5,18.96) ++(-1.5,-1.5) rectangle ++(3,3);
\fill[burnt] (23,68.59) ++(-1.5,-1.5) rectangle ++(3,3);
\fill[burnt] (41,75.56) ++(-1.5,-1.5) rectangle ++(3,3);
\fill[burnt] (59,76.44) ++(-1.5,-1.5) rectangle ++(3,3);
\fill[burnt] (77,71.85) ++(-1.5,-1.5) rectangle ++(3,3);
\fill[burnt] (95,69.19) ++(-1.5,-1.5) rectangle ++(3,3);
\fill[burnt] (113,57.63) ++(-1.5,-1.5) rectangle ++(3,3);
\fill[burnt] (131,39.26) ++(-1.5,-1.5) rectangle ++(3,3);
\end{scope}
\node[rotate=90] at (1,82) {Score (\%)};
\begin{scope}[shift={(366,32)}]
\node[font=\plottitle] at (45,115) {(c) Above baseline};
\draw[gridgray] (0,0) -- (94,0);
\node[anchor=east] at (-4,0) {0};
\draw[gridgray] (0,24) -- (94,24);
\node[anchor=east] at (-4,24) {2};
\draw[gridgray] (0,48) -- (94,48);
\node[anchor=east] at (-4,48) {4};
\draw[gridgray] (0,72) -- (94,72);
\node[anchor=east] at (-4,72) {6};
\draw[gridgray] (0,96) -- (94,96);
\node[anchor=east] at (-4,96) {8};
\draw[slate] (0,96)--(0,0)--(94,0);
\fill[navy] (7,0) rectangle ++(13,72);
\node[font=\plottitle] at (13,79) {6};
\node at (13,-9) {5};
\fill[navy] (30,0) rectangle ++(13,24);
\node[font=\plottitle] at (36,31) {2};
\node at (36,-9) {6};
\fill[navy] (53,0) rectangle ++(13,24);
\node[font=\plottitle] at (59,31) {2};
\node at (59,-9) {7};
\fill[navy] (76,0) rectangle ++(13,0);
\node[font=\plottitle] at (82,7) {0};
\node at (82,-9) {8};
\node at (47,-21) {Passes $R$};
\node[rotate=90] at (-19,48) {Pairs out of 20};
\end{scope}
\draw[navy,line width=1.25pt] (47,-6)--(67,-6);
\filldraw[draw=navy,fill=white,line width=1.1pt] (57,-6) circle [radius=2.65pt];
\node[anchor=west] at (71,-6) {1.4B};
\draw[burnt,line width=1.25pt,dash pattern=on 4pt off 2pt] (114,-6)--(134,-6);
\fill[burnt] (122.5,-7.5) rectangle ++(3,3);
\node[anchor=west] at (138,-6) {2.6B};
\draw[slate,densely dotted,line width=.9pt] (180,-6)--(200,-6);
\node[anchor=west] at (204,-6) {Four-pass baseline};
\end{tikzpicture}
}
\caption{\textbf{Varying inference depth in Ouro.}
(a) Five-shot MMLU scores for the base models. (b) OlympiadBench scores for the Thinking models. The dotted line marks the four passes used from Stage~1b of pretraining. (c) At each depth we count how often a model exceeds its own four-pass score on the same benchmark. The comparison covers six tasks per base model and four per Thinking model \citep[Tables~10--13]{p251025741}. Counts use the reported scores without a significance test.}
\label{fig:ouro}
\end{figure*}

\subsection{Mathematics and explicit intermediate steps}

In mathematics, both the length of a written derivation and the number of passes per token can vary. We first examine how accuracy changes with depth when the output format is fixed, then consider whether a model can perform some of the written steps internally.

Ouro illustrates why a depth comparison must specify which layers a pass includes. In Stage~1a of pretraining, both model sizes ran a 24-layer block eight times for three trillion tokens. Following training instability, the authors reduced the number of passes to four. The 1.4B model retained the 24 layers, while the 2.6B model used two copies to form a 48-layer block \citep[Table~1 and Sec.~4.3.1]{p251025741}. For the larger model, returning to eight passes at inference doubles the number of layer evaluations relative to Stage~1a, from 192 to 384.

The best inference depth can vary across tasks even for a single checkpoint (Figure~\ref{fig:ouro}). Both base models attain their highest five-shot MMLU scores at four passes. On OlympiadBench, the 1.4B Thinking model peaks at five passes and the 2.6B Thinking model at four. For the 2.6B model, the fourth pass raises OlympiadBench accuracy from 75.56\% to 76.44\% but lowers accuracy on the 2024 American Invitational Mathematics Examination (AIME) from 70.33\% to 64.70\% \citep[Tables~10--13]{p251025741}.

Of the 20 checkpoint--benchmark pairs, six exceed their own four-pass scores at five passes, two at six, two at seven, and none at eight. These counts give the same weight to a 0.01-point increase on HellaSwag as to a much larger gain. Several comparisons also share a checkpoint.

A small change in the mean can also conceal large shifts in opposite directions across tasks. For the 517M-parameter BaseLoop model trained with five passes through four layers, doubling inference depth changes the mean score across eleven benchmarks only from 37.87 to 37.11. Under the authors' grouping, the mean drops from 62.80 to 52.11 on three knowledge benchmarks but rises from 28.52 to 31.49 on eight reasoning benchmarks \citep[Tables~8 and~11]{p260936636}.

\paragraph{Replacing a written derivation.}
A written partial sum can be checked directly. Recovering it from a hidden state is harder, as the readout experiments in Huginn illustrate \citep{p250702199}. One way to shorten the output while retaining the information in a worked solution is to use its intermediate steps as training targets for internal states.

LOTUS assigns tokens from worked solutions to latent positions that the model refines in parallel \citep{p260631779}. On GSM8K with Llama-3.2-3B-Instruct, it achieves 70.0\% accuracy against 71.5\% for explicit reasoning when the written solutions consist of short mathematical expressions. With greedy decoding at batch size one on an H100 NVL, the intermediate computation takes 133.0\,ms on average for LOTUS and 338.8\,ms for written reasoning \citep[Tables~1--2]{p260631779}. Including the prompt and answer brings the times to 181.2 and 384.2\,ms. The speedup falls from $2.55\times$ for reasoning to $2.12\times$ overall.

\subsection{Allocating computation between depth and length}

Replacing written steps with latent computation changes both the number of positions and the work done at each one. A simple way to compare the costs is to count token--layer evaluations. For a response of length $T$, let $R_t$ count the passes at the position used to predict token $t$. The first such position is the last token of the prompt. Summing Equation~\eqref{eq:active-depth} over these $T$ positions gives
\begin{equation}
   W_{\mathrm{out}}=T(P+Q)+B\Summation_{t=1}^{T}R_t .
   \label{eq:language-work}
\end{equation}
The sum excludes all prompt positions except the last. If $P=Q=0$ and every position uses $R$ passes, doubling either $R$ or $T$ doubles $W_{\mathrm{out}}$. A longer sequence also creates more space for intermediate results and more keys to attend to. When $P+Q>0$, each new token incurs the cost of the unshared layers as well. Even at the same $W_{\mathrm{out}}$, two schedules can require different numbers of arithmetic operations.

\paragraph{Accuracy at matched decoding cost.}
\citet[Sec.~3.2]{p260935748} compare four models derived from Qwen3-1.7B-Base using the same post-training data. Alongside a conventional baseline, they test variants based on fixed-depth Ouro, adaptive Ouro, and Huginn. For each output limit from 4K to 16K tokens in steps of 2K, the authors sample 32 responses per problem on AIME 2024--2026. They fit mean accuracy as a function of the logarithm of decoding operations per response.

For the baseline, fitted accuracy rises by 1.79 percentage points per doubling of decoding computation. The gains are 2.12 points for fixed-depth Ouro, 2.27 for adaptive Ouro, and 2.26 for the Huginn variant. Despite the steeper slopes of the recurrent models, the baseline remains more accurate throughout the range of overlapping costs. These slopes measure how accuracy changes as each policy is allowed to generate longer solutions. They cannot identify the steps at which an extra pass would be most useful.

TaH2 trains the model jointly with a controller that predicts the benefit of an extra pass. With a limit of two passes, it gains an estimated 2.74 points per doubling over the same range of output caps. In an extended comparison allowing up to 32K tokens, TaH2 reaches 15.4\% accuracy against 12.0\% for the baseline at 191.7 trillion decoding operations per response \citep[Fig.~4b]{p260935748}. Generating the controller's training targets requires additional computation outside this inference budget.

\paragraph{Time to the first answer token.}
LLoCoT, like LOTUS, refines several latent positions at once. Parallel execution can shorten the delay before the first answer token even if the model performs more arithmetic and uses more memory \citep[pp.~9 and~36]{p261135712}.

On 128 coding prompts, \citet[Table~4]{p261011472} find that a model trained to write out its reasoning takes 3.17 seconds on average to produce the first answer token. LLoCoT takes 0.09 seconds. Total latency falls from 15.16 to 11.47 seconds, so the shorter initial delay accounts for 3.08 of the 3.69 seconds saved, about 83\%. The remaining generation times are similar for written reasoning (11.99 seconds), sequential latent reasoning with NF-CoT (11.72), and LLoCoT (11.38), although answer lengths vary.

The authors time each prompt three times on a single 80\,GB H100 with one active request, excluding tokenization, sampling, and network overhead. Relative to written reasoning, LLoCoT raises peak memory allocation from 3.3 to 6.3\,GiB and estimated arithmetic work from 1.7 to 2.8 trillion floating-point operations. Much of this work runs in parallel. LLoCoT requires two forward calls for reasoning, compared with an average of 81.5 for written reasoning.

\begin{table*}[t]
\caption{Function calling after supervised fine-tuning \citep[Tables~1 and~3a]{p260818171}. Each backbone has a nonrecurrent control and an eight-pass adaptation. Scores average three training seeds per model. BFCL compares the standardized abstract syntax tree of each call with a reference tree. API-Bank scores correctness and parseability separately.}
\label{tab:tool-effects}
\comparisonlayout[1.2]
\begin{tabular*}{\linewidth}{@{\extracolsep{\fill}}llrrrr@{}}
\toprule
& & \multicolumn{2}{c}{\textbf{OLMo-2-1B (\%)}} & \multicolumn{2}{c}{\textbf{Llama-3.2-1B (\%)}} \\
\cmidrule(lr){3-4}\cmidrule(l){5-6}
\textbf{Benchmark} & \textbf{Measure} & Control & Eight passes & Control & Eight passes \\
\midrule
BFCL v3 & Simple calls & 58.1 & 56.1 & 31.2 & 42.1 \\
& Parallel calls & 16.1 & 25.4 & 11.8 & 28.4 \\
\addlinespace[3pt]
API-Bank & Correct calls & 36.2 & 33.7 & 15.8 & 18.2 \\
& Parseable calls & 98.9 & 91.1 & 55.0 & 44.2 \\
\bottomrule
\end{tabular*}
\end{table*}

\paragraph{Monitoring explanations.}
As more computation moves into hidden states, a written explanation may reveal less about how a model reached its answer. \citet{p261002741} test whether a monitor can tell from the explanation that a suggestion in the prompt helped the model answer correctly.

For two Ouro Thinking models, the authors select questions on which the suggestion helps at four, six, and eight passes. They then ask the models to conceal the suggestion. Detection rates fall with depth on logic, science, and engineering questions, but the pattern varies across the other five tasks \citep[Figs.~2--3]{p261002741}. For the looped Nanbeige4.2-3B, the authors find no consistent drop in detection rates relative to nonrecurrent models matched on size or depth \citep[Table~3]{p261002741}.

\subsection{Code generation and software engineering}

For generated code, execution provides an independent test of correctness even when the model omits its reasoning. An otherwise accurate completion can fail every test because of one incorrect argument. LoopCoder adapts a dense model through recurrent pretraining and instruction tuning for cross-file completion, synthesis, execution reasoning, and repository-level tasks \citep{ploopcoder2026}.

LoopCoder-v2 changes how passes exchange information so that adjacent passes can process different positions concurrently \citep{p251024824,p260618023}. At position $i$, a later pass receives the embedding at $i$ and the preceding pass's state at $i-1$. Global attention continues to use first-pass keys and values \citep[Eqs.~1--2]{p260618023}.

For the 7B series, the authors train a separate model at each of four depths. On SWE-bench Verified, the models trained and tested at one through four passes score 43.0\%, 64.4\%, 27.6\%, and 22.4\%, respectively \citep[Table~2]{p260618023}. The two-pass model performs best under this protocol. The comparison in Figure~\ref{fig:ouro} answers a different question by varying inference depth within a single checkpoint.

Even at two passes, the choice of training objective and output format matters. On LiveCodeBench, a variant fine-tuned to generate written reasoning scores 62.3\%, compared with 35.4\% for the instruction-tuned model \citep[Table~4]{p260618023}. The difference may reflect both fine-tuning and the additional reasoning tokens.

When a system can test several candidate programs, it can also vary depth across attempts. \citet[Table~2A]{p261112293} sample four programs from one Huginn checkpoint, either at depth 16 throughout or at depths 8, 12, 20, and 24. On MBPP, the fraction of problems with at least one correct program rises from 31.72\% to 36.23\%. Realizing this gain requires identifying a correct candidate. Although the assigned depths sum to 64 in both cases, the number of layer evaluations also depends on program length.

\subsection{Tool calls and interaction with an environment}

Running a program gives a model a way to check its answer. An agent can also use a tool's output to decide what to do next. When a later call simply takes that output as an argument, the agent can specify both calls in advance. When the value determines which function to call, the agent may need to wait for a reply. A complete plan can express dependencies without revealing how the agent responds to new evidence.

\citet{p260818171} adapt two backbones for function calling with matched fine-tuning data and optimization schedules. On the Berkeley Function Calling Leaderboard (BFCL), a \emph{Simple} item calls one supplied function once, while a \emph{Parallel} item calls it several times with independent arguments. Both recurrent adaptations improve on Parallel items (Table~\ref{tab:tool-effects}). On API-Bank, the fraction of parseable calls falls for both models, yet functional correctness rises for Llama and falls for OLMo.

NESTful tests whether a plan links earlier outputs to later inputs. On the full evaluation, both adapted models and their nonrecurrent controls score zero \citep[Sec.~5]{p260818171}. A separate experiment varies the depth of two Ouro models pretrained with recurrence. On a fixed subset of 500 examples, the fraction solved by executing the predicted calls rises for both models from one to four passes \citep[Fig.~3]{p260818171}. To isolate the ability to track a dependency, one could hold the functions and other arguments fixed while varying which earlier result a later call needs.

\paragraph{Cost over complete interactions.}
More computation per prediction can reduce the number of calls an agent needs. In the \mbox{MiMiMo} study, the original 47-layer model succeeds in 23.0\% of DeepSWE attempts after 87 billion tokens of supervised fine-tuning. Adding an independent copy of a 22-layer block raises the rate to 45.1\%. Sharing experts across the two passes retains most of the gain, with 44.0\% success at the same depth of 69 layers per token \citep[Table~E.1]{p261213385}.

The \mbox{MiMiMo} agent makes about 123 model requests per attempt, compared with 185 for the original model. Both generate similar numbers of tokens per request, so the mean token count per attempt falls from about 122,000 to 83,000. The difference persists on tasks that both agents solve. Under a protocol allowing three attempts per task and a four-hour limit, 47 of the 113 tasks are solved by both agents. Averaging successful attempts within each of those 47 tasks and then weighting each task equally gives 70,000 tokens for \mbox{MiMiMo} and 104,000 for the original agent \citep[Fig.~9 and App.~B]{p261213385}.

To estimate expected work per attempt, we include failures as well as successes. Applying Equation~\eqref{eq:language-work} to the reported means gives roughly $122{,}000\times47$ token--layer evaluations for the original model and $83{,}000\times69$ for \mbox{MiMiMo}. Both totals are about 5.7 million. Shorter interactions almost exactly offset the added depth per token in this comparison. Completion time also includes prompt processing and the wait for tools and the environment to respond.
\section{Vision and Visual Generation}\label{sec:06}

A language model can extend a partial solution by appending tokens. In many vision tasks the model must revise an existing prediction while preserving the parts that are already correct. A single correction can complete a grid puzzle, while changing a few pixels in a segmentation mask can erase a small object. We examine how successive passes direct computation to particular locations and how models combine evidence across frames and camera views.

\subsection{Visual representations under shared weights}
\label{sec:visual-representation}

\paragraph{Weight sharing in visual encoders.}
A visual encoder can revisit an image without reading every pixel on every pass. Perceiver separates access to the input from computation on an array of latent vectors \citep[Sec.~3.1]{p210303206}. With $n$ pixels and $m$ latent vectors, cross-attention to the image requires $mn$ scores per head, while self-attention among the latents requires $m^2$. When $m\ll n$, several latent updates can require fewer attention scores than a single read of the image. The ImageNet model reads the image eight times, with dedicated weights for the first cross-attention module and shared weights for the remaining seven \citep[Sec.~4.1]{p210303206}.

The Sliced Recursive Transformer (SReT) keeps a representation for every patch but limits which patches interact. It partitions $n$ patch tokens into groups that can change between passes \citep{p211105297}. For $g$ equal, disjoint groups, each head computes $g(n/g)^2=n^2/g$ attention scores per pass, excluding special tokens. Grouping reduces the cost of attention. SReT saves parameters separately by sharing attention and feedforward weights within a recursive unit, with distinct nonlinear projections between successive applications.

The effect of sharing on accuracy varies with the width of the encoder. \citet{p260510661} compare a vision Transformer (ViT) with a model that repeats a single block (bViT). Within each row of Table~\ref{tab:vision-width}, the two models have the same width, number of heads, training recipe, and execution depth. At depth twelve, the accuracy gap narrows from 10.1 percentage points at width 384 to 1.0 point at width 768. The number of heads also doubles between rows. In separate ablations on the small model, widening the block helps more than adding heads at the original width or repeating the narrow block beyond twelve passes \citep[App.~A, Fig.~7]{p260510661}.

\begin{table}[t]
\caption{ViT and its weight-sharing variant bViT on \mbox{ImageNet-1K} \citep[Table~1]{p260510661}. We report total parameter counts and the difference in validation accuracy in percentage points (pp), calculated from the published rounded means.}
\label{tab:vision-width}
\comparisonlayout[1.22]
\setlength{\tabcolsep}{2.5pt}
\begin{tabular*}{\linewidth}{@{\extracolsep{\fill}}rrrrr@{}}
\toprule
& & \multicolumn{2}{c}{\textbf{Parameters (M)}} & \textbf{Accuracy (pp)} \\
\cmidrule(lr){3-4}\cmidrule(l){5-5}
\textbf{Width} & \textbf{Depth} & ViT & bViT & bViT $-$ ViT \\
\midrule
384  & 12 & 22.0  & 2.5  & $-10.1$ \\
768  & 12 & 86.6  & 8.6  & $-1.0$ \\
1024 & 24 & 304.3 & 14.6 & $-0.3$ \\
\bottomrule
\end{tabular*}
\end{table}

Although bViT uses the same attention projections on every pass, a head can shift its focus as the patch features change. On ImageNet-S, \citet[Fig.~2]{p260510661} measure how often the patch receiving the most attention from the class token lies inside the object. For bViT-B, this localization rate peaks earlier than classification accuracy on ImageNet-1K. Measuring both on the same images would show how often locating the object precedes identifying it correctly.

\paragraph{Routing parameters, features, and computation.}
A visual encoder can vary which weights it uses, which features it reads out, or which patches it updates. In reViT, the router interpolates the parameters of feedforward experts according to the relative position of each pass in the schedule \citep[Eq.~1]{p261012448}. The second pass lies halfway through a three-pass schedule but only a quarter of the way through a five-pass schedule. Changing the planned depth can therefore change the second update even though all patches and images use the same mixture at a given step.

Soft Mixture-of-Recursions (SoftMoR) combines features instead. The input to the recursive unit determines, for each patch, how much weight to give the representations produced by successive passes \citep{p260700774}. Neighboring patches can draw most of their information from different passes even when they undergo exactly the same number of updates.

MergeOver reduces the number of tokens that receive those updates. Within an SReT stage it merges similar tokens and records the assignments so that it can restore the grid before convolutional pooling \citep{p260813141}. The restored grid has its original dimensions, although two locations can now share the same feature.

\subsection{Visual reasoning and the persistence of an answer}
\label{sec:grid-reasoning}

In the Abstraction and Reasoning Corpus (ARC), a solver infers a transformation from example grids and applies it to a new grid. A solution counts as correct only if every cell matches the target. A pass that fixes many cells but introduces one new error per grid may leave the number of solved grids unchanged.

LoopViT combines global attention with a depthwise convolution in a gated feedforward layer \citep{p260202156}. The convolution operates on spatial tokens, while task tokens exchange information through attention. A learned embedding identifies the pass. The solver can stop when mean predictive entropy across cells falls below a threshold. With $K$ colors and $n$ cells, even a maximally uncertain cell contributes only $(\log K)/n$ to that mean. As the grid grows, the influence of any one cell on the stopping decision diminishes, although one wrong cell still invalidates the entire prediction.

LoopSight gives the model a way to revise one part of a grid while preserving another. It stores the features used to predict the grid in a memory separate from the recurrent core. On each pass, a gate combines the core's proposed features, the current task state, and the previous memory to decide how much to write at each patch and channel \citep{p261128575}. The core can then continue to change without overwriting parts of an earlier solution.

On ARC-AGI-1, replacing a scalar write gate with the full gated memory raises pass@2 from 64.4\% to 67.4\% \citep[Table~2]{p261128575}. Here the two attempts are the two distinct grids with the most votes after task-specific fine-tuning and data augmentation. A query succeeds if either grid matches the target exactly. The score averages over queries within each task and then over tasks.

The authors also track successive predictions on queries from the training tasks, holding each LoopViT and LoopSight checkpoint fixed. LoopSight's exact-grid accuracy stays near its peak even as features in the core change \citep[Fig.~4]{p261128575}. Applying Equation~\eqref{eq:answer-turnover} to whole grids would reveal whether the same grids remain solved or whether the model loses earlier solutions as it finds new ones.

\subsection{Dense prediction and spatial confidence}
\label{sec:dense-prediction}

In segmentation, the current estimate of an object's outline can guide the next update. In loopxDINO, a frozen DINOv2 encoder supplies visual features to a shared decoder whose queries attend to cached keys and values \citep{p261129180}. The predicted mask biases the next cross-attention update toward locations inside the mask. An accurate mask focuses attention on the object, but an incomplete one may make a missing region harder to recover.

On Pascal VOC 2012, two passes of the shared decoder achieve $87.62\%$ mean intersection over union (mIoU), close to the $88.02\%$ of a two-layer untied decoder with a matched feature pyramid \citep[Table~1]{p261129180}. The shared decoder uses 14.85 million trainable parameters, compared with 22.55 million for the untied decoder. Most parameters in both systems belong to the frozen backbone. The shared decoder was trained for four passes, and extending it to eight lowers mIoU to $81.13\%$.

On ADE20K, the two-pass decoder predicts more accurate boundaries than a six-layer decoder but scores lower on region overlap. After six epochs on 4,000 training images, the two models score 49.37\% and 42.54\% on boundary IoU across 1,000 validation images. Their mIoU scores are 18.91\% and 19.38\%, respectively \citep[Sec.~6.2]{p261129180}. The apparent trade-off disappears when depth varies within the recurrent checkpoint. Both metrics improve from one pass to two and decline from two to four.

\paragraph{Two measures of spatial uncertainty.}
A model can be confident at every pixel yet appear uncertain when its predictions are pooled across the image. LoopViT computes entropy at each site and averages the results \citep[Eq.~11]{p260202156}, whereas loopxDINO averages the logits before computing entropy \citep[Eq.~24]{p261129180}.

Let $z_i$ be the logits at site $i$ and $h(z)$ the entropy of $\operatorname{softmax}(z)$. For $n$ sites, omitting normalization and numerical safeguards gives
\begin{equation}
\begin{aligned}
 H_{\mathrm{site}} &= \frac{1}{n}\Summation_{i=1}^{n}h(z_i),\\
 H_{\mathrm{pool}} &= h\openTall \frac{1}{n}\Summation_{i=1}^{n}z_i\closeTall .
\end{aligned}
\label{eq:spatial-entropy}
\end{equation}
Consider two classes with logits $(a,-a)$ on one half of the image and $(-a,a)$ on the other. As $a$ grows, the prediction at every pixel becomes more confident and $H_{\mathrm{site}}$ tends to zero. The opposite logits cancel, leaving $H_{\mathrm{pool}}$ at $\log 2$, the same value as if every pixel were maximally uncertain. A stopping rule based on pooled entropy can request another pass even on a perfectly segmented image.

\subsection{Video reasoning and multiview geometry}
\label{sec:video-geometry}

\paragraph{Temporal reasoning.}
In video, a model may miss a brief event because it falls between sampled frames or because the model misinterprets the order of the frames. Denser sampling can help in the first case. In the second, the model may benefit from examining the same frames again.

VLoop encodes the sampled video once and caches the keys and values of the video prefix. A repeated middle segment of the language decoder updates the question tokens and a set of latent slots. On each pass, these positions can issue new queries to the same video \citep{p261140542}. The authors count only the additional loops, so their zero-loop condition corresponds to $R=1$ here. It retains the latent slots, keeping the space for intermediate results fixed.

To identify questions that require temporal information, the authors compare a larger model's performance on ordered frames with its performance on shuffled frames, a single frame, or no video. They rank questions by the advantage of the ordered sequence. Across six benchmarks, VLoop leads Qwen2.5-VL by 3.3 percentage points overall and by 8.1 points on the top 5\% of questions in this ranking \citep[Fig.~5]{p261140542}. With VLoop's weights fixed, the first additional pass accounts for most of the gain from depth. Its learned exit policy also outperforms random selection with the same depth frequencies \citep[Fig.~7]{p261140542}.

Revising the query to a video can cost far less than revising the video representation. Using the same training data and 16 frames, \citet[Fig.~6 and App.~E]{p261140542} train variants that repeat different parts of the computation. Two extra passes over the question and latent slots increase estimated inference FLOPs by $2.4\%$ over a baseline that includes visual encoding, prompt processing, and a ten-token answer. Including the video tokens raises the overhead to $57\%$ for similar accuracy. Updating only the latent slots yields little improvement.

Streaming puts a different demand on memory. As new frames arrive, the model must preserve evidence from earlier frames that may no longer be available. In RecurrentVLM, each recurrent layer computes keys and values from its outputs for use by the same layer on the next group of frames \citep[Sec.~3]{p261125210}. After 2,500 training steps, the model tracks a ball through 50 swaps in 99 of 100 shell games. Disabling the recurrent cache at inference reduces that count to 30 \citep[Table~4]{p261125210}. Here the cache carries information across groups of frames, whereas VLoop revisits a fixed set of sampled frames within one evaluation.

\paragraph{Revising a geometric estimate.}
When several views of a scene are available together, a model can revisit them to refine its estimate of the scene geometry. It can carry the estimate from pass to pass in latent features or as explicit geometric quantities. In D\'ej\`aView, a shared block alternates attention within and across views to predict scene depth, camera rays, and pose \citep[Secs.~3.3--3.5]{p260530215}. During training, the authors sample a pass count for each batch and supervise the final estimate.

Each D\'ej\`aView pass receives the endpoints of an interval on a unit time axis. Doubling the planned pass count halves the span of each update. For example, after four passes a model scheduled for eight is only halfway through that axis, whereas a model scheduled for four has reached the end. To measure progress within a single run, the authors read out successive states without altering the schedule. Metrics for the estimated 3D points and camera poses improve on average over the trained range \citep[Fig.~3]{p260530215}.

The Looped Foundation Transformer (LoFT) carries latent features through one recurrent stage and explicit geometric estimates through a second \citep{p261212494}. During feature aggregation, each frame exchanges information with its temporal neighbors on local passes and with all other frames on global passes. The local window widens as computation proceeds. In the second stage, camera tokens carry estimates of pose and field of view from one pass to the next. The network can take a partial step toward a proposed pose using the geometry of rigid transformations and refine the result on the next pass.

The benefit of a wider local window varies with the sequence. On the same 81 SpatialBench scenes, increasing the initial window radius from one to three frames reduces absolute trajectory error from 0.5453 to 0.3743 for densely sampled full sequences. On medium-length sequences sampled at stride two, the error rises from 0.2039 to 0.2482 \citep[Table~5]{p261212494}. The sequences differ in both length and frame spacing. The window affects only local updates, since global updates already permit comparisons between any pair of frames.

\paragraph{Extending the range of geometric information.}
Global attention lets two views exchange information even if the cameras share no visible landmarks. Estimating their relative orientation may still require composing rotations through other views. LoopMap isolates this operation in a synthetic ring of cameras. Each pair of overlapping views contributes one link, or hop. A small model receives the relative rotations for these links directly, removing the need to infer them from pixels \citep[Sec.~5 and App.~H]{p261210865}. The model's \emph{reach} is the largest $r$ for which it recovers poses on at least 90\% of test rings at every distance from one to $r$ hops.

A single pass through four global attention layers reaches three hops. A four-layer model trained with one to eight passes reaches 32 hops in 13 passes and 64 hops in 26--27 passes. The longest path required in training was 32 hops. In the graph task of Section~\ref{sec:composition}, a mask limits propagation to one edge per step. Here every view can attend to every other view, and the model's reach grows by about 2.4 hops per pass on average.

For real images, the authors ask the converse question. Given a set of views, how many passes does the model need to estimate their poses? Two views are linked if their covisibility score is at least 0.1. The \emph{graph radius} is the smallest number of hops in which some view can reach every other view. A scene has radius one, for instance, if one camera shares enough of its view with every other camera. The radius describes the input, while reach describes the model.

Let $e_\ast$ denote the lowest aligned trajectory error in a 32-pass run. The authors record the first pass whose error comes within $\max(0.05e_\ast,0.001)$ of $e_\ast$. After adjustment for dataset, view order, and view count, the model needs an average of 2.2 passes at radius one and 3.7 at radius seven or greater to reach this tolerance \citep[Fig.~3 and App.~I]{p261210865}.

Extra passes improve pose estimates even when a single view overlaps every other view. On scenes solved by all methods, the authors report the dataset-adjusted area under the cumulative pose-error curve up to $5^\circ$ (AUC@5). At radius one, AUC@5 rises from 75.5 on the first pass to 83.9 at the adaptive exit of the same run. At radius seven or greater, it rises from 63.0 to 81.2 \citep[Fig.~3 and App.~I]{p261210865}.

The paired questions in Table~\ref{tab:paired-bridge} suggest a similar interpretation. Naming the intermediate entity can shorten a chain of lookups, much as a central view shortens the path between cameras. Extra passes still help in both settings. These gains are consistent with refinement, although accuracy alone cannot identify the operation responsible. The synthetic camera experiment offers a complementary test of composition because the length of the shortest path is known and can be varied independently of the pass count.

\subsection{Recurrent computation within a generator}
\label{sec:visual-generation}

\paragraph{Denoiser calls and shared-block calls.}
A reconstruction model revisits the same observations. In diffusion and flow-based generation, each sampling step changes the image that the model will see next. The model can still refine a representation several times between such changes. During denoiser call $s$, the noisy sample and conditioning input stay fixed while the model applies a shared block $R_s$ times. Looped-DiT, for instance, updates both image and text representations inside the block \citep{p260940305}. Only the final readout returns a prediction to the sampler.

Let $S$ count denoiser calls along one sampling trajectory for one guidance branch, including any additional evaluations required by the integrator. Call $s$ runs $P$ prefix layers, $R_s$ passes through $B$ layers, and $Q$ suffix layers. The total number of layer evaluations is
\begin{equation}
    D_{\mathrm{gen}}=S(P+Q)+B\Summation_{s=1}^{S}R_s .
    \label{eq:gen-depth}
\end{equation}
Equation~\eqref{eq:gen-depth} extends the count for one call in \citet[Eq.~5]{p261017877}. It omits projections and differences in cost per layer. Doubling $S$ at a fixed mean pass count doubles the number of layer evaluations. Doubling every $R_s$ adds fewer evaluations whenever $P+Q>0$, since the layers outside the block still run only once per call. The two choices also change what the model sees. An extra pass revisits the current sample, whereas a sampler step changes it and may require several denoiser calls.

\begin{figure*}[t]
\centering
\resizebox{\linewidth}{!}{%
\begin{tikzpicture}[paper]
\node[leftlabel] at (0,112) {Checkpoint};
\node[font=\plottitle] at (137,112) {FID reduction};
\draw[slate] (137,5) -- (137,101);
\draw[slate] (113.00,5)--++(0,-2);
\node at (113.00,-4) {$-10$};
\draw[slate] (137.00,5)--++(0,-2);
\node at (137.00,-4) {$0$};
\draw[slate] (161.00,5)--++(0,-2);
\node at (161.00,-4) {$10$};
\draw[slate] (93,5)--++(88,0);
\node[font=\plottitle] at (260,112) {Precision change (pp)};
\draw[slate] (260,5) -- (260,101);
\draw[slate] (236.00,5)--++(0,-2);
\node at (236.00,-4) {$-10$};
\draw[slate] (260.00,5)--++(0,-2);
\node at (260.00,-4) {$0$};
\draw[slate] (284.00,5)--++(0,-2);
\node at (284.00,-4) {$10$};
\draw[slate] (216,5)--++(88,0);
\node[font=\plottitle] at (402,112) {Recall change (pp)};
\draw[slate] (402,5) -- (402,101);
\draw[slate] (378.00,5)--++(0,-2);
\node at (378.00,-4) {$-10$};
\draw[slate] (402.00,5)--++(0,-2);
\node at (402.00,-4) {$0$};
\draw[slate] (426.00,5)--++(0,-2);
\node at (426.00,-4) {$10$};
\draw[slate] (358,5)--++(88,0);
\draw[gridgray,line width=.4pt] (0,103)--(461,103);
\draw[gridgray,line width=.4pt] (0,83)--(461,83);
\draw[gridgray,line width=.4pt] (0,63)--(461,63);
\draw[gridgray,line width=.4pt] (0,43)--(461,43);
\draw[gridgray,line width=.4pt] (0,23)--(461,23);
\node[anchor=west] at (0,93) {LoopSiT-B/2};
\fill[burnt] (137,90) rectangle (108.296,96);
\node[anchor=east] at (105.296,93) {$-11.96$};
\fill[burnt] (260,90) rectangle (243.440,96);
\node[anchor=east] at (240.440,93) {$-6.9$};
\fill[burnt] (402,90) rectangle (396.960,96);
\node[anchor=east] at (393.960,93) {$-2.1$};
\node[anchor=west] at (0,73) {LoopREPA-B/2};
\fill[navy] (137,70) rectangle (149.456,76);
\node[anchor=west] at (152.456,73) {$+5.19$};
\fill[navy] (260,70) rectangle (266.720,76);
\node[anchor=west] at (269.720,73) {$+2.8$};
\fill[burnt] (402,70) rectangle (393.360,76);
\node[anchor=east] at (390.360,73) {$-3.6$};
\node[anchor=west] at (0,53) {LoopREG-B/2};
\fill[navy] (137,50) rectangle (159.488,56);
\node[anchor=west] at (162.488,53) {$+9.37$};
\fill[navy] (260,50) rectangle (295.040,56);
\node[anchor=west] at (298.040,53) {$+14.6$};
\fill[burnt] (402,50) rectangle (372.480,56);
\node[anchor=east] at (369.480,53) {$-12.3$};
\node[anchor=west] at (0,33) {LoopREG-L/2$^{*}$};
\fill[navy] (137,30) rectangle (139.448,36);
\node[anchor=west] at (142.448,33) {$+1.02$};
\fill[navy] (260,30) rectangle (285.680,36);
\node[anchor=west] at (288.680,33) {$+10.7$};
\fill[burnt] (402,30) rectangle (372.720,36);
\node[anchor=east] at (369.720,33) {$-12.2$};
\node[anchor=west] at (0,13) {LoopREG-XL/2};
\fill[navy] (137,10) rectangle (138.296,16);
\node[anchor=west] at (141.296,13) {$+0.54$};
\fill[navy] (260,10) rectangle (279.440,16);
\node[anchor=west] at (282.440,13) {$+8.1$};
\fill[burnt] (402,10) rectangle (381.360,16);
\node[anchor=east] at (378.360,13) {$-8.6$};
\end{tikzpicture}
}
\caption{\textbf{A third pass improves FID for four of the five models but lowers recall for all five.}
Positive values indicate improvement. We subtract three-pass Fr\'echet Inception Distance (FID) from two-pass FID. Precision and recall changes are in percentage points (three passes minus two). Each row corresponds to a checkpoint trained with two passes and evaluated with 250 denoiser calls per image \citep[Table~1]{p261017877}. $^{*}$L/2 estimates rely on aggregate results because the original evaluation files were unavailable \citep[App.~A]{p261017877}.}
\label{fig:image-depth}
\end{figure*}
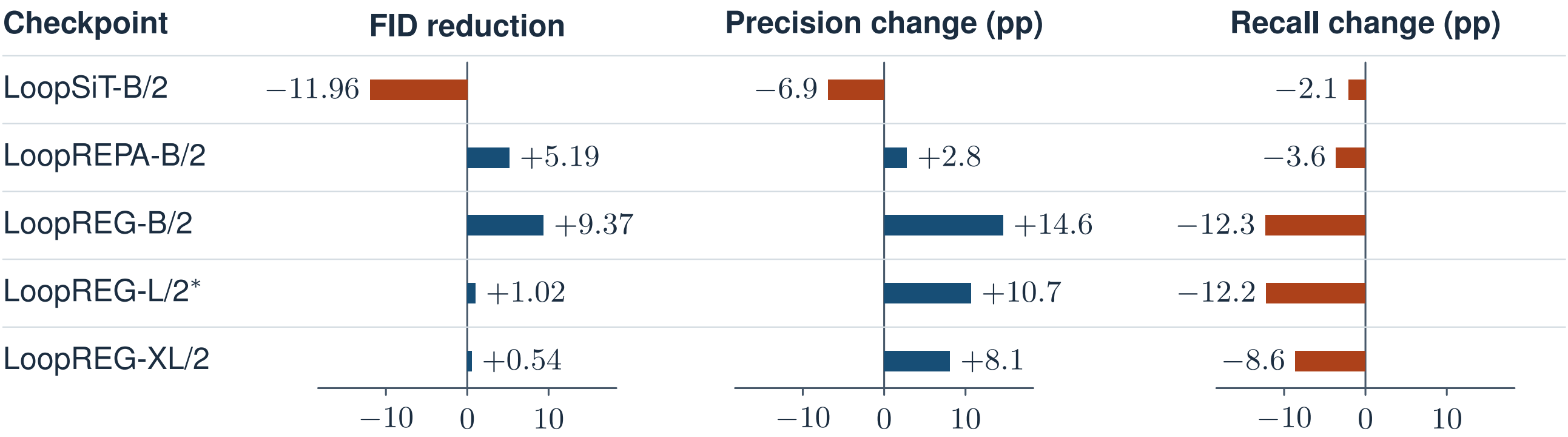

In LoopREG, for example, a schedule with three passes at diffusion times $t\geq0.6$ and two at $t<0.6$ averages 2.416 passes per call. Relative to three passes throughout, it reduces applications of the recurrent core by 19.47\% but total block evaluations by only 4.17\% \citep[App.~D.2]{p261017877}.

\paragraph{Comparisons at fixed budgets.}
Looped-DiT applies a five-block segment four times between two stacks of six blocks, giving 32 block evaluations from 17 distinct blocks \citep{p260940305}. With exclusive self-attention (XSA), Looped-DiT scores 59.1 on average, 3.9 points above the MiniT2I baseline with standard attention at 55.2 (Table~\ref{tab:dit-controls}). The two models have the same parameter count, but Looped-DiT uses more computation in both training and inference.

At 32 block evaluations with deep supervision, the ranking depends on the attention mechanism. With standard attention, Looped-DiT trails the untied model by 0.6 points (57.5 versus 58.1). XSA projects each head's output away from the token's own value direction \citep[Eqs.~5--6]{p260940305}. This change raises the looped score by 1.6 points and the untied score by 0.7, leaving Looped-DiT ahead by 0.3 points (59.1 versus 58.8).

\begin{table*}[t]
\caption{Cost and generation quality of B/32 denoisers \citep[Tables~2, 4, 5, and~8]{p260940305}. We report training cost per sample per step and inference cost per denoiser call. Scores are means over DPG-Bench, PRISM-Bench, \mbox{T2I-CoReBench}, and SpatialGenEval. The last column gives the change from standard to exclusive self-attention (XSA). The last two rows use deep supervision (DS) at depth 32. Dashes mark variants outside the XSA comparison.}
\label{tab:dit-controls}
\comparisonlayout
\begin{tabular*}{\linewidth}{@{\extracolsep{\fill}}lrrrrrr@{}}
\toprule
& & \multicolumn{2}{c}{\textbf{Cost (GFLOPs)}} & \multicolumn{3}{c}{\textbf{Mean benchmark score}} \\
\cmidrule(lr){3-4}\cmidrule(l){5-7}
\textbf{Denoiser} & \textbf{Parameters (M)} & Training & Inference & Standard & XSA & Change \\
\midrule
MiniT2I       & 260 & 441  & 146 & 55.2 & 55.1 & $-0.1$ \\
Wider         & 489 & 805  & 268 & 58.6 & -- & -- \\
Deeper        & 473 & 809  & 267 & 57.7 & -- & -- \\
\addlinespace[3pt]
Deeper, DS    & 473 & 1246 & 267 & 58.1 & 58.8 & $+0.7$ \\
Looped, DS    & 260 & 1246 & 267 & 57.5 & 59.1 & $+1.6$ \\
\bottomrule
\end{tabular*}
\end{table*}

With a single checkpoint, the model can spend a fixed inference budget on more recurrent passes or on more denoising steps. At approximately equal FLOPs per image, four passes per call outperform a single pass with more denoising steps on all four benchmarks \citep[Fig.~6]{p260940305}. For the tested sampler and resolution, this ordering holds across the reported budgets.

\paragraph{Supervising a shared representation.}
The benefit of repeating the denoiser can change with the training objective. LoopREG aligns the output of the recurrent segment with features extracted from the clean image by a frozen visual teacher \citep{p261017877}. The model denoises a semantic token alongside the image representation, giving the shared block a prediction to refine in each space.

Consider two B/2 checkpoints trained with two passes for class-conditional ImageNet generation at $256\times256$. With the sampler fixed at 250 calls, a third pass raises Fr\'echet Inception Distance (FID, lower is better) from 34.45 to 46.41 for LoopSiT, which predicts image velocity alone. For LoopREG, FID falls from 14.71 to 5.34 \citep[Table~1]{p261017877}.

LoopREG changes both the supervision and the semantic input. LoopREPA helps distinguish their contributions because it retains feature alignment but omits the semantic token. Its FID also improves, from 21.93 to 16.74, so a semantic token is unnecessary for the gain in this setting.

A lower FID can coincide with poorer coverage of the reference distribution. Recall falls on the third pass for all five checkpoints in Figure~\ref{fig:image-depth}, including the four whose FID improves. For LoopREG-B/2, recall drops from 0.631 to 0.508 while precision rises from 0.650 to 0.796. By these measures, more of the generated samples resemble real images, but they cover less of the variation in the reference data.

When LoopREG-B/2 is trained with four passes, a third pass improves both FID (from 93.86 to 44.20) and recall (from 0.644 to 0.713). The metrics diverge again when the model exceeds its training depth. From pass four to pass five, FID falls from 13.24 to 5.87 and recall from 0.634 to 0.552 \citep[App.~H.1]{p261017877}. Recall peaks at three passes, whereas FID continues to improve through six.

\paragraph{Learning a range of depths.}
In Elastic Looped Transformers (ELT), the longest run serves as a teacher for earlier predictions \citep[Sec.~4, Figs.~7--8]{p260409168}. A sampled intermediate exit shares the initial passes of the full run and receives both task supervision and a target derived from the final prediction. Gradients do not propagate through that target. The authors test this approach in masked image generation, image diffusion, and parallel video decoding.

Distill to Loop uses a separate pretrained generator as the teacher. Each intermediate target lies between the student's previous estimate of image velocity and the teacher's estimate. Training treats the previous estimate as constant when computing gradients. The final target equals the teacher's output \citep{p261131977}. As in D\'ej\`aView, a continuous depth coordinate lets the model vary the size of its updates. A change in planned depth can then alter intermediate states even when the sampler takes the same steps.

\paragraph{Allocating passes across an image.}
A high-resolution image may need more work in some regions than in others. LoopHR processes every window to a common minimum depth, then continues on a fraction of the windows whose image tokens changed most \citep{p261209152}. The fraction grows within each sampling stage, and a reference trajectory helps preserve smooth regions. A useful control would update a random set of eligible windows of the same size at each step, keeping the reference trajectory fixed.

\paragraph{From images to masked text.}
Masked text generation poses a similar allocation problem. The model can spend extra computation on the tokens still to be predicted or on the context used to predict them. In dLoop, the partially masked sequence stays fixed while the model repeats six middle layers. It chooses which tokens to reveal only after processing the final layers. Reverting selected states just before those layers tests which positions need to retain the extra update.

On the first 700 GSM8K test problems, \citet[Table~3]{p261126275} apply this intervention throughout decoding. Retaining the update only at undecided positions gives 73.14\% accuracy in 24.96 denoising steps on average, compared with 71.43\% in 26.10 steps when only prompt and committed positions retain the update. Accuracy reaches 74.43\% with the full update and falls to 70.86\% when all positions revert.

Relative to reverting every position, retaining the update at undecided positions adds 2.28 points and retaining it elsewhere adds 0.57. The joint gain of 3.57 points exceeds their sum. Reverting a state after the update still allows masked tokens to read revised features at other positions during the computation. Skipping the update from the outset would remove that source of information.
\section{Multimodal and Specialized Models}\label{sec:07}

Two questions about the same image may require attention to different details. If a model encodes the image once, it can reuse the resulting features for both questions. Conditioning the encoder on the question lets the model revisit the relevant details, but it may then have to process the image again for each question.

\begin{figure*}[t]
\centering
\resizebox{\linewidth}{!}{%
\begin{tikzpicture}[paper]
  \node[leftlabel] at (0,184) {Input to the model};
  \node[font=\plottitle] at (179,184) {State updated each pass};
  \node[font=\plottitle] at (291,184) {Readout};
  \node[font=\plottitle] at (407,184) {After the loop};
  \draw[slate] (0,175) -- (466,175);
  \foreach \h in {150,92,29}{
    \draw[chartarr] (104,\h) -- (124,\h);
    \draw[fill=mist,draw=navy,line width=.75pt] (126,\h-13) rectangle (232,\h+13);
    \draw[-{Stealth[length=3.5pt]},navy,line width=.95pt]
      (211,\h+13) -- (211,\h+21) -- (147,\h+21) -- (147,\h+13);
    \draw[chartarr] (232,\h) -- (248,\h);
    \draw[chartarr] (335,\h) -- (354,\h);
  }
  \node[leftlabel] at (0,155) {(a) LoopLook};
  \node[anchor=west] at (0,143) {Image and question};
  \node[align=center,text=navy] at (179,150) {Visual features};
  \node[align=center] at (291,150) {Features fused\\across passes};
  \node[align=center] at (407,150) {Generate the\\answer};
  \draw[gridgray] (0,123) -- (466,123);
  \node[leftlabel] at (0,97) {(b) Looped-DiT};
  \node[anchor=west] at (0,85) {Sample, time, prompt};
  \node[align=center,text=navy] at (179,92) {Image and text\\features};
  \node[align=center] at (291,92) {Denoising\\prediction};
  \node[align=center] at (407,92) {Update the\\noisy sample};
  \node[leftlabel] at (0,34) {(c) RD-VLA};
  \node[anchor=west] at (0,22) {Observation and goal};
  \node[align=center,text=navy] at (179,29) {Action features};
  \node[align=center] at (291,29) {Proposed\\action sequence};
  \node[align=center] at (407,29) {Act and take a\\new observation};
  \foreach \h/\lab in {92/Updated sample and time,29/New observation}{
    \draw[burnt,line width=.8pt,dash pattern=on 3pt off 2pt,-{Stealth[length=3.6pt]}]
       (407,\h-13)--(407,\h-24)--(44,\h-24)--(44,\h-13);
    \node[fill=white,inner xsep=4pt,text=burnt] at (225,\h-24) {\lab};
  }
  \draw[gridgray] (0,59) -- (466,59);
\end{tikzpicture}
}
\caption{\textbf{Recurrent computation in perception, generation, and control.}
Solid return arrows repeat an update on a fixed input. Dashed arrows lead to a new input.
(a) LoopLook uses the question to guide visual processing \citep{p261030824}.
(b) Looped-DiT updates image and text features before the sampler changes the noisy sample \citep{p260940305}.
(c) RD-VLA refines a proposed sequence of actions before the robot moves \citep{p260207845}.}
\label{fig:clocks}
\end{figure*}
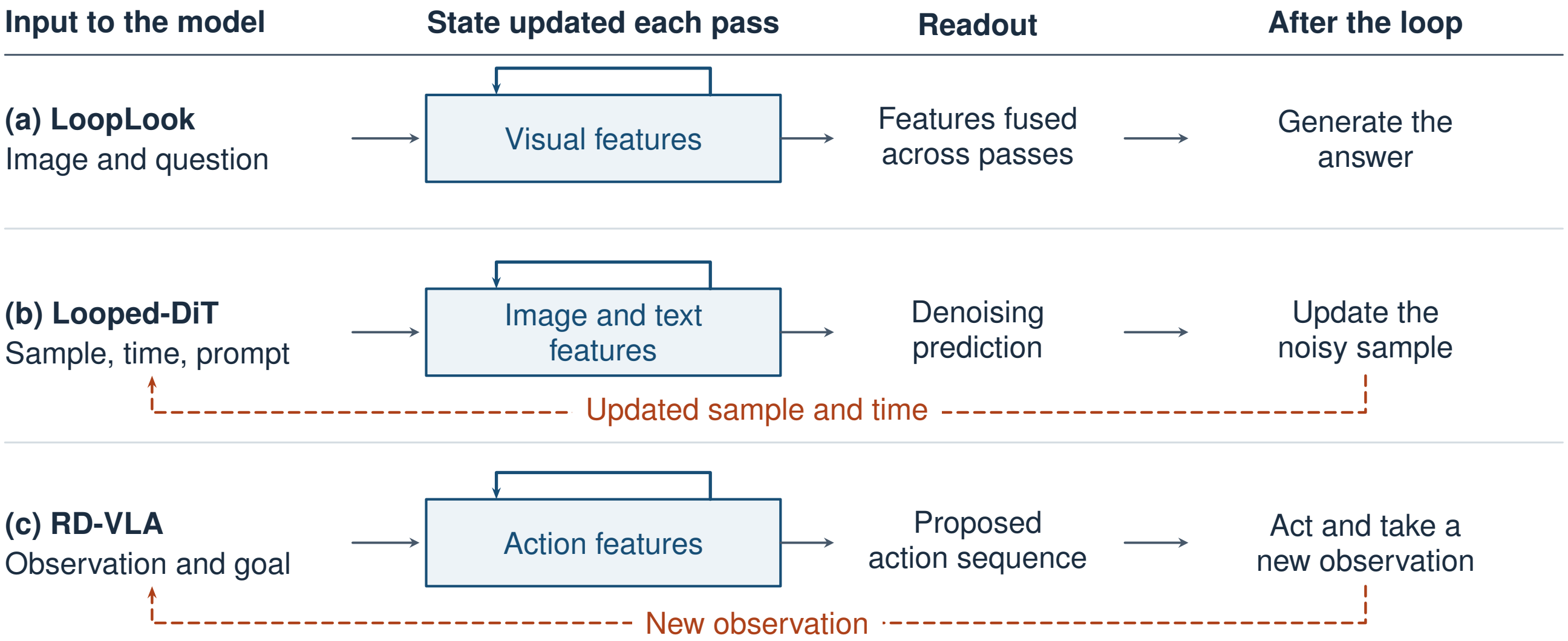

Where the recurrent block sits determines what information can guide an update and how often the model must repeat it. Figure~\ref{fig:clocks} compares recurrence in a visual encoder, a denoiser, and an action predictor. Similar choices arise in speech processing and in models of scientific data.

\subsection{Vision and language}
\label{sec:vision-language}

\paragraph{Access to the question.}
A dual-encoder retrieval system can index images before the first text query arrives. Recursive CLIP preserves this property by repeating blocks within the vision encoder or within both encoders separately \citep{p261034563}. The authors vary the number of distinct blocks and the number of passes while holding their product fixed. Even when an image passes through the same four blocks three times, its embedding remains independent of the query.

Even in a single network that receives both the image and the question, the visual representation can remain independent of the question. Suppose the image tokens come first and every operation, including gating and input injection, respects causal order. On the first pass, the image tokens can use only the image prefix. By induction, the same holds on every subsequent pass \citep[Proposition~1]{p261119827}. At any fixed depth, the question can affect how the decoder reads the visual states without changing their contents.

When the question can influence visual states, a further issue is whether the model uses those changes for retrieval. Alternating the order of image and text makes some converted models sensitive to the query, yet freezing later visual updates barely affects their diagnostic scores \citep[Fig.~3]{p261119827}. In LoopVL, image and instruction tokens can attend to one another from the first pass \citep[Sec.~2.1]{p260938426}. To test how this access contributes to retrieval, \citet[Fig.~4]{p261119827} replace the second-pass image states of a retrieval-adapted LoopVL-1B with those for the same image paired with a different query. They leave the text states intact.

The authors draw diagnostic candidate pools from the Massive Multimodal Embedding Benchmark (MMEB-v2). Over two seeds, the substitution reduces the top-1 retrieval hit rate by an average of 11.1 percentage points on A-OKVQA and 9.8 on RefCOCO. On CIRR, where the query specifies a change to a reference image, the hit rate changes by only $+0.1$ points.

\paragraph{Reliance on a trained pass.}
A model can come to rely on a second pass even when a separately trained single-pass model performs just as well. On a 16-dataset subset of MMEB-v2, removing the second pass from a causal model converted from Qwen3.5-2B costs 1.27 points. Yet the intact two-pass model scores 0.47 points below a single-pass control on average \citep[Tables~1--2]{p261119827}. Removing a pass tests how much the trained model relies on it, whereas training the control tests what the model could have learned with one pass.

The full MMEB-v2 evaluation covers 78 datasets. It uses top-1 hit rates for image and video tasks and normalized discounted cumulative gain at rank five for document tasks, all on a 0--100 scale. In one run, the converted model scores 64.14, compared with 64.60 for the control. The native two-pass LoopVL-1B scores 43.19, compared with 38.96 for its single-pass control, which trained for longer. Architecture and pretraining differ between the two comparisons.

\paragraph{Conditioning the visual encoder.}
LoopLook gives the question direct influence over a recurrent segment of the visual encoder. The instruction embedding, a summary of the current visual state, and the pass index jointly determine how the segment processes the image \citep{p261030824}. A gate selects one depth for the entire image. A separate router combines states from the completed passes with different weights for each visual token. Two patches can receive the same number of updates yet draw most of their information from different passes.

Running the recurrent block in the visual encoder adds work before generation begins. On an RTX 5090 at the 300K resolution setting, adding LoopLook to Qwen2.5-VL-3B raises time to the first token from 67.2 to 71.6\,ms. Decoding takes 21.6\,ms per token for the unmodified model and 21.7\,ms for LoopLook. For 64 generated tokens, total latency rises from 1.425 to 1.435 seconds \citep[Table~4]{p261030824}.

\paragraph{Reusing the language backbone.}
A recurrent language backbone can use intermediate predictions to guide training or decide which tokens need more computation. RecursiveVLM uses separate visual and textual connectors to combine states from several depths. During training, it gives extra weight to tokens whose cross-entropy increases from one pass to the next \citep{p260209080}. MoR-MLLM selects which positions make another pass through each group of shared layers \citep{p261008830}.

LoopZip uses attention patterns from two applications of a shared layer to decide which visual tokens to keep. It adjusts the retained value vectors to approximate the original attention outputs \citep{p261122728}. Waiting for a second pass can reveal a token overlooked on the first, but it leaves fewer layers to benefit from the shorter sequence.

\subsection{Speech recognition, audio perception, and synthesis}
\label{sec:speech}

\paragraph{Frame-level updates.}
An audio encoder can revisit a frame without waiting for new audio, much as a vision encoder can revisit an image patch. The Universal Speech Transformer learns when to stop updating each frame without an explicit depth embedding \citep{zhao2020ust}. Another approach repeats the middle segment of a Whisper encoder a fixed number of times \citep[Fig.~1 and Table~2]{p260609357}. In the L1 group, word error rates on LibriSpeech test-other are 4.92\%, 4.94\%, and 5.30\% for five, ten, and twenty passes. Each score comes from a separate training run with the same number and width of distinct layers.

A prediction at one frame can also help the model interpret the next. The Loop Audio Recurrent Model (LARM) uses a shared connectionist temporal classification (CTC) head to predict a distribution over tokens at each frame \citep{p260604678}. It projects those distributions and shifts them forward by one frame. The next pass combines the shifted predictions with the encoder outputs and the original acoustic features.

LARM conditions each update on the current depth and the position within a four-pass supervision interval. Word error falls from one supervised exit to the next. With less training data, however, it can rise between these exits \citep[Fig.~1]{p260604678}. Evaluating only at supervised depths would miss this risk for a model that can stop at any pass.

\paragraph{Question-conditioned audio processing.}
A transcript that accurately conveys what was said may omit how fast or how loudly someone spoke. In AdaLoop, the question guides both the interpretation of the recording and the amount of computation spent on it \citep{p261006949}. Between the audio encoder and the language model, audio features attend to the question while groups of attention heads process different temporal windows. Each pass contributes to a cumulative stopping signal and to the representation that the language model reads.

On MMAR with Qwen2.5-Omni-7B, AdaLoop averages 5.7 passes on questions about signal properties and 2.6 on questions about semantic content. Removing the question from the halting unit lowers mean accuracy \citep[Fig.~2 and Table~2]{p261006949}. The two categories may contain different recordings, so the gap in depth could reflect the clips as well as the questions. A more direct test would pair questions about the same clip, matching answer format and baseline difficulty. Varying the question only at the halting unit would help separate depth selection from audio interpretation.

\paragraph{Synthesis with a fixed number of block calls.}
Even with a fixed amount of computation per sample, speech quality can vary with the order in which the blocks run (Section~\ref{sec:order}). \citet{p260929768} compare two passes through a stack of nine blocks with two consecutive applications of each block. In the first schedule, eight other transformations separate the uses of a block. In the second, each block acts directly on its own output. Both require 18 block evaluations per guidance branch at each sampling step (Equation~\eqref{eq:gen-depth}).

On Seed-TTS at 32 sampling steps, switching from cycling to consecutive reuse lowers Whisper's mean word error rate per synthesized utterance from 2.60\% to 2.03\%. The predicted speech quality score (UTMOS), however, falls from 3.90 to 3.75. On LibriSpeech-PC, word error rises from 2.14\% to 2.26\%, with a paired 95\% bootstrap interval for the difference that includes zero. At four steps, the schedules differ by just 0.05 and 0.10 percentage points in word error rate on Seed-TTS and LibriSpeech-PC, respectively \citep[Secs.~4.2--4.3]{p260929768}.

The sampling budget also affects which part of the network benefits most from repetition. Holding size and depth fixed, the authors move six repeated blocks from the beginning of the model to the end. At 32 steps this lowers word error by 0.17 points on Seed-TTS and 0.14 on LibriSpeech-PC. At four steps, the same change raises word error by 3.44 and 5.97 points, respectively \citep[Secs.~4.2--4.3]{p260929768}.

\subsection{Embodied models and action prediction}
\label{sec:embodied}

For a robot, both the choice of action and the time it takes to make that choice can affect task success. The scene may change while a vision-language-action (VLA) model computes its next move. Once executed, the action also determines what the robot observes next. Evaluating predictions on recorded scenes misses both effects.

\paragraph{Action refinement.}
Recurrent-Depth VLA (RD-VLA) extracts visual and task features once per observation. A recurrent Transformer head uses these features, learned queries, and the robot's proprioceptive state to refine a proposed sequence of actions, called an \emph{action chunk} \citep{p260207845}. The robot can revise the entire sequence several times before taking a new measurement.

RD-VLA makes two decisions before the robot moves. The action head stops refining its proposal when the squared distance between successive proposals falls below a tolerance. A separate binary policy then compares the number of iterations with a threshold. If refinement took many iterations, the robot executes a shorter action sequence \citep[Eqs.~7--8]{p260207845}. The robot receives feedback sooner but may have to call the model more often.

On LIBERO, RD-VLA averages 7.93 passes under the binary policy labeled $5\times10^{-4}$ \citep[Table~II]{p260207845}. Relative to the twelve fixed passes used as a reference by \citet[Table~16]{azizi2026}, the policy saves about 34\% of the passes. Eight fixed passes achieve a similar success rate, however, and the reduction from eight to 7.93 is less than 1\% (Table~\ref{tab:adaptive-controls}). Estimating the cost of an entire episode requires knowing how often the policy calls the model and how the reported mean weights calls, episodes, and tasks (Section~\ref{sec:adaptation}).

\begin{table*}[t]
\caption{Adaptive policies and two fixed depths for each model. For LoopLook (Qwen2.5-VL-3B), accuracy is averaged over MMStar, V$^\ast$, and HallusionBench, and depth is averaged over questions \citep[Table~5]{p261030824}. RD-VLA averages success over four LIBERO suites. Its adaptive policy uses the binary rule labeled $5\times10^{-4}$ \citep[Table~II]{p260207845}.}
\label{tab:adaptive-controls}
\comparisonlayout[1.23]
\begin{tabular*}{\linewidth}{@{\extracolsep{\fill}}lrrrr@{}}
\toprule
& \multicolumn{2}{c}{\textbf{LoopLook}} & \multicolumn{2}{c}{\textbf{RD-VLA}} \\
\cmidrule(lr){2-3}\cmidrule(l){4-5}
\textbf{Policy} & Mean visual passes & Accuracy (\%) & Mean action passes & Success (\%) \\
\midrule
Adaptive & 1.89 & 68.5 & 7.93 & 92.5 \\
Nearest fixed depth & 2.00 & 67.9 & 8.00 & 92.6 \\
Higher fixed depth & 4.00 & 69.1 & 12.00 & 93.0 \\
\bottomrule
\end{tabular*}
\end{table*}

\paragraph{Revisiting the observation.}
VeloLoop revises the visual features themselves. On each pass its encoder returns to the same observation embeddings but interprets them using memory from the previous pass \citep{p261139287}. A flow-based action decoder can reuse the resulting features throughout sampling.

On 56 held-out Tabletop-1.1k demonstrations, the mean absolute error in arm joint angles is the same to two decimal places ($3.24^\circ$) at one, two, and three passes through a single checkpoint. At a batch size of one on a shared GPU, median latency including ten flow steps rises from 84 to 94\,ms between one and three passes \citep[Table~2]{p261139287}. A separate experiment favors training with several supervised readouts, although the learning-rate schedules also differ and only one training seed is available. The authors tested the physical robot in a single session at three passes, leaving the effect of a shorter delay on task success unmeasured.

\paragraph{Scheduling vision and action separately.}
\citet{p261125595} assign separate depths to the video and action experts in LoopedWAM. The model caches video features for the current observation and runs the action expert at every sampling step. Increasing the depth of each expert by one adds a single video pass per observation but $S$ action passes over $S$ sampling steps. Latency also reflects how long each expert takes per pass \citep[Eq.~4]{p261125595}.

In a separate study, \citet{p261136219} introduce the similarly named Looped-WAM, whose action expert can stop at a different depth on each denoising step. Its gate learns from the exit that minimizes action loss plus a depth penalty on each training example. Both systems can revise an action without a new observation.

\paragraph{Choosing among candidate trajectories.}
A planner that proposes several trajectories must also decide which one to follow. In LoopDrive, replacing four independent scoring blocks with one block applied eight times reduces the model from 21 to 18 million parameters. With a recurrent scene encoder and trajectory decoder in both systems, the Predictive Driver Model Score (PDMS) on the NAVSIM validation split falls from 91.5 to 90.9 \citep[Table~5a]{p261206316}.

To isolate the choice among trajectories, the authors give both scorers the same 64 candidates per scene. The recurrent scorer achieves a PDMS of 90.8, compared with 91.5 for the untied scorer. Penalties for an at-fault collision or leaving the drivable area can reduce the score to zero. The recurrent scorer selects a zero-point trajectory in 618 scenes, compared with 522 for the untied scorer \citep[Table~9]{p261206316}. As in code generation (Section~\ref{sec:05}), the quality of the proposals and the ability to select among them make separate contributions to performance.

\subsection{Scientific sequences and inverse problems}
\label{sec:scientific}

\paragraph{Which intermediate states are useful?}
A protein encoder often produces a representation before the downstream task is known. The most informative pass can vary with that task. In a six-pass version of \mbox{recAMPLIFY} trained for 100,000 steps, zero-shot prediction of contacts between residues on CASP16 peaks at the final pass. Supervised probes for protein fold, cellular localization, and stability peak at the fourth or fifth pass \citep[Fig.~3b]{p261026747}. Both the targets and the readouts change across these tasks, so either could account for the difference.

A model can also combine representations from several depths. For a given input, let $p_r$ be the weight assigned to state $H^{(r)}$, with $p_r\geq 0$ and $\Summation_r p_r=1$. The combined state and the weighted mean depth are
\begin{equation}
 \overline{H}=\Summation_{r=1}^{R}p_r H^{(r)},\qquad
 \bar r=\Summation_{r=1}^{R}r\,p_r .
 \label{eq:mixture-depth}
\end{equation}
The weighted mean describes how the readout combines states. Computing the mixture still requires reaching the deepest state with positive weight. In the halt-only variant of \mbox{recAMPLIFY}, $\bar r$ averages 3.57 \citep[Sec.~5.1]{p261026747}. With eight layers in the block and two on either side, this gives a weighted depth of $2+8\times3.57+2\approx33$ layers. The reported evaluation computes all six states and takes $2+8\times6+2=52$ layer applications. Sampling an exit as the model runs could save computation, but the readout would receive one sampled state in place of the mixture.

For a single task, comparing predictions across passes can reveal which errors the extra computation corrects. In RNA base-pair prediction, most of the improvement comes from higher recall. On bpRNA, Eco-RNA's F1 score rises from 73.10\% at the first pass to 75.40\% at the fourth. Recall rises from 65.31\% to 68.62\%, while precision moves from 83.00\% to 83.67\%. Four more passes bring F1 to 75.48\% \citep[Table~A5]{p261013106}.

When only some tokens receive further updates, both token selection and the features computed for those tokens can affect accuracy. The bioMoR study compares four ways to incorporate biological knowledge into a classifier of gene-expression profiles. At four passes, supplying this information to the embeddings, attention, and router together gives the highest macro-F1 on all four datasets. Supplying it only to the router gives a mean rank of 3.5 among four methods, with first place best \citep[Fig.~5]{p260806727}. Changes to the embeddings and attention also alter the states the router receives, making it difficult to isolate the contribution of routing.

\paragraph{When can an early prediction be supervised?}
Image reconstruction offers a common target for predictions at every depth. In magnetic resonance imaging, several images can agree with the measurements from an undersampled scan. The model has to infer missing detail while remaining consistent with the observed signal. LoopMR alternates between an update that encourages agreement with the measurements and a shared Transformer that revises the image using the current discrepancy and features retained from earlier iterations \citep{p261114947}.

At a fixed depth of twelve iterations, sharing the 8.35M-parameter Restormer block raises mean structural similarity (SSIM) from 0.9257 to 0.9265 on ten CC359 test volumes at tenfold undersampling \citep[Table~IV]{p261114947}. Sharing a convolutional block of similar size in E2E-VarNet instead lowers SSIM from 0.9169 to 0.9141.

The effect of doubling the number of iterations depends on whether the model was trained at the longer depth. Models trained for twelve and 24 iterations with a shared Restormer both attain 0.9265 at their respective endpoints. When the twelve-iteration model receives supervision only at the final training iteration, extending it to 24 iterations at inference lowers SSIM by 0.024 \citep[Fig.~7]{p261114947}.

Supervising every intermediate image reduces peak SSIM from 0.9265 to 0.9255 but limits the subsequent drop to 0.0012. It also improves early estimates. By the fourth iteration, SSIM is within 0.004 of the best score achieved with final supervision alone.

Comparing image reconstruction with graph reachability (Section~\ref{sec:composition}) helps explain why intermediate supervision can have opposite effects. Each reconstruction estimates the same image, so an early error can guide the next revision. On a graph, the evidence needed for the answer may still be several edges away. Requiring a prediction before that evidence arrives may favor local cues over learning to propagate information along the path.

\subsection{Adaptive depth at a fixed mean pass count}
\label{sec:adaptation}

When several depths yield useful predictions, allocating extra passes to selected inputs can improve the average score. An allocation policy might favor tasks that benefit most from extra depth, or it might identify difficult examples within each task. Visual question answering lets us estimate how much a policy can gain from knowing only which benchmark a question comes from.

We use published LoopLook results (Table~\ref{tab:adaptive-controls}) to separate these effects. Following work on random routing \citep{p240618665}, we compare adaptive execution with randomized schedules, first matching the overall budget and then matching each benchmark's budget separately.

\begin{figure*}[t]
\centering
\resizebox{\linewidth}{!}{%
\begin{tikzpicture}[paper]
\path[use as bounding box] (0,-4) rectangle (467,232);
\node[anchor=west,text=ink,font=\plottitle] at (0.000,226.000) {(a) LoopLook, overall score};
\draw[gridgray] (29.000,92.000) -- (213.000,92.000);
\node[anchor=east,text=ink,font=\plotfont] at (24.000,92.000) {62};
\draw[gridgray] (29.000,120.000) -- (213.000,120.000);
\node[anchor=east,text=ink,font=\plotfont] at (24.000,120.000) {64};
\draw[gridgray] (29.000,148.000) -- (213.000,148.000);
\node[anchor=east,text=ink,font=\plotfont] at (24.000,148.000) {66};
\draw[gridgray] (29.000,176.000) -- (213.000,176.000);
\node[anchor=east,text=ink,font=\plotfont] at (24.000,176.000) {68};
\draw[gridgray] (29.000,204.000) -- (213.000,204.000);
\node[anchor=east,text=ink,font=\plotfont] at (24.000,204.000) {70};
\draw[slate] (29.000,204.000) -- (29.000,92.000);
\draw[slate] (29.000,92.000) -- (213.000,92.000);
\node[rotate=90] at (4,148) {Mean accuracy (\%)};
\node[anchor=center,text=ink,font=\plotfont] at (29.000,82.000) {1};
\node[anchor=center,text=ink,font=\plotfont] at (89.000,82.000) {2};
\node[anchor=center,text=ink,font=\plotfont] at (149.000,82.000) {3};
\node[anchor=center,text=ink,font=\plotfont] at (209.000,82.000) {4};
\node[anchor=center,text=ink,font=\plotfont] at (121.000,69.000) {Mean visual passes};
\draw[slate,densely dotted,line width=.7pt] (82.400,92.000) -- (82.400,204.000);
\draw[ink,dash pattern=on 3.3pt off 2pt,line width=1pt] (29.000,108.800)--(33.338,125.600)--(42.013,138.200)--(76.078,177.400)--(97.675,187.200)--(119.273,190.467)--(153.338,193.267)--(187.403,195.600)--(209.000,191.400);
\draw[navy,line width=1.15pt] (29.000,108.800)--(89.000,174.600)--(209.000,191.400);
\fill[navy] (29.000,108.800) circle[radius=2.25pt];
\fill[navy] (89.000,174.600) circle[radius=2.25pt];
\fill[navy] (149.000,176.000) circle[radius=2.25pt];
\fill[navy] (209.000,191.400) circle[radius=2.25pt];
\filldraw[fill=burnt,draw=white,line width=.55pt] (82.400,183.000) ++(0,3.9)--++(3.9,-3.9)--++(-3.9,-3.9)--++(-3.9,3.9)--cycle;
\draw[rulegray] (0.000,59.000) -- (215.000,59.000);
\node[anchor=west,text=ink,font=\plottitle] at (0.000,50.000) {Mean of 1.89 passes};
\node[anchor=east,text=ink,font=\plottitle] at (215.000,50.000) {Accuracy};
\draw[navy,line width=1.15pt] (2.000,35.000) -- (21.000,35.000);
\node[anchor=west,text=ink,font=\plotfont] at (29.000,35.000) {One shared schedule};
\node[anchor=east,text=ink,font=\plotfont] at (215.000,35.000) {67.4\%};
\draw[ink,dash pattern=on 3.3pt off 2pt,line width=1pt] (2.000,21.000) -- (21.000,21.000);
\node[anchor=west,text=ink,font=\plotfont] at (29.000,21.000) {Schedule by benchmark};
\node[anchor=east,text=ink,font=\plotfont] at (215.000,21.000) {68.3\%};
\filldraw[fill=burnt,draw=white,line width=.55pt] (11.500,7.000) ++(0,3.9)--++(3.9,-3.9)--++(-3.9,-3.9)--++(-3.9,3.9)--cycle;
\node[anchor=west,text=ink,font=\plotfont] at (29.000,7.000) {Adaptive per question};
\node[anchor=east,text=ink,font=\plotfont] at (215.000,7.000) {68.5\%};
\draw[rulegray] (227.000,0.000) -- (227.000,230.000);
\node[anchor=west,text=ink,font=\plottitle] at (239.000,226.000) {(b) LoopLook, adaptive minus randomized};
\node[anchor=west,text=ink,font=\plottitle] at (239.000,121.000) {(c) RD-VLA, adaptive minus fixed (8 passes)};
\draw[gridgray] (328.000,148.000) -- (328.000,212.000);
\node[anchor=center,text=slate,font=\plotfont] at (328.000,140.000) {\(-4\)};
\draw[gridgray] (352.000,148.000) -- (352.000,212.000);
\node[anchor=center,text=slate,font=\plotfont] at (352.000,140.000) {\(-2\)};
\draw[slate] (376.000,148.000) -- (376.000,212.000);
\node[anchor=center,text=slate,font=\plotfont] at (376.000,140.000) {\(0\)};
\draw[gridgray] (400.000,148.000) -- (400.000,212.000);
\node[anchor=center,text=slate,font=\plotfont] at (400.000,140.000) {\(2\)};
\draw[gridgray] (424.000,148.000) -- (424.000,212.000);
\node[anchor=center,text=slate,font=\plotfont] at (424.000,140.000) {\(4\)};
\draw[gridgray] (448.000,148.000) -- (448.000,212.000);
\node[anchor=center,text=slate,font=\plotfont] at (448.000,140.000) {\(6\)};
\node[anchor=west,text=ink,font=\plotfont] at (239.000,202.000) {MMStar};
\fill[navy] (376.000,198.000) rectangle (440.992,206.000);
\node[anchor=west,fill=white,inner sep=1pt] at (443.992,202.000) {$ +5.4 $};
\node[anchor=west,text=ink,font=\plotfont] at (239.000,180.000) {V$^\ast$};
\fill[burnt] (376.000,176.000) rectangle (365.956,184.000);
\node[anchor=east,fill=white,inner sep=1pt] at (362.956,180.000) {$ -0.8 $};
\node[anchor=west,text=ink,font=\plotfont] at (239.000,158.000) {HallusionBench};
\fill[navy] (376.000,154.000) rectangle (377.860,162.000);
\node[anchor=west,fill=white,inner sep=1pt] at (380.860,158.000) {$ +0.2 $};
\draw[gridgray] (328.000,25.000) -- (328.000,111.000);
\node[anchor=center,text=slate,font=\plotfont] at (328.000,17.000) {\(-4\)};
\draw[gridgray] (352.000,25.000) -- (352.000,111.000);
\node[anchor=center,text=slate,font=\plotfont] at (352.000,17.000) {\(-2\)};
\draw[slate] (376.000,25.000) -- (376.000,111.000);
\node[anchor=center,text=slate,font=\plotfont] at (376.000,17.000) {\(0\)};
\draw[gridgray] (400.000,25.000) -- (400.000,111.000);
\node[anchor=center,text=slate,font=\plotfont] at (400.000,17.000) {\(2\)};
\draw[gridgray] (424.000,25.000) -- (424.000,111.000);
\node[anchor=center,text=slate,font=\plotfont] at (424.000,17.000) {\(4\)};
\draw[gridgray] (448.000,25.000) -- (448.000,111.000);
\node[anchor=center,text=slate,font=\plotfont] at (448.000,17.000) {\(6\)};
\node[anchor=west,text=ink,font=\plotfont] at (239.000,101.000) {Spatial};
\fill[burnt] (376.000,97.000) rectangle (323.200,105.000);
\node[anchor=east,fill=white,inner sep=1pt] at (320.200,101.000) {$ -4.4 $};
\node[anchor=west,text=ink,font=\plotfont] at (239.000,79.000) {Object};
\fill[navy] (376.000,75.000) rectangle (388.000,83.000);
\node[anchor=west,fill=white,inner sep=1pt] at (391.000,79.000) {$ +1.0 $};
\node[anchor=west,text=ink,font=\plotfont] at (239.000,57.000) {Goal};
\fill[navy] (376.000,53.000) rectangle (407.200,61.000);
\node[anchor=west,fill=white,inner sep=1pt] at (410.200,57.000) {$ +2.6 $};
\node[anchor=west,text=ink,font=\plotfont] at (239.000,35.000) {Long};
\fill[navy] (376.000,31.000) rectangle (383.200,39.000);
\node[anchor=west,fill=white,inner sep=1pt] at (386.200,35.000) {$ +0.6 $};
\node[anchor=center,text=ink,font=\plotfont] at (352.000,2.000) {Change in score (percentage points)};
\end{tikzpicture}
}
\caption{\textbf{Adaptive depth compared with randomized and fixed schedules.}
(a) Each curve gives the best expected accuracy at a given mean depth for the indicated set of randomized schedules. We average accuracy over benchmarks and depth over questions. Circles mark fixed depths and the diamond marks the adaptive policy. An equal mixture of two and four passes outperforms three fixed passes.
(b) Bars show adaptive accuracy minus the best randomized accuracy at the same mean depth \emph{within} each benchmark \citep[Fig.~5, Tables~5 and~9]{p261030824}.
(c) On LIBERO we compare the success rates of the binary RD-VLA policy and eight fixed passes \citep[Table~II]{p260207845}. All calculations use rounded published results, and the mixtures are retrospective comparisons.}
\label{fig:adaptive}
\end{figure*}
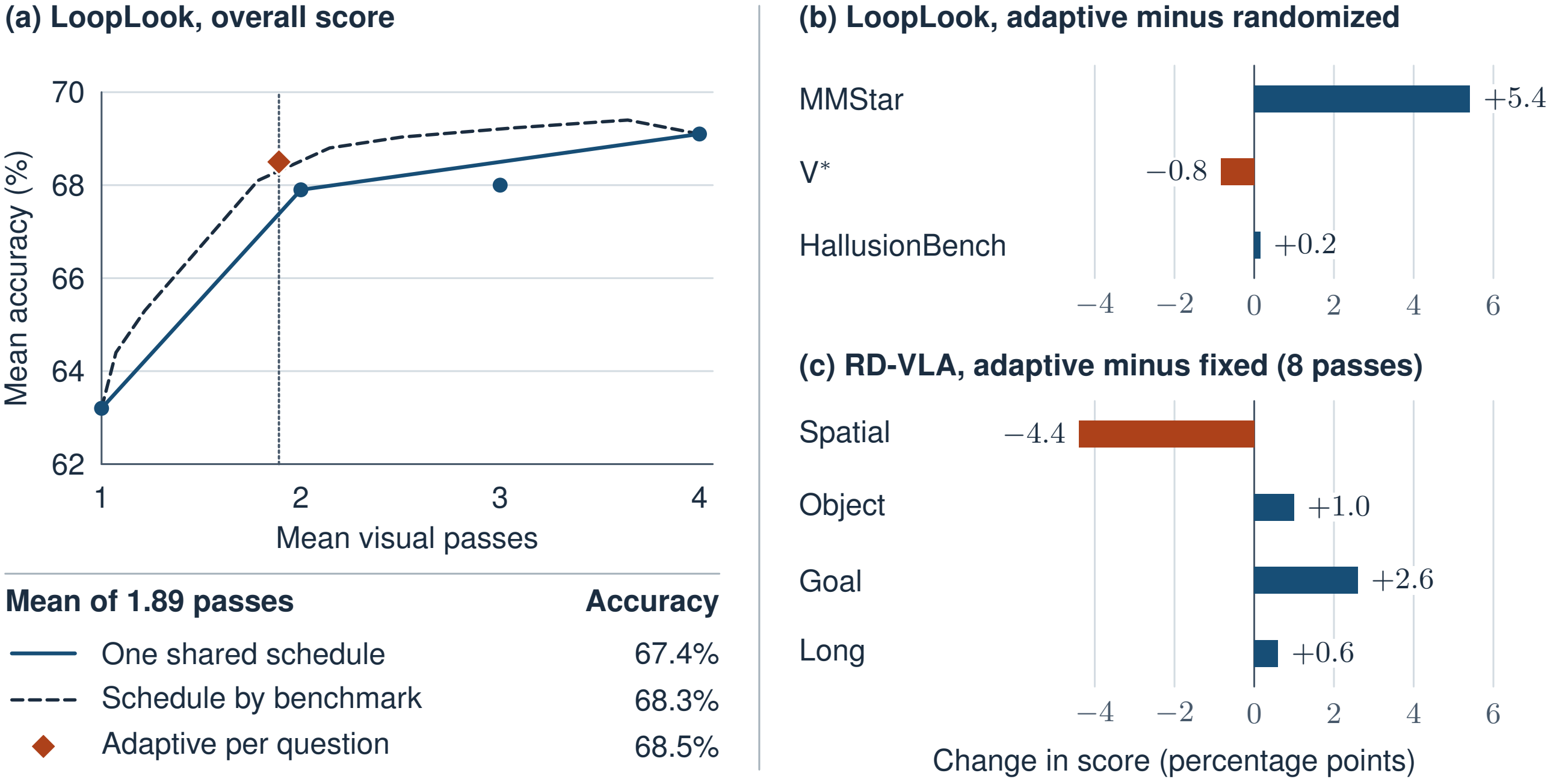

\paragraph{One rule for all benchmarks.}
With a common checkpoint and the exit fixed at one, two, three, or four passes, LoopLook reports accuracies of 63.2\%, 67.9\%, 68.0\%, and 69.1\%, respectively, averaged equally across three benchmarks \citep[Table~5 and App.~D.6]{p261030824}. Even at a fixed exit, each visual token can weight the available states differently.

Let $A_r$ be the score at depth $r$. Draw $R$ independently of the input, with \mbox{$w_r=\Pr(R=r)$}. The expected depth and score then satisfy
\begin{equation}
 \openRound \mathrm{E}[R],\,\mathrm{E}[A_R]\closeRound
   = \Summation_{r=1}^{4} w_r\, (r,A_r).
 \label{eq:random-depth}
\end{equation}
Under this rule, each question receives one randomly chosen depth. The mixture in Equation~\eqref{eq:mixture-depth} instead combines states from several depths to form one prediction.

The attainable pairs of mean depth and accuracy form the convex hull of the four measured points. The best score at a given mean depth lies on its upper boundary, where at most two depths suffice. At 1.89 passes, the best common rule chooses one pass with probability 0.11 and two otherwise. Its expected accuracy is 67.4\%, compared with the reported adaptive score of 68.5\% (Figure~\ref{fig:adaptive}a).

\paragraph{Allocation across benchmarks.}
Each benchmark contributes equally to the score, but each question contributes equally to the budget. MMStar has 1,500 questions, V$^\ast$ has 191, and HallusionBench has 951 \citep[Tables~5 and~9]{p261030824}. Giving every question in V$^\ast$ an extra pass costs about one-eighth as much as doing so in MMStar. A policy that knows only the benchmark can exploit this difference even if it cannot distinguish easy questions from hard ones.

We evaluated all $4^3=64$ assignments of one fixed depth to each benchmark. At a mean of 1.89 passes, the best random mixture of two assignments reaches 68.3\%, within about 0.2 percentage points of the adaptive policy. Both assignments use two passes for MMStar and four for V$^\ast$. For HallusionBench the mixture selects two passes with probability 29.3\% and one otherwise.

Weighting accuracy by the number of questions changes the optimal allocation. At the same mean depth of 1.89, the best mixture now assigns V$^\ast$ two passes instead of four. It scores 63.64\%, compared with 64.76\% for the adaptive policy, widening the gap from about 0.2 to 1.1 percentage points. We selected both mixtures retrospectively from rounded published results, so their scores need not carry over to new questions.

\paragraph{Separate budgets.}
Matching mean depth within each benchmark removes the option of shifting computation across benchmarks. \citet[Fig.~5 and accompanying text]{p261030824} report that the adaptive policy averages 1.51, 2.62, and 2.35 passes on MMStar, V$^\ast$, and HallusionBench, respectively. The mean weighted by sample size is 1.893. Assuming the same checkpoint as in the authors' Table~5, we optimize a random mixture at each of these three means. On MMStar, a mixture of one and two passes gives 59.1\%, compared with 64.5\% for adaptive execution. The corresponding differences (adaptive minus randomized) are $-0.8$ points on V$^\ast$ and $+0.2$ on HallusionBench (Figure~\ref{fig:adaptive}b).

The adaptive policy leads by 5.4 points on MMStar under a separate budget and by about 0.2 points on average under a shared budget. The two baselines differ in how they can allocate passes. With a shared budget, a rule based only on benchmark identity can give every MMStar question two passes by spending less on HallusionBench. At MMStar's own mean of 1.51 passes, the best random mixture assigns a second pass with probability 0.51. Even at equal mean depth, latency can vary with image resolution.

\paragraph{Work over a robot episode.}
Each question above is scored once. In robotic control, each decision can change how often the robot needs to call the model again. On LIBERO, the binary RD-VLA policy scores 4.4 percentage points below eight fixed passes on Spatial, but 1.0, 2.6, and 0.6 points higher on Object, Goal, and Long, respectively (Figure~\ref{fig:adaptive}c). The four displayed differences average $-0.05$ points. Subtracting the separately rounded overall scores in Table~\ref{tab:adaptive-controls} gives $-0.1$ points. Giving Spatial more weight would favor the fixed policy more strongly.

Translating these scores into a comparison at equal cost requires knowing how often each policy calls the model. Let $J\geq1$ count calls in an episode and $\bar R$ denote their mean depth. The expected number of passes per episode is
\begin{equation}
 \mathrm{E}[J\bar R]=\mathrm{E}[J]\mathrm{E}[\bar R]
     +\operatorname{Cov}(J,\bar R).
 \label{eq:episode-work}
\end{equation}
Averaging over episodes estimates $\mathrm{E}[\bar R]$. Pooling calls instead estimates $\mathrm{E}[J\bar R]/\mathrm{E}[J]$. Under either convention the reported mean of 7.93 passes is insufficient to recover expected work per episode. An early success might avert a later call, while executing a shorter action chunk could increase the number of calls.

Randomizing once per episode among fixed policies preserves the linear relation in Equation~\eqref{eq:random-depth} if we use each policy's expected total work and success rate. Choosing a depth at every call can produce trajectories that none of the fixed policies would follow. Since each action can change the next observation, the success rates of the fixed policies no longer suffice to predict the outcome of switching between them.
\section{Evaluation and Systems}\label{sec:08}

In robotic control, mean depth per prediction tells us little about total cost unless we know how many predictions the robot needs. In language generation, even the cost of a single prediction can be hard to infer from its exit depth. A decoder can select a token at pass two yet execute passes three and four to prepare keys and values for later tokens. If the decoder skips those passes, the request may still occupy a slot in a batch until other requests finish. Relating depth to inference time requires tracking which operations the policy saves, how much memory it uses, and how the system schedules the remaining work.

\subsection{Choosing a comparison}

A comparison of inference policies can hold the checkpoint fixed. A comparison of architectures also has to account for the cost of training each checkpoint. Even models trained for the same number of steps on the same tokens can incur very different costs.

For example, the two deeper untied B/32 denoisers and the looped denoiser in Table~\ref{tab:dit-controls} all require 267 GFLOPs per inference call. Supervising intermediate layers of the untied model raises its training cost from 809 to 1,246 GFLOPs per sample per step. Only then does its training budget match that of the fully supervised Looped-DiT configuration \citep[Tables~2 and~8]{p260940305}.

The cost per call, in turn, determines how many calls fit in a fixed sampling budget. At 146 GFLOPs per call, 50 calls to the shallower MiniT2I model cost 7,300 GFLOPs, enough for only 27 calls to Looped-DiT. Comparing 50 calls with 27 would approximately match denoiser computation, excluding guidance, image decoding, and sampler overhead.

The comparison can also start from a quality target. In that case, uncertainty in measured accuracy can change which policy appears to meet the target at the lowest cost.

Using stored Ouro-1.4B predictions on 4,750 test questions, \citet[Tables~2--5]{p261102333} compares a learned probe with a version of Ouro's gate that chooses one exit per question. The study treats all passes after the chosen exit as work saved and averages the fractions saved on three benchmarks with equal weights. The estimates exclude the cost of running the probe.

The target on each benchmark is to stay within one percentage point of four-pass accuracy. For each policy, the study selects an exit threshold and a maximum depth on development data. Applying the constraint to the observed drop in development accuracy yields estimated test savings of 33.7\% for the probe and 35.9\% for the gate, averaged across benchmarks. On the test data, however, the probe misses the accuracy target on all three benchmarks and the gate misses it on two.

A more conservative rule applies the constraint to a one-sided 95\% bootstrap upper bound on the drop in development accuracy. Estimated savings fall to 23.9\% for the probe and 18.6\% for the gate, reversing their ranking. All test point estimates now meet the target, although some upper bounds still exceed it. On HellaSwag, the probe and gate lose 0.40 and 0.13 points, respectively, with upper bounds of 1.60 and 1.33 points \citep[Table~4]{p261102333}.

\subsection{The cost of deciding whether to continue}\label{sec:replay}

The comparison above excludes the cost of running the probe. Even a signal produced by the model itself can be costly to use. In multiple-choice scoring, the lengths of the prompt and candidate answers are known in advance, whereas assessing confidence requires scoring the candidates first \citep[Sec.~4.6]{lu2026}. The value of that information depends on whether the model can resume computation from the first pass or has to start again.

We return to the \href{https://github.com/Muuzzziiy/cql-handoff/tree/75b52dbfdb160eb5da59b7e7897bbeb0bb16ec91}{question-level records} released by \citet[Sec.~7]{p261034639}. In Section~\ref{sec:composition} we compared two versions of each question. Here we hold the wording fixed and compare policies for choosing a depth. We use the unmodified predictions for all scored questions, before the authors selected errors for intervention.

\begin{figure*}[t]
\centering
\resizebox{\linewidth}{!}{%
\begin{tikzpicture}[paper]
\path[use as bounding box] (0,-2) rectangle (467,211);
\node[anchor=west,font=\plottitle,text=ink] at (0,205) {(a) Accuracy (\%)};
\node[anchor=west,font=\plottitle,text=ink] at (194,205) {(b) Gap rule minus each baseline (percentage points)};
\node[anchor=west,font=\plottitle,text=ink] at (0,187) {Ouro};
\node[anchor=west,font=\plottitle,text=ink] at (35,187) {Sample};
\node[anchor=center,font=\plottitle,text=ink] at (89,187) {$n$};
\node[anchor=center,font=\plottitle,text=ink] at (113,187) {$R{=}1$};
\node[anchor=center,font=\plottitle,text=ink] at (138,187) {$R{=}3$};
\node[anchor=center,font=\plottitle,text=ink] at (171,187) {Gap rule};
\node[anchor=center,font=\plottitle,text=ink] at (256.2,187) {Uniform random};
\node[anchor=center,font=\plottitle,text=ink] at (404.2,187) {Shortest first};
\draw[rulegray] (0.000,178.00) -- (467.000,178.00);
\draw[slate] (0.000,54.00) -- (467.000,54.00);
\draw[rulegray] (0.000,23.00) -- (467.000,23.00);
\draw[gridgray] (0.000,147.00) -- (467.000,147.00);
\draw[gridgray] (0.000,116.00) -- (467.000,116.00);
\draw[gridgray] (0.000,85.00) -- (467.000,85.00);
\draw[gridgray,line width=.4pt] (198.000,23.00) -- (198.000,178.00);
\node[anchor=center,font=\plotfont,text=slate] at (198.0,14) {$-$4};
\draw[gridgray,line width=.4pt] (217.400,23.00) -- (217.400,178.00);
\draw[slate,line width=.7pt] (236.800,23.00) -- (236.800,178.00);
\node[anchor=center,font=\plotfont,text=slate] at (236.8,14) {0};
\draw[gridgray,line width=.4pt] (256.200,23.00) -- (256.200,178.00);
\draw[gridgray,line width=.4pt] (275.600,23.00) -- (275.600,178.00);
\node[anchor=center,font=\plotfont,text=slate] at (275.6,14) {4};
\draw[gridgray,line width=.4pt] (295.000,23.00) -- (295.000,178.00);
\draw[gridgray,line width=.4pt] (314.400,23.00) -- (314.400,178.00);
\node[anchor=center,font=\plotfont,text=slate] at (314.4,14) {8};
\draw[gridgray,line width=.4pt] (346.000,23.00) -- (346.000,178.00);
\node[anchor=center,font=\plotfont,text=slate] at (346.0,14) {$-$4};
\draw[gridgray,line width=.4pt] (365.400,23.00) -- (365.400,178.00);
\draw[slate,line width=.7pt] (384.800,23.00) -- (384.800,178.00);
\node[anchor=center,font=\plotfont,text=slate] at (384.8,14) {0};
\draw[gridgray,line width=.4pt] (404.200,23.00) -- (404.200,178.00);
\draw[gridgray,line width=.4pt] (423.600,23.00) -- (423.600,178.00);
\node[anchor=center,font=\plotfont,text=slate] at (423.6,14) {4};
\draw[gridgray,line width=.4pt] (443.000,23.00) -- (443.000,178.00);
\draw[gridgray,line width=.4pt] (462.400,23.00) -- (462.400,178.00);
\node[anchor=center,font=\plotfont,text=slate] at (462.4,14) {8};
\node[anchor=west,font=\plotfont,text=ink] at (0,162.5) {1.4B};
\node[anchor=west,font=\plotfont,text=ink] at (35,162.5) {2Wiki};
\node[anchor=center,font=\plotfont,text=ink] at (89,162.5) {644};
\node[anchor=center,font=\plotfont,text=ink] at (113,162.5) {75.9};
\node[anchor=center,font=\plotfont,text=ink] at (138,162.5) {91.5};
\node[anchor=center,font=\plottitle,text=ink] at (171,162.5) {89.1};
\draw[navy,line width=.95pt] (272.412,167.50) -- (301.072,167.50);
\draw[navy,line width=.8pt] (272.412,165.50) -- (272.412,169.50);
\draw[navy,line width=.8pt] (301.072,165.50) -- (301.072,169.50);
\fill[navy] (287.955,167.5) circle[radius=2.4pt];
\draw[burnt,line width=.95pt] (236.695,157.50) -- (259.426,157.50);
\draw[burnt,line width=.8pt] (236.695,155.50) -- (236.695,159.50);
\draw[burnt,line width=.8pt] (259.426,155.50) -- (259.426,159.50);
\draw[burnt,fill=white,line width=1pt] (247.618,155.60) rectangle ++(3.8,3.8);
\draw[navy,line width=.95pt] (401.368,167.50) -- (439.024,167.50);
\draw[navy,line width=.8pt] (401.368,165.50) -- (401.368,169.50);
\draw[navy,line width=.8pt] (439.024,165.50) -- (439.024,169.50);
\fill[navy] (422.367,167.5) circle[radius=2.4pt];
\draw[burnt,line width=.95pt] (371.244,157.50) -- (404.381,157.50);
\draw[burnt,line width=.8pt] (371.244,155.50) -- (371.244,159.50);
\draw[burnt,line width=.8pt] (404.381,155.50) -- (404.381,159.50);
\draw[burnt,fill=white,line width=1pt] (387.419,155.60) rectangle ++(3.8,3.8);
\node[anchor=west,font=\plotfont,text=ink] at (0,131.5) {1.4B};
\node[anchor=west,font=\plotfont,text=ink] at (35,131.5) {MuSiQue};
\node[anchor=center,font=\plotfont,text=ink] at (89,131.5) {461};
\node[anchor=center,font=\plotfont,text=ink] at (113,131.5) {81.6};
\node[anchor=center,font=\plotfont,text=ink] at (138,131.5) {95.9};
\node[anchor=center,font=\plottitle,text=ink] at (171,131.5) {94.4};
\draw[navy,line width=.95pt] (276.538,136.50) -- (307.605,136.50);
\draw[navy,line width=.8pt] (276.538,134.50) -- (276.538,138.50);
\draw[navy,line width=.8pt] (307.605,134.50) -- (307.605,138.50);
\fill[navy] (290.578,136.5) circle[radius=2.4pt];
\draw[burnt,line width=.95pt] (244.854,126.50) -- (267.865,126.50);
\draw[burnt,line width=.8pt] (244.854,124.50) -- (244.854,128.50);
\draw[burnt,line width=.8pt] (267.865,124.50) -- (267.865,128.50);
\draw[burnt,fill=white,line width=1pt] (253.495,124.60) rectangle ++(3.8,3.8);
\draw[navy,line width=.95pt] (397.061,136.50) -- (441.611,136.50);
\draw[navy,line width=.8pt] (397.061,134.50) -- (397.061,138.50);
\draw[navy,line width=.8pt] (441.611,134.50) -- (441.611,138.50);
\fill[navy] (416.362,136.5) circle[radius=2.4pt];
\draw[burnt,line width=.95pt] (365.863,126.50) -- (395.321,126.50);
\draw[burnt,line width=.8pt] (365.863,124.50) -- (365.863,128.50);
\draw[burnt,line width=.8pt] (395.321,124.50) -- (395.321,128.50);
\draw[burnt,fill=white,line width=1pt] (376.588,124.60) rectangle ++(3.8,3.8);
\node[anchor=west,font=\plotfont,text=ink] at (0,100.5) {2.6B};
\node[anchor=west,font=\plotfont,text=ink] at (35,100.5) {2Wiki};
\node[anchor=center,font=\plotfont,text=ink] at (89,100.5) {644};
\node[anchor=center,font=\plotfont,text=ink] at (113,100.5) {79.8};
\node[anchor=center,font=\plotfont,text=ink] at (138,100.5) {92.5};
\node[anchor=center,font=\plottitle,text=ink] at (171,100.5) {91.3};
\draw[navy,line width=.95pt] (270.336,105.50) -- (297.215,105.50);
\draw[navy,line width=.8pt] (270.336,103.50) -- (270.336,107.50);
\draw[navy,line width=.8pt] (297.215,103.50) -- (297.215,107.50);
\fill[navy] (285.062,105.5) circle[radius=2.4pt];
\draw[burnt,line width=.95pt] (241.536,95.50) -- (262.284,95.50);
\draw[burnt,line width=.8pt] (241.536,93.50) -- (241.536,97.50);
\draw[burnt,line width=.8pt] (262.284,93.50) -- (262.284,97.50);
\draw[burnt,fill=white,line width=1pt] (251.564,93.60) rectangle ++(3.8,3.8);
\draw[navy,line width=.95pt] (393.837,105.50) -- (428.480,105.50);
\draw[navy,line width=.8pt] (393.837,103.50) -- (393.837,107.50);
\draw[navy,line width=.8pt] (428.480,103.50) -- (428.480,107.50);
\fill[navy] (410.719,105.5) circle[radius=2.4pt];
\draw[burnt,line width=.95pt] (372.750,95.50) -- (401.280,95.50);
\draw[burnt,line width=.8pt] (372.750,93.50) -- (372.750,97.50);
\draw[burnt,line width=.8pt] (401.280,93.50) -- (401.280,97.50);
\draw[burnt,fill=white,line width=1pt] (386.599,93.60) rectangle ++(3.8,3.8);
\node[anchor=west,font=\plotfont,text=ink] at (0,69.5) {2.6B};
\node[anchor=west,font=\plotfont,text=ink] at (35,69.5) {MuSiQue};
\node[anchor=center,font=\plotfont,text=ink] at (89,69.5) {461};
\node[anchor=center,font=\plotfont,text=ink] at (113,69.5) {87.2};
\node[anchor=center,font=\plotfont,text=ink] at (138,69.5) {97.0};
\node[anchor=center,font=\plottitle,text=ink] at (171,69.5) {96.3};
\draw[navy,line width=.95pt] (265.620,74.50) -- (292.790,74.50);
\draw[navy,line width=.8pt] (265.620,72.50) -- (265.620,76.50);
\draw[navy,line width=.8pt] (292.790,72.50) -- (292.790,76.50);
\fill[navy] (277.845,74.5) circle[radius=2.4pt];
\draw[burnt,line width=.95pt] (246.603,64.50) -- (263.906,64.50);
\draw[burnt,line width=.8pt] (246.603,62.50) -- (246.603,66.50);
\draw[burnt,line width=.8pt] (263.906,62.50) -- (263.906,66.50);
\draw[burnt,fill=white,line width=1pt] (252.280,62.60) rectangle ++(3.8,3.8);
\draw[navy,line width=.95pt] (397.103,74.50) -- (433.195,74.50);
\draw[navy,line width=.8pt] (397.103,72.50) -- (397.103,76.50);
\draw[navy,line width=.8pt] (433.195,72.50) -- (433.195,76.50);
\fill[navy] (412.154,74.5) circle[radius=2.4pt];
\draw[burnt,line width=.95pt] (376.384,64.50) -- (397.425,64.50);
\draw[burnt,line width=.8pt] (376.384,62.50) -- (376.384,66.50);
\draw[burnt,line width=.8pt] (397.425,62.50) -- (397.425,66.50);
\draw[burnt,fill=white,line width=1pt] (384.833,62.60) rectangle ++(3.8,3.8);
\node[anchor=west,font=\plotfont,text=ink] at (0,38.5) {2.6B};
\node[anchor=west,font=\plotfont,text=ink] at (35,38.5) {2Wiki$^\ast$};
\node[anchor=center,font=\plotfont,text=ink] at (89,38.5) {646};
\node[anchor=center,font=\plotfont,text=ink] at (113,38.5) {77.7};
\node[anchor=center,font=\plotfont,text=ink] at (138,38.5) {93.7};
\node[anchor=center,font=\plottitle,text=ink] at (171,38.5) {90.9};
\draw[navy,line width=.95pt] (271.756,43.50) -- (302.903,43.50);
\draw[navy,line width=.8pt] (271.756,41.50) -- (271.756,45.50);
\draw[navy,line width=.8pt] (302.903,41.50) -- (302.903,45.50);
\fill[navy] (286.621,43.5) circle[radius=2.4pt];
\draw[burnt,line width=.95pt] (234.843,33.50) -- (261.534,33.50);
\draw[burnt,line width=.8pt] (234.843,31.50) -- (234.843,35.50);
\draw[burnt,line width=.8pt] (261.534,31.50) -- (261.534,35.50);
\draw[burnt,fill=white,line width=1pt] (245.816,31.60) rectangle ++(3.8,3.8);
\draw[navy,line width=.95pt] (384.800,43.50) -- (425.342,43.50);
\draw[navy,line width=.8pt] (384.800,41.50) -- (384.800,45.50);
\draw[navy,line width=.8pt] (425.342,41.50) -- (425.342,45.50);
\fill[navy] (405.822,43.5) circle[radius=2.4pt];
\draw[burnt,line width=.95pt] (353.267,33.50) -- (386.302,33.50);
\draw[burnt,line width=.8pt] (353.267,31.50) -- (353.267,35.50);
\draw[burnt,line width=.8pt] (386.302,31.50) -- (386.302,35.50);
\draw[burnt,fill=white,line width=1pt] (367.885,31.60) rectangle ++(3.8,3.8);
\fill[navy] (4.000,13) circle[radius=2.4pt];
\node[anchor=west,font=\plotfont,text=navy] at (11,13) {Reuse first pass};
\draw[burnt,fill=white,line width=1pt] (90.100,11.10) rectangle ++(3.8,3.8);
\node[anchor=west,font=\plotfont,text=burnt] at (99,13) {Rerun all three};
\end{tikzpicture}
}
\caption{\textbf{Allocating passes by first-pass confidence on two-hop questions.} We reanalyze predictions released by \citet[Sec.~7]{p261034639}. (a) The gap rule selects half the questions in expectation, prioritizing small gaps between the two highest first-pass scores. It uses the three-pass prediction for selected questions and the first-pass prediction for the rest. Both models use the same initial samples of 2WikiMultiHopQA (2Wiki) and MuSiQue. The asterisk marks an additional sample. (b) We match each baseline to the gap rule's expected number of block evaluations across positions. Circles assume reuse of the first pass, so selected questions need two more passes. Squares include the cost of rerunning all three passes, as in the released implementation. Bars give pointwise 95\% paired bootstrap intervals over questions.}
\label{fig:replay}
\end{figure*}
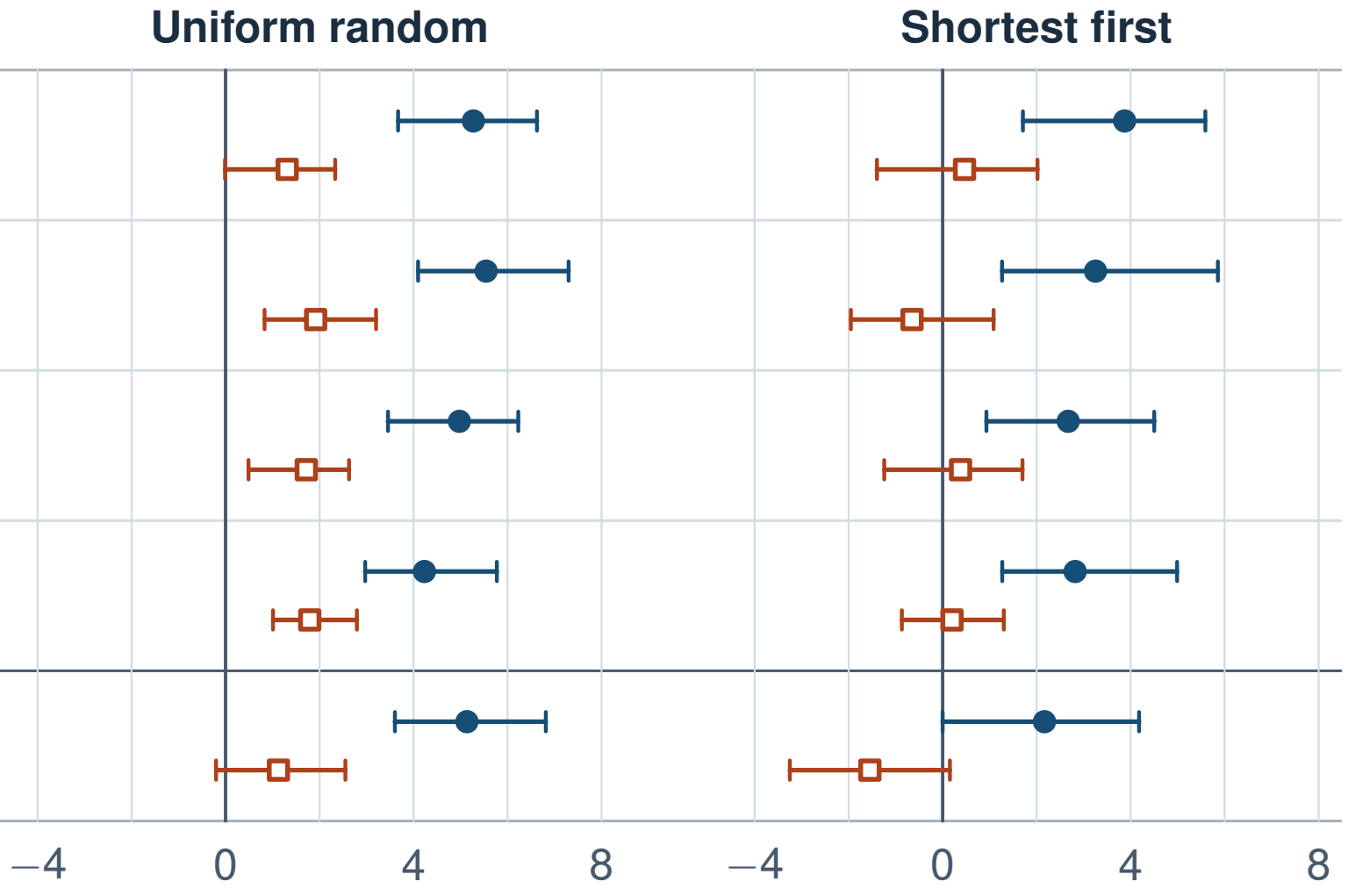

\paragraph{Paired predictions and allocation rule.}
The initial sample pairs predictions from Ouro-1.4B and Ouro-2.6B on the same questions. It includes 644 development questions from 2WikiMultiHopQA \citep{ho2020} and 461 from the answerable training split of MuSiQue \citep{trivedi2022}. The larger model also answered 646 additional 2WikiMultiHopQA questions. For each original two-hop prompt, the records give the mean log probability per token for each of four candidate answers at one and three passes.

Our confidence measure is the gap between the two highest first-pass scores, adapting the margin in CALM \citep[Sec.~3.5]{schuster2022} to complete answers. For each sample and checkpoint, the \emph{gap rule} assigns three passes to the half of the questions with the smallest gaps. The remaining questions keep their first-pass answers. Questions tied at the cutoff have equal probabilities of continuing. With an odd number of questions and a unique median, for example, the median question continues with probability one-half. The rule requires first-pass scores for the whole batch but no answer labels.

\paragraph{Matching computational budgets.}
Because questions vary in length, half of them may account for more or less than half the work. Let $w_i$ count the positions needed to score all four candidates for question $i$ in one pass. The model processes the prompt separately for each candidate. An answer of length $L$ adds $L-1$ input positions because the last prompt position predicts the first answer token. All $L$ tokens contribute to the score. If $s_i$ is the probability of continuing on question $i$, the expected fraction of positions selected is
\begin{equation}
 \rho = \frac{\Summation_i s_i w_i}{\Summation_i w_i}.
 \label{eq:position-fraction}
\end{equation}
We count one application of the recurrent block at one position as a unit of work. This measure omits the cost of the readout, scheduling overhead, and the effect of sequence length on attention.

With reuse, the model executes one pass on every question and two more on the selected questions. Assuming that resuming from pass one reproduces the recorded three-pass predictions, the gap rule costs $1+2\rho$ times as much as scoring every question once. The released implementation instead runs each depth separately. A selected question then requires four passes, one to make the decision and three to obtain the answer. The cost rises to $1+3\rho$ times that of a single pass.

We compare the gap rule with two alternatives that can send a question directly to a three-pass run. A randomized rule chooses three passes with the same probability $p$ for every question and one pass otherwise, at an expected cost of $1+2p$. A shortest-first rule assigns three passes in order of increasing $w_i$, with equal probabilities for ties at the boundary.

For each sample in Figure~\ref{fig:replay}, we calculate the expected work of the gap rule and give both alternatives the same budget. For the randomized rule, matching costs requires $p=\rho$ with reuse and $p=3\rho/2$ with recomputation. Both probabilities are feasible in all five comparisons. We also examine a budget fixed before observing the gaps.

\paragraph{How much does first-pass confidence help?}
On the 646 additional questions, three passes correct 110 first-pass errors by Ouro-2.6B and introduce seven new ones. The 323 questions with the smallest gaps account for 90 of the corrections and five of the new errors. Starting from 502 correct answers at pass one, the gap rule yields \mbox{$502+90-5=587$} correct answers, or 90.87\%. Those 323 questions account for 50.31\% of positions, so the rule costs 2.01 times as much as a single pass with reuse and 2.51 times as much with recomputation.

With reuse, the gap rule outperforms random allocation by 5.14 percentage points and shortest-first allocation by 2.17 points. Recomputing the first pass leaves the answers unchanged but raises the budget available to both baselines. The lead over random allocation shrinks to 1.13 points. The shortest-first rule can now assign three passes to about 86\% of questions in expectation. It reaches 92.41\% accuracy, a lead of 1.55 points over the gap rule before rounding.

Across the five comparisons in Figure~\ref{fig:replay}, the gap rule outperforms the shortest-first rule by 2.17 to 3.87 percentage points when the first pass can be reused. With recomputation, the differences range from $-1.55$ to $+0.47$ points. The shortest-first rule has the higher point estimate for Ouro-1.4B on MuSiQue and for Ouro-2.6B on the additional 2WikiMultiHopQA sample.

We estimated uncertainty by drawing 10,000 bootstrap samples of questions for each comparison. Each draw kept the predictions at both depths together and recomputed the rankings and budgets. With recomputation, all five pointwise 95\% percentile intervals for the difference in accuracy (gap minus shortest-first) include zero. On the additional sample, the interval is $[-3.25,0.15]$ points, compared with $[0.00,4.18]$ with reuse. These intervals capture variation across questions conditional on the checkpoints and candidates. Some questions share evidence, and some comparisons reuse the same items.

\paragraph{Upper bound on accuracy.}
A selector with access to the answer key could solve 612 of the 646 additional questions by choosing a correct prediction whenever either exit supplies one. The gap rule falls 25 answers short. It misses 20 of the 110 possible corrections and introduces five of the seven possible new errors.

Among policies that first score every question once, the cheapest way to reach this ceiling is to continue on exactly the 110 questions with correctable errors. They account for 16.13\% of positions. Reaching the ceiling would then take 1.323 times the work of one pass with reuse or 1.484 times with recomputation. Both estimates assume that the policy knows in advance which answers would improve.

\paragraph{Sensitivity to the budget.}
Matching costs after selecting half the questions allows the budget to vary across samples. At a preset budget of twice the cost of one pass, a scheduler could continue on half the \emph{positions} with reuse or one-third with recomputation. Selecting whole questions in order of increasing gap and randomizing at the boundary gives 90.87\% accuracy with reuse and 88.39\% with recomputation on the additional sample. The shortest-first rule achieves 88.70\%.

Counting attention work gives long questions more weight. A sequence of length $m$ has $m(m+1)/2$ visible query--key pairs per head under causal attention. We sum this count across the four candidates and use the result both to rank questions by cost and to set the budget. When the gap rule again selects half the questions, it trails the cheapest-first rule by 0.77 points on the additional sample even with reuse.

\paragraph{A fixed two-pass baseline.}
Choosing one or three passes with equal probability requires the same expected number of position updates as running two passes on every question. The predictions may differ because only the uniform two-pass schedule gives every question a second update and none a third. For Ouro-2.6B, the records include two-pass predictions only for the reformulated questions in Table~\ref{tab:paired-bridge}.

We recompute the confidence gaps and input lengths for each reformulation. Two fixed passes score 88.98\% on 2WikiMultiHopQA and 96.75\% on MuSiQue, compared with 88.28\% and 94.58\% for the equal mixtures. At twice the one-pass budget, the gap rule with reuse gains 4.50 points over two fixed passes on 2WikiMultiHopQA (95\% paired interval $[2.80,6.52]$) and 0.65 points on MuSiQue ($[-0.65,1.71]$). With recomputation the differences fall to $+2.77$ and $-0.22$ points, respectively.

On the reformulated MuSiQue questions, the gap rule with recomputation yields 445 correct answers in expectation. It exceeds the equal mixture (436) but falls one answer short of two fixed passes (446), a difference small relative to its uncertainty. For the original questions, the records contain scores at one and three passes, so the comparison with two fixed passes is unavailable.

\begin{figure*}[t]
\centering
\resizebox{\linewidth}{!}{%
\begin{tikzpicture}[paper]
  \foreach \x/\title/\active/\policy/\tot in {
    0/{(a) All positions active}/{1,2,3,4,5,6}/0/21,
    157/{(b) Keys at active positions}/{2,4,6}/1/6,
    314/{(c) First-pass keys}/{2,4,6}/2/12}{
    \begin{scope}[shift={(\x,0)}]
      \node[font=\plottitle] at (75,143) {\title};
      \node[text=slate] at (76,128) {Key position};
      \node[rotate=90,text=slate] at (8,60) {Query position};
      \foreach \j in {1,...,6}{
        \node at (21+15.5*\j,115) {\j};
        \node at (21,113-15.5*\j) {\j};
        \foreach \k in {1,...,6}{
          \draw[gridgray,line width=.35pt] (21+15.5*\k-7.75,113-15.5*\j-7.75) rectangle ++(15.5,15.5);
        }
      }
      \foreach \j in \active{
        \foreach \k in {1,...,\j}{
          \ifnum\policy=0
            \fill[navy] (21+15.5*\k,113-15.5*\j) circle[radius=3.7pt];
          \fi
          \ifnum\policy=1
            \ifodd\k\else
              \fill[navy] (21+15.5*\k,113-15.5*\j) circle[radius=3.7pt];
            \fi
          \fi
          \ifnum\policy=2
            \draw[burnt,line width=1.2pt] (21+15.5*\k-3.4,113-15.5*\j-3.4) rectangle ++(6.8,6.8);
          \fi
        }
      }
      \node[font=\plottitle] at (76,-1) {\tot\ query--key pairs};
    \end{scope}
  }
  \fill[navy] (91,-21) circle[radius=3.7pt];
  \node[anchor=west] at (102,-21) {Key from pass two};
  \draw[burnt,line width=1.2pt] (215,-24.4) rectangle ++(6.8,6.8);
  \node[anchor=west] at (230,-21) {Key from pass one};
\end{tikzpicture}
}
\caption{\textbf{Which keys can each query read on pass two?}
Rows represent queries and columns represent keys in a causal model. Each mark counts one visible query--key pair per head.
(a) All six positions update.
(b) Only positions 2, 4, and 6 update and supply keys.
(c) The same three queries can read first-pass keys at all positions up to their own. Panels (b) and (c) illustrate the policies of \citet{p250710524}.}
\label{fig:visibility}
\end{figure*}
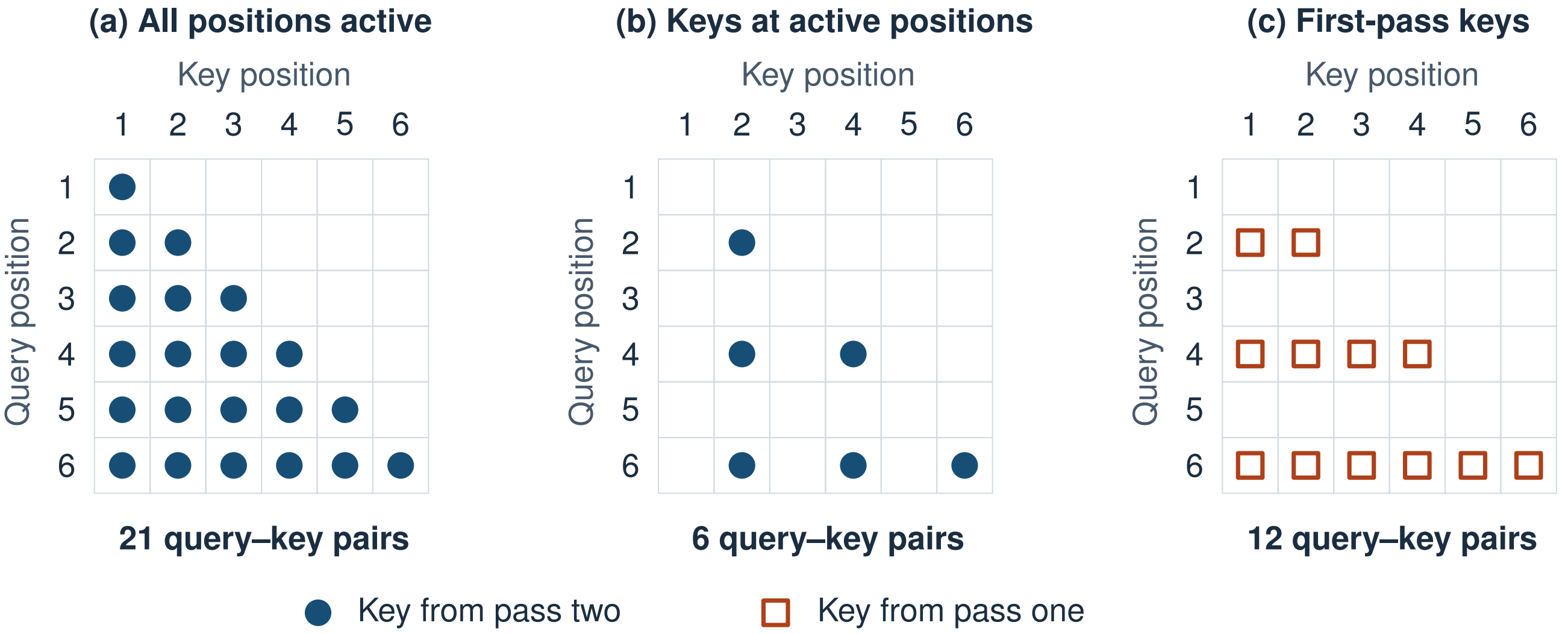

\subsection{Accounting for work and memory}

Counting attention pairs gives long questions more weight (Section~\ref{sec:replay}). Even for a single prompt of length $n$, two schedules that update the same number of positions can incur different costs. Mean execution depth determines the number $W$ of position--layer evaluations in Equation~\eqref{eq:active-depth}. To estimate the work, we also need to know how many keys each query reads and how many experts each token activates. Execution time further depends on which positions can run in parallel.

For cached attention, the number of key--value pairs stored and the number read by a query are distinct quantities. Suppose each layer has $h$ key--value heads of width $d$, each scalar occupies $s$ bytes, and each recurrent layer retains $m$ slots per position. With one slot per position in each unshared layer, the cache payload for $n$ positions is
\begin{equation}
 M_{\mathrm{KV}} = 2nhds\,\openRound P+Q+Bm\closeRound .
\label{eq:kv}
\end{equation}
The factor of two accounts for keys and values. Following \citet[App.~E.1]{p260809444}, we exclude model weights, allocator padding, workspaces, and metadata. At fixed depth, storing one slot per recurrent layer in place of $R$ reduces the payload by a factor of $(P+Q+BR)/(P+Q+B)$. For $R>1$, only a fully recurrent stack achieves a factor of $R$ because the unshared layers retain all their entries.

The number of entries a query reads depends on which positions remain visible. Suppose a causal model updates $k$ of the $n$ prompt positions on a given pass. Under one policy in Mixture-of-Recursions, only active positions supply keys \citep[Sec.~2.2.2]{p250710524}. Including each query's own key gives $k(k+1)/2$ visible query--key pairs per head. A second policy keeps all first-pass keys available. The count is now $\Summation_{j=1}^k i_j$, where $i_j$ is the original one-based index of the $j$th active query. The two counts agree if the first $k$ positions remain active. If only the last $k$ remain active, the second policy adds $k(n-k)$ pairs.

In Figure~\ref{fig:visibility}, positions 2, 4, and 6 of a six-token prompt remain active. A full second pass would have 21 visible pairs per head. Restricting both queries and keys to active positions leaves $1+2+3=6$ pairs. Keeping all first-pass keys gives $2+4+6=12$, since queries can still read positions that have exited. A kernel that processes partially masked tiles may do more work than either count suggests. The policies can also change which pass supplies the key at a position that remains visible under both.

\subsection{Which cached states can be shared?}\label{sec:cache-readout}

\begin{table*}[t]
\caption{GSM8K accuracy at fixed depth $R$. A slot stores a key--value pair per layer and position. Changes are in percentage points relative to the full cache in each study. Checkpoints, prompts, and prompt caching may differ between studies.}
\label{tab:cache-conditions}
\comparisonlayout[1.16]
\begin{tabularx}{\linewidth}{@{}lrYrrr@{}}
\toprule
\textbf{Model} & $R$ & \textbf{Alternative cache policy} & \textbf{Full (\%)} & \textbf{Alternative (\%)} & \textbf{Change (pp)} \\
\midrule
\multicolumn{6}{@{}l}{\textit{Reuse during decoding only} \citep[Table~14]{p251025741}}\\
\addlinespace[1pt]
Ouro & 4 & Cache only the last pass for generated tokens. & 78.92 & 78.85 & $-0.07$ \\
\midrule
\multicolumn{6}{@{}l}{\textit{Shared slots, greedy decoding, and flexible answer matching} \citep[Table~4]{p260809444}}\\
\addlinespace[1pt]
Ouro-1.4B & 4 & All passes write to one slot. & 78.09 & 0.23 & $-77.86$ \\
Ouro-1.4B & 4 & Reserve one slot for pass one and another for all later passes. & 78.09 & 72.40 & $-5.69$ \\
Huginn-3.5B & 16 & All passes write to one slot. & 30.93 & 32.52 & $+1.59$ \\
\bottomrule
\end{tabularx}
\end{table*}

\paragraph{Readout depth and cache construction.}
A decoder that predicts one token after a single pass and the next after four has a total readout depth of five across the two positions. If later tokens need a four-pass cache at both positions, however, the decoder executes the recurrent block eight times. \citet[Sec.~3]{p261009013} document this behavior in the Ouro implementation they examined. Estimating speedup from the mean exit depths in \citet[Fig.~5]{p251025741} would overlook the work needed to complete the cache.

With Ragged KV, position $j$ stops at its exit, so \mbox{$R_j=E_j$}. A query at pass $r$ reads the key and value stored for that position at pass $\min(r,E_j)$ \citep[Eq.~7]{p261009013}. The two positions in our example now require five block evaluations in total. On its fourth pass, the second position still reads the first position's one-pass state. The freezing experiment in Section~\ref{sec:freezing} illustrates why this substitution can change a later prediction.

\paragraph{Reusing a cache slot.}
Ragged KV retains the states a position actually computed. Another way to save memory is to overwrite a single entry as the position evolves. On its first pass, a new token may then read the \emph{last} key of an earlier token even if the model was trained to read its first. The resulting attention weights can differ even with identical input tokens and model parameters.

Two studies of Ouro report markedly different effects of cache sharing on GSM8K (Table~\ref{tab:cache-conditions}), as \citet[p.~33]{lu2026} also note. One possible source of the discrepancy is whether sharing begins during prompt processing. In the original study, sharing entries only during decoding lowers accuracy by just 0.07 points. Extending reuse to the prompt costs more than ten points \citep[Sec.~5.4.2]{p251025741}. In the study of continuous depth batching, overwriting a single slot reduces accuracy from 78.09\% to 0.23\%. Reserving a separate slot for the first pass restores much of the loss, bringing accuracy to 72.40\% \citep[App.~E.1]{p260809444}.

Preserving the prompt entries does not guarantee accurate decoding. On Ouro-1.4B-Thinking, sharing the last pass's cache without further training reduces AIME 2024 pass@1 from 50.2\% to zero even with the original prompt entries intact \citep[App.~B, Table~6]{p260507721}. To resolve the GSM8K discrepancy, an experiment could vary sharing during prompt processing and decoding independently while fixing the checkpoint, prompts, answer format, and scoring procedure. Inspecting the entries read at the first divergent token could identify which substitution changed the prediction.

\paragraph{Reuse across modalities.}
In multimodal decoding, a system can also choose which modality to compress. FoldCache retains selected visual entries while keeping separate text entries for each invocation. On LoopVL, sharing visual entries during prompt processing reduces ChartQA accuracy by 65.5 points relative to a full cache. If prompt processing stays intact and the decoder reads the last visual entries of each cycle, accuracy changes by only $+0.04$ points \citep[Fig.~2 and Table~3]{p261125369}.

\paragraph{Compression and precision.}
Joint compression can preserve differences between passes. Looped Latent Attention reconstructs a separate set of keys and values for each pass from a lower-dimensional representation \citep[Secs.~5 and~7, Tables~1 and~5]{p260715456}. Most generation experiments store the reconstructed entries. A separate implementation stores only the compressed states and reconstructs entries on demand. With a synthetic 4,096-token cache for Ouro-1.4B on one H200, a fourfold reduction in stored scalars raises the largest batch from 32 to 128, although the cost of reconstruction limits throughput.

ResidualQuant uses one pass as an anchor and quantizes the differences between its values and those at other passes. The choice of an early or late anchor affects both reconstruction error and accuracy \citep[Tables~1--3]{p261010381}. A late anchor requires the system to hold earlier values until the anchor becomes available. Those temporary values, the quantization scales, and the reconstruction workspace all contribute to peak memory.

Even at a fixed average bit width, redistributing precision across passes can change the quality of the predictions. With six-bit activations on all six passes, Huginn-0125 has a WikiText-2 perplexity of 14.02 in the QuaRot setting of LoopQuant. Using four bits for each of the first three passes and eight for each of the last three gives 13.59 with the other components held fixed \citep[App.~A.3.7, Table~8]{p261016368}. Both schedules average six bits, but the kernels available at each precision may differ in speed.

In sparse execution, the cost of moving data can offset the savings from computing fewer attention scores, particularly on short inputs. FlashLoop gathers selected tokens and keys into compact buffers and fuses cache updates with quantization in the attention kernel \citep{p260929812}. A comparison with an optimized dense kernel at the same precision and with the same cache policy helps isolate the benefit of sparse execution.

\subsection{From average depth to service time}

A smaller cache makes room for more requests, but a larger batch need not keep the hardware busy. In a synchronous batch of $N$ requests, request $i$ needs $R_i$ passes for its next token. If all rows stay in the batch until the last request finishes that token, the fraction of active slots is
\begin{equation}
u=\frac{\Summation_{i=1}^{N}R_i}{N\max_{1\leq i\leq N}R_i}.
\label{eq:slotutil}
\end{equation}
Both $(2,2,2,2)$ and $(1,1,1,5)$ require eight useful updates, but the first schedule fills every slot and the second fills only eight of twenty. In the second schedule, three requests finish after one pass and the fourth needs five. Removing idle rows eliminates twelve empty slots but leaves a chain of five dependent passes for the last request. Four of these passes run at batch size one unless the scheduler fills the vacated slots with other work.

Timings at a uniform depth can therefore overestimate the speedup from adaptive execution at the same mean depth. In a 370M model trained with per-step supervision and a penalty coefficient of 0.1, an exit threshold of 0.7 gives 2.48 steps per token at batch size 32 \citep[Table~9]{p261032246}. On one H200, this adaptive run decodes $1.62\times$ as fast as fixed eight-step decoding. Interpolating timings from fixed-depth runs would predict a factor of $2.25$.

Continuous depth batching lets a scheduler fill idle slots between successive applications of the shared block. Assigning each request its own cache addresses allows the scheduler to combine requests at different depths \citep{p260809444}. If unshared layers follow the block, waiting for several requests to finish their passes can improve utilization in the final layers but delay the next token for requests that finish early.

Scheduling is simpler when the requested depth is known in advance. MixLoop trains a separate low-rank adapter for each supported depth on a frozen backbone and schedules calls to that backbone across requests \citep{p261215467}. Pooling requests allows the system to serve a changing mix of budgets, although accuracy at each depth also reflects separate adaptation. A comparison with independent models needs to specify how capacity is divided among them and how quickly the mix of requests changes.

Time spent processing the prompt limits the overall gain from faster decoding \citep{p260809444}. Suppose prompt processing takes a fraction $f$ of the original time and remains unchanged. If the stages run serially and no new overhead arises, accelerating the rest by a factor $a$ gives an overall speedup of $1/[f+(1-f)/a]$. Replaying a fixed output length measures execution speed under controlled conditions. Letting the model finish its own answer also captures any change in the number of tokens it generates.

\subsection{Parallel execution and speculative decoding}

Unlike independent requests in a batch, successive tokens in a single request depend on earlier predictions. A decoder can process several positions together by changing which earlier states it needs, at the risk of altering its predictions. Alternatively, it can draft future tokens and verify them against a reference decoder. Exact speculative decoding must preserve the reference distribution.

\paragraph{Changing the architecture.}
The Parallel Loop Transformer (PLT) shifts the positions processed on successive passes so that different positions can share a forward call. A first-pass cache supplies global context and a gated sliding window restores access to more local information \citep{p251024824}. For a two-pass mixture-of-experts model at batch size four, the position shift reduces decoding time per token from 9.4 to 5.9\,ms. Sharing the cache brings the time to 4.8\,ms but lowers the mean benchmark score. Restoring local attention recovers the original two-pass score at 4.9\,ms per token \citep[Tables~2--3]{p251024824}. The timings use one GPU, quantized attention and linear layers, a prompt of 5,000 tokens, and 256 decoded tokens per run.

\begin{table*}[t]
\caption{Conditions and measurements for comparing complete workloads. When a task has a deadline, the denominator for success includes failures and timeouts. Reporting latency only for successes can understate the cost of an attempt.}
\label{tab:system-report}
\comparisonlayout[1.10]
\setlength{\tabcolsep}{5pt}
\begin{tabularx}{\linewidth}{@{}L{.226\linewidth}YY@{}}
\toprule
\textbf{Unit of evaluation} & \textbf{Conditions to match or report} & \textbf{Measurements} \\
\midrule
\textbf{Text request}\par\citep{p260809444}
& Prompt and output lengths, arrival times, exit rule, cache layout, and concurrency
& Time to first token, distribution of inter-token latency, generated tokens, and peak memory \\
\addlinespace
\textbf{Software agent rollout}\par\citep{p261213385}
& Repository snapshot, available tools, execution limits, retries, and test harness
& Task success, model calls, generated tokens, time in tools, and total elapsed time \\
\addlinespace
\textbf{Generated image}\par\citep{p260940305}
& Resolution, sampler, guidance, denoiser calls, and loop schedule
& Quality across seeds, network evaluations, elapsed time, and peak memory per image \\
\addlinespace
\textbf{Image and question}\par\citep{p261125369}
& Resolution, visual prefix length, questions per image, and prefix reuse
& Accuracy, visual prefill time, bytes retained per image, and incremental cost per question \\
\addlinespace
\textbf{Robot episode}\par\citep{p260207845}
& Observation frequency, action horizon, stopping rule, and time limit
& Success, observation-to-action delay distribution, missed deadlines, and interventions \\
\bottomrule
\end{tabularx}
\end{table*}

\paragraph{Preserving the reference decoder.}
A speculative decoder drafts tokens from early predictions and verifies them with later passes. PackLoop groups proposals from the same request so that several positions can share a cache read during verification \citep{p261130205}. One execution round can advance several positions at different depths. The number of sequential rounds per committed token can then fall below one, even when the reference decoder uses four passes at every position.

Packing can improve throughput even when it increases the number of sequential rounds. On Ouro-1.4B at four passes, packing raises the mean number of rounds per committed token from 0.94 to 1.15. Compared with placing each position in a separate row, it reduces cache reads per committed token from 6.6 to 2.0. At a context length of 1,024 with 64 concurrent requests on an H100, separate rows deliver $0.49\times$ the throughput of ordinary autoregressive decoding. The packed layout delivers $1.50\times$ that throughput \citep[Table~1]{p261130205}.

Under greedy decoding, the accelerated and reference decoders must produce identical tokens. PackLoop reproduced the reference tokens in the authors' FP32 tests with TF32 disabled \citep[Sec.~4 and Table~9]{p261130205}. In reduced precision, batch shape can affect even the reference decoder, and the authors assess task performance separately. For stochastic decoding, the requirement is to preserve the output distribution. Identical seeds need not yield identical sequences if the implementations assign random draws to different positions.

\paragraph{Deferring work in a rollout.}
A decoder can also process several positions together by postponing some of their updates. In ScaleRLT's mixed-depth policy for Ouro-1.4B, the first prediction uses four passes over the prompt. Thereafter every fourth input token receives a four-pass readout and the others a two-pass readout. A later four-pass prediction still needs deeper keys and values at preceding positions, but the decoder can wait and compute them together. Under the same readout policy, deferral yields $1.18$ to $1.54$ times the rollout throughput of immediate execution. Each of the four configurations was timed once on a GH200 in FP32 with CUDA graphs \citep[Table~4]{p261034427}. Batching saves time even though most tokens eventually receive all four passes.

When these rollouts supply data for reinforcement learning, the probabilities used in the loss must reflect the policy that sampled the tokens. Grouping updates can change those probabilities through floating-point rounding. ScaleRLT replays the rollout schedule without gradients to recover the log probabilities of the sampled tokens, then differentiates through a dense computation \citep[Eq.~1 and Table~2]{p261034427}. The replay supplies the numerical values for the loss, while the dense computation supplies the gradients.

\subsection{Reproducible comparisons across workloads}

For a software agent, decoder throughput captures only part of the time needed to complete a task. Other workloads also require measurements beyond a single model call (Table~\ref{tab:system-report}). In robotic control, a fall in mean depth can leave the longest delays unchanged. Relating the iterations in RD-VLA \citep[Table~II]{p260207845} to the rate of new observations requires timing the interval from image capture to action. In visual question answering, several questions may refer to the same image. A system can share the encoding cost up to the first operation that uses information specific to a question.

\paragraph{Runtime validation.}
A timing comparison is meaningful only if the implementations still perform the intended computation. In an audit of iterative networks, deployed versions of Maze and DeepThinking ran without reporting errors yet solved none of the mazes in their respective tests \citep{p261139471}. The authors detected divergence by comparing early hidden states with a reference run.

For a recurrent Transformer, feeding both implementations the same tokens prevents differences in earlier predictions from changing later inputs. Comparing hidden states at each pass can then locate the first divergence between cached and uncached runs. The tolerance should reflect numerical precision. If compression deliberately introduces approximation error, the comparison should also measure the effect on task quality.

Stochastic initialization complicates this comparison. Huginn can initialize a token from fresh noise or the preceding token's final state \citep[Sec.~6.3]{p250205171}. With fresh noise, reusing a prefix can change which random draws reach later tokens. In a study of Huginn-0125 on a GH200, \citet[Sec.~4.4]{p261105150} associate the noise with the request seed, position, and channel. Repeated uncached runs agree token for token on all 128 prompts. When the cache supplies 496 of 512 prompt tokens, only 108 outputs match the uncached run. The GPU processes a shorter suffix, which can change rounding even when each position receives the same noise. Reproducing the comparison requires the initialization rule, assignment of random draws, and prefill chunk size as well as the seed.

\paragraph{Reproducing depth comparisons.}
A fixed checkpoint allows several inference policies to be compared without retraining. For example, the \href{https://github.com/seal-rg/recurrent-pretraining}{Huginn} implementation \citep{p250205171} exposes the pass count at inference, and the \href{https://ouro-llm.github.io/}{Ouro} checkpoints \citep{p251025741} allow separate depth sweeps for the base and reasoning models. Even with identical weights, a change in the prompt, tokenizer, or scoring rule can alter which examples benefit from another pass.

Reproducing a speedup also requires matching how the policy runs. In \href{https://github.com/raymin0223/mixture_of_recursions}{Mixture-of-Recursions}, the router chooses which tokens continue and the attention policy determines which keys remain visible \citep{p250710524}. Even with both choices fixed, the cost of gathering tokens and reading the cache can vary, as the \href{https://github.com/Superone77/FlashLoop}{FlashLoop} kernels illustrate \citep{p260929812}. Replaying the same routes isolates this cost. Repeating the evaluation with the router active tests whether numerical differences also change which tokens continue.

A system that saves time on some requests can spend more on others. The remaining problem is to identify which inputs would benefit from the extra computation.
\section{Challenges and Future Directions}\label{sec:09}

A longer sequence of operations may require more computation, but giving a model more passes does not always help. In the state-tracking experiment of Section~\ref{sec:operands}, the model must recover the contents of five slots after a series of swaps. On sequences of 20--40 swaps, increasing the budget from one to about 1.25 passes per swap raised exact-match accuracy from 20.0\% to 29.4\%. On sequences of 40--80 swaps, the same model achieved at most 0.2\% accuracy across the five budgets tested \citep[Table~D.1]{p261129171}.

Each swap follows the same rule, however long the sequence. What changes is how long the model may need to retain a value before using it again. If the model has yet to perform the last few swaps, another pass could help it finish. If it has overwritten a value, it may have to reconstruct an earlier part of the computation. How can we tell which of these failures has occurred?

\subsection{When does a learned operation generalize?}\label{sec:transfer-test}

\paragraph{Finding and using intermediate results.}
One way to diagnose a failed swap is to direct the model to the correct slots without supplying their contents. A related intervention has already been tested on the expression trees of Section~\ref{sec:operands}. Restricting attention to the correct operand positions raised accuracy from 10\% to 63\% on trees of depth five. At depth eight, accuracy remained near 12\% with or without that guidance \citep{p261212889}. The next step is to test whether the model has computed and retained the values it needs at those positions.

Consider a model trained to evaluate $(a+b)(c+d)$ by storing each sum at its plus sign. If the product is wrong even when the multiplication step can read only those two positions, we could supply the correct sums there. Suppose this intervention restores the correct product. Comparing the original values just after addition and just before multiplication could then reveal whether the model made an error in addition or lost a sum it had computed correctly.

A further question is whether the model can use the same value in different calculations. To extend studies of state tracking and permutation traversal \citep{p261129171,p261024135}, we could exchange intermediate states between calculations that both yield seven. Suppose the next instruction doubles the value in one calculation and subtracts three in the other. If the instructions occupy separate positions, we can exchange the states encoding seven while leaving the instructions intact. A transferable representation should preserve both answers, 14 and 4. Substituting a state that encodes eight should change them to 16 and 5.

As a control, we could exchange states between calculations with identical next instructions. Failure in this case could mean that the intervention disrupted the state or targeted the wrong pass. Failure only when the instructions differ would suggest that the model encodes a value in a way specific to its subsequent use.

\paragraph{Training for revision and retention.}
A model may need to preserve one value while revising another. TRM keeps its current answer separate from the latent state it uses for further computation \citep{p251004871}. Results from \citet{p261019768} suggest one reason to separate the two. Freezing a state once it yields a correct answer can deprive other positions of information they need on later passes.

The multiplication example offers a way to test both retention and revision. We could supply the first sum either before the model computes the second or just before it multiplies them. Only the first condition requires the model to retain the sum over a delay. Occasionally correcting the supplied sum during that delay would test whether the model can revise a value it has learned to preserve. If the second sum is nonzero and multiplication is reliable, the product reveals which value the model used.

\subsection{How much can a stopping policy gain?}\label{sec:selector}

Further computation can undo an earlier success. If the later exit only corrects mistakes, stopping early can save work but cannot raise accuracy above that of the later exit. If it also introduces errors, a policy that anticipates those errors could outperform both fixed exits.

\paragraph{Limits of aggregate accuracy.}
Huginn answered 27 of 128 ARC-Challenge questions correctly at pass 24 and the same number at pass 32 (Section~\ref{sec:freezing}). If the two sets of correct answers were disjoint, a selector with access to the answer key could solve 54 questions. In fact, Huginn answered 24 questions correctly at both depths \citep[Table~7]{p260921383}, so even a perfect selector could solve only $27+27-24=30$.

More generally, suppose we score both predictions on each example as correct or incorrect and weight all examples equally. Let $C_r$ and $C_s$ denote correct predictions at depths $r<s$, with accuracies $p=\Pr(C_r)$ and $q=\Pr(C_s)$. An oracle chooses a correct prediction whenever either exit supplies one \citep[Sec.~4.6, Eq.~13]{lu2026}. Its gain over always stopping at $r$ is the fraction of examples corrected at $s$, $b=\Pr(\neg C_r,C_s)$. If only $p$ and $q$ are known, the Fr\'echet--Hoeffding bounds \citep[Eq.~1]{lin2014} give
\begin{equation}
  \max(0,q-p)\ \leq\ b\ \leq\ \min(q,1-p).
  \label{eq:correction-bounds}
\end{equation}
The more often the exits get the same examples right, the fewer mistakes the later exit can correct. Maximum overlap gives the lower bound and minimum overlap gives the upper bound.

\begin{figure*}[t]
\centering
\resizebox{\linewidth}{!}{%
\begin{tikzpicture}[paper]
  \foreach \offset/\panel/\heading/\oracle in {
    0/1/{(a) One correction, no new errors}/70,
    243/2/{(b) Four corrections, three new errors}/100}{
    \begin{scope}[xshift=\offset pt]
     \node[leftlabel] at (0,109) {\heading};
     \draw[slate] (0,99) -- (224,99);
     \foreach \x/\lab in {0/Item,1/Exit $r$,2/Exit $s$,3/Change}{
        \node[anchor=west] at (0,88-\x*20) {\lab};
     }
     \foreach \i in {1,...,10}{
       \pgfmathsetmacro{\cx}{34+18.1*\i}
       \node[text=slate] at (\cx,88) {\i};
       \pgfmathtruncatemacro{\early}{\i<=6}
       \pgfmathtruncatemacro{\late}{(\panel==1)*(\i<=7)+(\panel==2)*(\i>=4)}
       \ifnum\early=\late\else
          \ifnum\late=1
            \fill[mist] (\cx-8.6,19) rectangle ++(17.2,58);
          \else
            \fill[warm] (\cx-8.6,19) rectangle ++(17.2,58);
          \fi
       \fi
       \foreach \h/\rightanswer in {68/\early,48/\late}{
         \ifnum\rightanswer=1
           \fill[navy] (\cx,\h) circle[radius=3.4pt];
         \else
           \draw[slate,line width=1.05pt] (\cx-2.6,\h-2.6) -- ++(5.2,5.2)
                              (\cx-2.6,\h+2.6) -- ++(5.2,-5.2);
         \fi
       }
       \ifnum\early=\late
         \draw[slate,line width=.86pt] (\cx-3.0,26.65) -- ++(6,0)
               (\cx-3.0,29.35) -- ++(6,0);
       \else
         \ifnum\late=1
           \draw[navy,line width=1.06pt] (\cx-3.2,28) -- ++(6.4,0)
                 (\cx,24.8) -- ++(0,6.4);
         \else
           \draw[burnt,line width=1.06pt] (\cx-3.2,28) -- ++(6.4,0);
         \fi
       \fi
     }
     \draw[slate] (0,17)--(224,17);
     \node[anchor=west] at (0,6) {Accuracy $60\%\to70\%$};
     \node[anchor=east,text=navy,font=\plottitle] at (224,6) {Oracle accuracy \oracle\%};
    \end{scope}
  }
\end{tikzpicture}
}
\caption{\textbf{The same gain in accuracy can conceal different numbers of corrections and new errors.}
Each column is one item. Dots denote correct predictions and crosses denote errors. The last row marks a correction ($+$), a new error ($-$), or unchanged correctness ($=$).
An oracle keeps a correct prediction from either exit. In (a) it matches the later exit. In (b) it also preserves three earlier correct answers. The correction rates $b=0.1$ and $0.4$ attain the bounds in Equation~\eqref{eq:correction-bounds}.}
\label{fig:paired}
\end{figure*}

For a policy that selects an exit for each input, a more demanding baseline is the better of the two fixed exits. The oracle gains $p+b-\max(p,q)$ over this baseline. By Equation~\eqref{eq:answer-turnover}, the gain equals the smaller of the correction rate and the new-error rate.

In both panels of Figure~\ref{fig:paired}, accuracy rises from 60\% to 70\% between exits. In (a), the later exit corrects one mistake and introduces none, so a selector can save work but cannot improve on 70\%. In (b), the later exit corrects four mistakes and introduces three. An oracle that retains the three correct answers lost at the later exit reaches 100\%.

The results for two-hop questions in Figure~\ref{fig:replay} resemble those in panel (a). Across five comparisons, increasing depth from one pass to three raises accuracy by 9.76--15.94 percentage points. Few answers that were correct after one pass become incorrect after three, so an oracle choosing between the two exits gains only another 0.43--1.09 points.

Most benchmark scores leave the extent of this overlap unknown. All 20 checkpoint--benchmark pairs in Figure~\ref{fig:ouro} score lower at eight passes than at four. The model may have corrected no errors, or it may have corrected many while introducing even more. For equally weighted binary outcomes, reporting how many examples both exits solve alongside the two accuracy scores would allow us to recover the number of corrections. Repeated generations and category averages also require a rule for pairing and weighting observations. Distributional metrics such as Fr\'echet Inception Distance do not assign a binary outcome to each example.

\paragraph{Estimating the value of continuing.}
A controller has to predict the benefit of another pass from the information already available. To measure that benefit, we need to compare stopping and continuing from the same state. In LoopFormer, for example, the planned depth can affect the very first update (Section~\ref{sec:preserve}). Extending a short run midway may then produce a different answer from choosing the longer run at the outset.

Let $Z_r$ denote the information available at depth $r$, $Y_t$ the indicator of a correct answer at exit $t$, and $\Delta c$ the additional cost of continuing to $s$. If each unit of cost carries a penalty $\lambda\geq 0$, the expected advantage of continuing is
\begin{equation}
 g(z) = \mathrm{E}\openSquare Y_s-Y_r-\lambda\,\Delta c \mid Z_r=z\closeSquare .
  \label{eq:advantage}
\end{equation}
If costs add across inputs and the decision affects no other prediction, continuing when $g(z)>0$ maximizes expected reward after costs. Uncertainty can be a poor guide to the sign of $g$. A model may be unsure of its answer because it has yet to find a fact in the prompt or because the prompt omits that fact. Can a controller distinguish the two cases from the states it has observed?

An alternative to estimating the benefit of continuing is to predict whether the current answer is correct. \citet[Fig.~3 and Table~5]{p261209641} compared the two approaches in a conventional 24-layer model. One controller predicted current correctness and the other predicted the change in correctness under a specified continuation policy. At single-query latencies matched to within 2\%, the first controller achieved higher task accuracy in 21 of 33 comparisons and the second in 11, with one tie. The comparisons span 16 combinations of task and random seed.

Deployment logs rarely record what would have happened had the model continued on inputs where it stopped. To estimate $g$, one could run both paths on held-out inputs or continue on a random sample of inputs that would otherwise have stopped. Weighting the sampled observations by the inverse of their selection probabilities would allow us to estimate how often another pass helps or hurts.

\paragraph{Interactions between exit decisions.}
Early-exit classifiers can bound the risk of error when selecting a prediction \citep{jazbec2023,jazbec2024}. In recurrent generation, a decision at one position can affect later predictions and even other requests in the batch. A later token may need an updated version of a state that already yielded a correct answer (Section~\ref{sec:freezing}). An extra pass may fill an idle slot in the batch or delay every request in it.

Consider a prompt that states a fact and later asks about it. Vary the depth at the fact and at the question independently, using two depths at each position. Comparing all four combinations would show whether more work on the question can compensate for an early exit at the fact. A decoder that can revisit the earlier position would also let us measure the cost of recovering the missing state.

\subsection{How should training and inference budgets be coupled?}

An interactive service may have time for only a few passes, whereas a system processing documents overnight can afford many more. A controller can allocate passes among requests, but the value of each pass depends in part on how the model was trained. How can we reward accurate early predictions while preserving the model's ability to improve them?

\paragraph{Training for a mix of requests.}
Two aspects of training may interact. Introducing a range of depths after an initial period of short runs rewards the model for making useful predictions early \citep{p261014252}. How far gradients propagate through the recurrent block affects what the model can learn from longer runs \citep{p261026030}. Truncating backpropagation can prevent the final loss from rewarding an early update whose benefit appears several passes later. Varying both schedules at fixed pretraining cost would test when better early predictions come at the expense of later ones.

Training a separate model for each workload avoids this compromise but requires more storage. A single model running at variable depth can leave processors idle as requests finish at different times. Comparing these alternatives requires specifying the mix of requests and how many requests will share the cost of training.

\paragraph{Reinvesting parameter savings.}
Sharing weights frees space for other parameters. At similar parameter and computation budgets, adding experts and adjusting the balance between depth and width yield nearly identical mean validation losses, although the preferred design varies across datasets \citep{p261134276}. Other possibilities include enlarging the input encoder or learning a small correction for each pass \citep{p241020672}. Each choice changes how much training data a parameter sees. The encoder processes every input, an expert processes only the tokens routed to it, and a late correction applies only to tokens that reach that pass.

A token can contribute to the training of the same expert several times, even when different routers allocate the work on successive passes. In \mbox{MiMiMo}, a separate router selects experts on each of two passes \citep{p261213385}. If the routers never select the same experts, the model effectively has two separate pools. Even when the pools overlap, individual tokens may visit entirely different experts on the two passes.

To measure how often tokens return to the same expert, we need to account for the fact that some experts receive many more tokens than others. Shuffling second-pass assignments among tokens within each layer and sequence would preserve expert frequencies and give the overlap expected from random pairing.

Even overlap above this baseline could arise because both routers respond to the same feature of a token. To test whether reusing an expert actually improves prediction, one could exchange second-pass assignments between tokens with similar router scores. Some exchanges would preserve the overlap between passes, while others would reduce it. Both would keep the load on each expert fixed. Matching the change in router scores across the two groups would help distinguish the effect of reuse from the cost of choosing a less preferred expert.

\subsection{When should the model seek more evidence?}

Additional passes can help a model interpret the evidence it has. In an interactive setting it may also be able to gather new evidence. A model examining a partly occluded scene could run another pass over the image or request a view from another angle. If the relevant detail is visible but hard to recognize, more computation may suffice. If the detail is hidden, a new view could reveal it. The model must decide which action to take before seeing that view.

\paragraph{Additional views or additional depth.}
An experiment could pair each initial image with three alternative views that differ in what they reveal. One would repeat the visible information, another would reveal the answer directly, and a third would supply a clue that requires both views to interpret. Varying encoder depth for each pair would show when the model needs additional computation to use the new evidence.

A policy that chooses whether to answer, run another pass, or request a new image could learn to request a view whenever much of the scene is occluded. Changing how well occlusion predicts the usefulness of the second view at test time would reveal reliance on that cue. Varying whether the visual encoder sees the question, as in Section~\ref{sec:vision-language}, could test whether the model can identify the particular information it lacks \citep{p261119827,p261030824}.

\paragraph{The cost of delayed action.}
For a robot, a more accurate action may arrive too late. Suppose two controllers see the same frame at time $t$. The shallow controller takes $d_r$ seconds to choose an action and the deeper one takes $d_s$ seconds, with $d_r<d_s$ for depths $r<s$. A third condition would delay the shallow controller's action until $t+d_s$. Comparing both controllers at this common execution time measures the benefit of greater depth at a fixed delay. Comparing the shallow controller with and without the delay measures the cost of waiting.

A simulator could extend existing comparisons of recurrent action heads \citep{p260207845} by starting the policies from identical states, applying the same external disturbances, and fixing the length of each action sequence. Once the policies take different actions, they receive different observations. Success over the full episode captures the consequences of that divergence. Repeating the experiment at different scene speeds would reveal when the cost of acting on stale observations outweighs the gain in prediction quality.

\paragraph{How changes propagate during generation.}
Just as a robot's action changes what it sees next, each denoising step in image generation produces the input to the next step. Two runs could start with the same noisy image and differ only in the number of passes at one step. Comparing the immediate predictions and then the final images would show how much of the initial change survives sampling. In a stochastic sampler, using the same later noise draws reduces the variance of paired differences when the outcomes are positively correlated. Moving a pass from a later step to an earlier one would test how best to allocate a fixed budget.

The preferred allocation may depend on what the evaluation rewards. In Figure~\ref{fig:image-depth}, lower Fr\'echet Inception Distance sometimes coincides with lower recall \citep{p261017877}. A model could improve average image quality by generating more typical examples at the expense of rare combinations of attributes. Holding the distribution of requested classes fixed while varying depth could reveal which combinations become less frequent.

\subsection{Reliability across exits}

\paragraph{How safety varies with depth.}
Average scores can conceal failures at particular exits. In language generation, one concern is whether safeguards learned at the final exit also apply at earlier exits. On 330 HEx-PHI prompts, an automated judge rates Ouro's responses as less harmful at greater depths \citep[Sec.~7.1 and Fig.~8]{p251025741}. The base and Thinking variants use different decoding settings and output limits, so the trend is clearest within each variant. On adversarially modified prompts, \citet[Fig.~3]{p261010625} report higher attack success at an intermediate exit than at the final exit for some policies on Ouro-2.6B. Evaluating every exit on the same requests with the same scoring rule would show which inputs account for the differences.

The information needed to recognize a harmful request may become available before the model gives a reliable refusal. On a tuned Ouro-2.6B-Thinking checkpoint, a linear score distinguishes harmful from benign prompts at the first readout with a cross-validated area under the ROC curve of 0.781 \citep{p261209976}. The output head's preference for refusal tokens continues to change across readouts. The implementation computes all four passes even when evaluating the first readout, leaving any potential time savings unmeasured.

The choice of which pass to supervise can also affect responses to benign requests. Two low-rank adapters for Ouro-1.4B use the same refusal data and training schedule \citep[Sec.~7 and Table~15]{p261015218}. At the first exit, refusal rates on benign requests average 89.9\% with supervision at the final pass and 54.9\% when the supervised depth is sampled uniformly for each example. Both rates average three runs after filtering for text quality, and the filter retains different subsets of requests for the two adapters.

Scoring every response on the same requests would help distinguish inappropriate compliance, unnecessary refusal, and unintelligible text. Even a reliable estimate for each exit in isolation may misrepresent the behavior of an adaptive policy. The policy may select an exit most often on requests it handles poorly, and it can change depths within a response.

\paragraph{Replaying exit decisions.}
Small numerical changes due to precision, batching, or cache layout can push a gate score across its threshold. To locate the first discrepancy between runs, one can first compare states and gate scores with the tokens and exits fixed. Keeping the tokens fixed while letting the gate choose when to exit reveals the first change in depth. Free generation with paired random draws can then reveal the effect on the response.

The cache discrepancies in Table~\ref{tab:cache-conditions} and the deployment failures studied by \citet{p261139471} illustrate the value of releasing reference inputs, predictions, exit decisions, and numerical tolerances alongside model weights. Such cases would help detect changes in an implementation. Estimating how often users would encounter the resulting errors requires a separate sample from the intended workload.

\subsection{Limits of the available evidence}

Many of these questions require observing how the same input fares at different depths. In visual question answering, the published scores in Section~\ref{sec:adaptation} support comparisons at a common budget but do not reveal which questions benefit from extra passes. The records in Section~\ref{sec:replay} include paired predictions for individual questions, but the answer choices are fixed and the records contain no timings. Extending the comparison to free generation would require complete responses to the same prompts and the time each policy took to produce them.

Even a complete record of one model's predictions leaves open how reliably training produces the observed behavior. Evaluating a single checkpoint at several depths isolates the effect of changing its inference budget, as in Figures~\ref{fig:ouro}, \ref{fig:image-depth}, and~\ref{fig:adaptive}. Repeating the evaluation across tasks reveals how the value of depth varies with the input. Establishing whether a training objective consistently improves the use of depth also requires comparing independently trained models.
\newpage

\section{Conclusion}\label{sec:10}

One motivation for sharing weights in early translation models was to reduce the number of parameters at a given computational depth. Inference-time scaling reverses the comparison. With the weights fixed, how much more can the model accomplish by applying the same layers again?

A model can use extra passes to compose a longer chain of operations, to refine an estimate, or to do both. In a synthetic camera network, a model composed rotations along paths longer than any it saw in training. On real images, additional passes improved pose estimates even when one view overlapped every other view. Likewise, a question answering model still benefited from extra passes when the question supplied the entity that the first lookup would have identified. The gains on these shorter problems are consistent with refinement. Establishing that a model can compose more operations requires testing it on longer chains.

The role of an intermediate result also shapes how it should be supervised. In MRI reconstruction, comparing successive estimates with the target image helped preserve image quality over a wider range of depths. In a graph task, evidence could travel only one edge per pass. Requiring a prediction before the evidence could reach the answer position impaired generalization to longer paths. An intermediate state can give the next pass exactly what it needs while offering little basis for a final prediction.

When several depths yield useful predictions, the value of choosing a depth for each input depends on how we measure both accuracy and cost. In our reanalysis of visual question answering, a schedule fitted retrospectively by benchmark came close to the adaptive policy when each benchmark counted equally. The gap widened when each question counted equally. On two-hop text questions, prioritizing uncertain answers over short inputs improved accuracy when the model could reuse its first pass. When it had to repeat that pass, neither policy had a clear advantage.

The cost of one prediction can also be a poor guide to the cost of completing a task. A software agent may spend more computation per token yet finish in fewer interactions. A robot can lose the benefit of a more accurate prediction if the scene changes while it waits. Measuring both task success and elapsed time lets us compare an additional pass with the alternatives available to the model, including gathering new evidence and acting on its current estimate.

\newpage
\phantomsection
\addcontentsline{toc}{section}{\refname}\label{survey:refs}
\begingroup
\interlinepenalty=10000
\setlength{\bibsep}{4pt plus 1pt minus 1pt}
\raggedright
\catcode"266B=\active
\protected\def♫{{="[LinLibertine_R.otf]" at 10pt\musicglyph\char"266B\relax}}
\let\bibacute\'
\let\bibdot\.
\def\'#1{\ifx#1c\mathglyph{0107}{\bibacute{#1}}\else\bibacute{#1}\fi}
\def\.#1{\ifx#1Z\mathglyph{017B}{\bibdot{#1}}\else\bibdot{#1}\fi}
\ExplSyntaxOn
\cs_set_eq:NN \bibsource \href
\cs_set_protected:Npn \href #1#2
  {
    \bibsource{#1}{#2}
    \tl_if_in:nnT {#2} {arXiv}
      {\peek_meaning_remove:NT , {,\nobreakspace\ignorespaces}}
  }
\ExplSyntaxOff

\endgroup

\begin{thebibliography}{155}
\providecommand{\natexlab}[1]{#1}
\providecommand{\url}[1]{\texttt{#1}}
\expandafter\ifx\csname urlstyle\endcsname\relax
  \providecommand{\doi}[1]{doi: #1}\else
  \providecommand{\doi}{doi: \begingroup \urlstyle{rm}\Url}\fi

\bibitem[Adith(2026)]{p261139287}
Adith, A.
\newblock {VeloLoop: Mixture-of-Loops Observation Encoders for Flow-Matching
  Manipulation Policies}.
\newblock \href{https://arxiv.org/abs/2611.39287v1}{arXiv:2611.39287v1}, 2026.

\bibitem[Ai et~al.(2026)Ai, Han, Song, and Yue]{p260929768}
Ai, J., Han, P., Song, Y., and Yue, Z.
\newblock {Depth through recurrence: Looped transformers for flow-matching
  TTS}.
\newblock \href{https://arxiv.org/abs/2609.29768v2}{arXiv:2609.29768v2}, 2026.

\bibitem[An et~al.(2026{\natexlab{a}})An, Luo, and Grauman]{p261140542}
An, J., Luo, M., and Grauman, K.
\newblock {Thinking Deeper, Not Longer: Adaptive Looped Latent Reasoning for
  Video}.
\newblock \href{https://arxiv.org/abs/2611.40542v1}{arXiv:2611.40542v1},
  2026{\natexlab{a}}.

\bibitem[An et~al.(2026{\natexlab{b}})An, Jiao, and Chen]{p261129180}
An, X., Jiao, Z., and Chen, A.
\newblock {loopxDINO: Dense Visual Prediction via Iterative Latent Reasoning}.
\newblock \href{https://arxiv.org/abs/2611.29180v2}{arXiv:2611.29180v2},
  2026{\natexlab{b}}.

\bibitem[Azizi et~al.(2026{\natexlab{a}})Azizi, {Baghaei Potraghloo}, Fayyazi,
  Shokoufa, and Pedram]{p261015218}
Azizi, S., {Baghaei Potraghloo}, E., Fayyazi, A., Shokoufa, S., and Pedram, M.
\newblock {Running Fewer Loops Removes Refusal Behaviour in Recurrent-Depth
  Language Models}.
\newblock \href{https://arxiv.org/abs/2610.15218v1}{arXiv:2610.15218v1},
  2026{\natexlab{a}}.

\bibitem[Azizi et~al.(2026{\natexlab{b}})Azizi, {Baghaei Potraghloo}, and
  Pedram]{azizi2026}
Azizi, S., {Baghaei Potraghloo}, E., and Pedram, M.
\newblock {Looped Language Models: A Survey and Meta-Analysis of
  Recurrent-Depth Transformers}.
\newblock
  \href{https://www.preprints.org/manuscript/202610.1404/v1}{Preprints.org,
  202610.1404v1}, 2026{\natexlab{b}}.

\bibitem[{Back de Luca} \& Fountoulakis(2024){Back de Luca} and
  Fountoulakis]{p240201107}
{Back de Luca}, A. and Fountoulakis, K.
\newblock {Simulation of Graph Algorithms with Looped Transformers}.
\newblock In
  \emph{\href{https://proceedings.mlr.press/v235/back-de-luca24a.html}{Proceedings
  of the 41st International Conference on Machine Learning}}, volume 235 of
  \emph{Proceedings of Machine Learning Research}, pp.\  2319--2363, 2024.
\newblock \href{https://arxiv.org/abs/2402.01107v3}{arXiv:2402.01107v3}.

\bibitem[Bae et~al.(2025{\natexlab{a}})Bae, Fisch, Harutyunyan, Ji, Kim, and
  Schuster]{p241020672}
Bae, S., Fisch, A., Harutyunyan, H., Ji, Z., Kim, S., and Schuster, T.
\newblock {Relaxed Recursive Transformers: Effective Parameter Sharing with
  Layer-wise LoRA}.
\newblock In
  \emph{\href{https://proceedings.iclr.cc/paper_files/paper/2025/hash/54d6a55225cebbdc16fbb0e45c5bdf2b-Abstract-Conference.html}{International
  Conference on Learning Representations}}, pp.\  34282--34327,
  2025{\natexlab{a}}.
\newblock \href{https://arxiv.org/abs/2410.20672v3}{arXiv:2410.20672v3}.

\bibitem[Bae et~al.(2025{\natexlab{b}})Bae, Kim, Bayat, Kim, Ha, Schuster,
  Fisch, Harutyunyan, Ji, Courville, and Yun]{p250710524}
Bae, S., Kim, Y., Bayat, R., Kim, S., Ha, J., Schuster, T., Fisch, A.,
  Harutyunyan, H., Ji, Z., Courville, A., and Yun, S.-Y.
\newblock {Mixture-of-Recursions: Learning Dynamic Recursive Depths for
  Adaptive Token-Level Computation}.
\newblock In
  \emph{\href{https://proceedings.neurips.cc/paper_files/paper/2025/hash/8b08bbf8b420faa6eeb4020720582ec7-Abstract-Conference.html}{Advances
  in Neural Information Processing Systems}}, volume~38, pp.\  96572--96617,
  2025{\natexlab{b}}.
\newblock \href{https://arxiv.org/abs/2507.10524v3}{arXiv:2507.10524v3}.

\bibitem[Bai et~al.(2019)Bai, Kolter, and Koltun]{p190901377}
Bai, S., Kolter, J.~Z., and Koltun, V.
\newblock {Deep Equilibrium Models}.
\newblock In
  \emph{\href{https://proceedings.neurips.cc/paper_files/paper/2019/hash/01386bd6d8e091c2ab4c7c7de644d37b-Abstract.html}{Advances
  in Neural Information Processing Systems}}, volume~32, pp.\  690--701, 2019.
\newblock \href{https://arxiv.org/abs/1909.01377v2}{arXiv:1909.01377v2}.

\bibitem[Bai et~al.(2026)Bai, Qin, Liu, Wang, Tan, Li, Zhang, Lu, Zhang, Zhang,
  Xie, and Cai]{p261134276}
Bai, S., Qin, J., Liu, H., Wang, X., Tan, J., Li, J., Zhang, H., Lu, Y., Zhang,
  J., Zhang, K., Xie, Y., and Cai, X.
\newblock {Scaling Looped MoE Language Models under Matched Budgets:
  Information Flow and Parameter Allocation}.
\newblock \href{https://arxiv.org/abs/2611.34276v2}{arXiv:2611.34276v2}, 2026.

\bibitem[Banino et~al.(2021)Banino, Balaguer, and Blundell]{p210705407}
Banino, A., Balaguer, J., and Blundell, C.
\newblock {PonderNet: Learning to Ponder}.
\newblock \href{https://arxiv.org/abs/2107.05407v2}{arXiv:2107.05407v2}, 2021.

\bibitem[Blayney et~al.(2026)Blayney, Arroyo, Obando-Ceron, Castro, Courville,
  Bronstein, and Dong]{p260411791}
Blayney, H., Arroyo, {\'A}., Obando-Ceron, J., Castro, P.~S., Courville, A.,
  Bronstein, M., and Dong, X.
\newblock {A Mechanistic Analysis of Looped Reasoning Language Models}.
\newblock In
  \emph{\href{https://neurips.cc/virtual/2026/loc/sydney/poster/153805}{Conference
  on Neural Information Processing Systems}}, 2026.
\newblock \href{https://arxiv.org/abs/2604.11791v2}{arXiv:2604.11791v2}.

\bibitem[Bulat et~al.(2026)Bulat, Ouali, and Tzimiropoulos]{p261012448}
Bulat, A., Ouali, Y., and Tzimiropoulos, G.
\newblock {One Block, Multiple Depths: Recurrent Vision Transformers with
  Depth-Programmed Experts}.
\newblock \href{https://arxiv.org/abs/2610.12448v1}{arXiv:2610.12448v1}, 2026.

\bibitem[Burzio et~al.(2026)Burzio, Fischer, Elflein, Zhou, de~Lutio, Ren,
  Huang, Huang, Pollefeys, Leal-Taix{\'e}, Gojcic, and Turki]{p260530215}
Burzio, A., Fischer, T., Elflein, S., Zhou, Q., de~Lutio, R., Ren, J., Huang,
  J., Huang, S., Pollefeys, M., Leal-Taix{\'e}, L., Gojcic, Z., and Turki, H.
\newblock {D\'ej\`a View: Looping Transformers for Multi-View 3D
  Reconstruction}.
\newblock In
  \emph{\href{https://neurips.cc/virtual/2026/loc/sydney/poster/154303}{Conference
  on Neural Information Processing Systems}}, 2026.
\newblock \href{https://arxiv.org/abs/2605.30215v3}{arXiv:2605.30215v3}.

\bibitem[Byra et~al.(2026)Byra, Olszowiec, Stefanski, Gruszczynski, and
  Presta]{p260510661}
Byra, M., Olszowiec, P., Stefanski, G., Gruszczynski, G., and Presta, A.
\newblock {Investigating Single-Block Recurrence in Vision Transformers for
  Image Recognition}.
\newblock \href{https://arxiv.org/abs/2605.10661v2}{arXiv:2605.10661v2}, 2026.

\bibitem[Chen et~al.(2025)Chen, Li, Liang, Shi, and Song]{p241011268}
Chen, B., Li, X., Liang, Y., Shi, Z., and Song, Z.
\newblock {Bypassing the Exponential Dependency: Looped Transformers
  Efficiently Learn In-context by Multi-step Gradient Descent}.
\newblock In
  \emph{\href{https://proceedings.mlr.press/v258/chen25i.html}{Proceedings of
  the 28th International Conference on Artificial Intelligence and
  Statistics}}, volume 258 of \emph{Proceedings of Machine Learning Research},
  pp.\  4447--4455, 2025.

\bibitem[Chen(2026)]{p260321676}
Chen, H.-H.
\newblock {Thinking Deeper, Not Longer: Memory-Efficient Latent
  Chain-of-Thought with Depth-Recurrent Transformers for Compositional
  Generalization}.
\newblock \href{https://arxiv.org/abs/2603.21676v3}{arXiv:2603.21676v3}, 2026.

\bibitem[Chen et~al.(2026{\natexlab{a}})Chen, Li, Liang, Lao, and
  Liu]{p260523872}
Chen, L., Li, J., Liang, C., Lao, N., and Liu, Q.
\newblock {Training-Free Looped Transformers}.
\newblock \href{https://arxiv.org/abs/2605.23872v1}{arXiv:2605.23872v1},
  2026{\natexlab{a}}.

\bibitem[Chen et~al.(2026{\natexlab{b}})Chen, Hong, Liu, Huang, Lin, Chen, Fan,
  Jiang, and Li]{p261013106}
Chen, P., Hong, L., Liu, X., Huang, H., Lin, Z., Chen, J., Fan, Y., Jiang, J.,
  and Li, Y.
\newblock {Scaling RNA Foundation Models through Iterative Refinement}.
\newblock \href{https://arxiv.org/abs/2610.13106v1}{arXiv:2610.13106v1},
  2026{\natexlab{b}}.

\bibitem[Chen et~al.(2026{\natexlab{c}})Chen, Zhao, Xia, Lu, Wang, Chen, Zhang,
  Wang, Li, and Shen]{p250516782}
Chen, X., Zhao, A., Xia, H., Lu, X., Wang, H., Chen, Y., Zhang, W., Wang, J.,
  Li, W., and Shen, X.
\newblock {Reasoning Beyond Language: A Comprehensive Survey on Latent
  Chain-of-Thought Reasoning}.
\newblock In
  \emph{\href{https://aclanthology.org/2026.findings-emnlp.55/}{Findings of the
  Association for Computational Linguistics: EMNLP 2026}}, pp.\  1125--1143,
  2026{\natexlab{c}}.
\newblock \href{https://arxiv.org/abs/2505.16782v3}{arXiv:2505.16782v3}.

\bibitem[Chen et~al.(2026{\natexlab{d}})Chen, Zou, Sun, Liu, Zhang, and
  Su]{p261212494}
Chen, Z., Zou, Z., Sun, X., Liu, L., Zhang, D., and Su, Z.
\newblock {Looped Foundation Transformer for Video Geometry}.
\newblock \href{https://arxiv.org/abs/2612.12494v1}{arXiv:2612.12494v1},
  2026{\natexlab{d}}.

\bibitem[Chng et~al.(2026)Chng, Chen, Tong, Diao, Cai, Yang, Liu, Lu, Lin, and
  Huang]{p260940305}
Chng, Y.~X., Chen, T., Tong, W., Diao, H., Cai, Z., Yang, L., Liu, Z., Lu, L.,
  Lin, D., and Huang, G.
\newblock {Looped Diffusion Transformer}.
\newblock \href{https://arxiv.org/abs/2609.40305v1}{arXiv:2609.40305v1}, 2026.

\bibitem[{Conchello Vendrell} et~al.(2026){Conchello Vendrell}, {Padr{\'e}s
  Masdemont}, Grillo, Ros-Giralt, Behboodi, and Massoli]{p260507721}
{Conchello Vendrell}, V., {Padr{\'e}s Masdemont}, A., Grillo, N., Ros-Giralt,
  J., Behboodi, A., and Massoli, F.~V.
\newblock {Memory-Efficient Looped Transformer: Decoupling Compute from Memory
  in Looped Language Models}.
\newblock \href{https://arxiv.org/abs/2605.07721v3}{arXiv:2605.07721v3}, 2026.

\bibitem[Csord{\'a}s et~al.(2024)Csord{\'a}s, Irie, Schmidhuber, Potts, and
  Manning]{p240516039}
Csord{\'a}s, R., Irie, K., Schmidhuber, J., Potts, C., and Manning, C.~D.
\newblock {MoEUT: Mixture-of-Experts Universal Transformers}.
\newblock In
  \emph{\href{https://proceedings.neurips.cc/paper_files/paper/2024/hash/321387ba926b8e58d3591c0aeb52ffc2-Abstract-Conference.html}{Advances
  in Neural Information Processing Systems}}, volume~37, pp.\  28589--28614,
  2024.
\newblock \href{https://arxiv.org/abs/2405.16039v2}{arXiv:2405.16039v2}.

\bibitem[Dabre \& Fujita(2019)Dabre and Fujita]{p180705353}
Dabre, R. and Fujita, A.
\newblock {Recurrent Stacking of Layers for Compact Neural Machine Translation
  Models}.
\newblock In
  \emph{\href{https://ojs.aaai.org/index.php/AAAI/article/view/4590}{Proceedings
  of the AAAI Conference on Artificial Intelligence}}, volume~33, pp.\
  6292--6299, 2019.

\bibitem[Dao et~al.(2026)Dao, Liu, Yu, {Chan Santiago}, and Shang]{p261125595}
Dao, A., Liu, X., Yu, H., {Chan Santiago}, J.~A., and Shang, Y.
\newblock {LoopedWAM: Looped World Action Models for Elastic Inference}.
\newblock \href{https://arxiv.org/abs/2611.25595v3}{arXiv:2611.25595v3}, 2026.

\bibitem[Dehghani et~al.(2019)Dehghani, Gouws, Vinyals, Uszkoreit, and
  Kaiser]{p180703819}
Dehghani, M., Gouws, S., Vinyals, O., Uszkoreit, J., and Kaiser, {\L}.
\newblock {Universal Transformers}.
\newblock In
  \emph{\href{https://iclr.cc/virtual/2019/poster/1068}{International
  Conference on Learning Representations}}, pp.\  4274--4296, 2019.
\newblock \href{https://arxiv.org/abs/1807.03819v3}{arXiv:1807.03819v3}.

\bibitem[Fan et~al.(2025)Fan, Du, Ramchandran, and Lee]{p240915647}
Fan, Y., Du, Y., Ramchandran, K., and Lee, K.
\newblock {Looped Transformers for Length Generalization}.
\newblock In
  \emph{\href{https://proceedings.iclr.cc/paper_files/paper/2025/hash/25cc3adf8c85f7c70989cb8a97a691a7-Abstract-Conference.html}{International
  Conference on Learning Representations}}, pp.\  14502--14520, 2025.
\newblock \href{https://arxiv.org/abs/2409.15647v5}{arXiv:2409.15647v5}.

\bibitem[Fan et~al.(2026)Fan, Svete, and Lee]{p260631779}
Fan, Y., Svete, A., and Lee, K.
\newblock {Bridging the Gap Between Latent and Explicit Reasoning with Looped
  Transformers}.
\newblock \href{https://arxiv.org/abs/2606.31779v2}{arXiv:2606.31779v2}, 2026.

\bibitem[Fu et~al.(2026)Fu, You, Chen, Dai, Yang, and Wang]{p251108577}
Fu, T., You, Y., Chen, Z., Dai, G., Yang, H., and Wang, Y.
\newblock {Think-at-Hard: Dynamic Looped Transformers for Improved Reasoning}.
\newblock In
  \emph{\href{https://proceedings.mlr.press/v306/fu26t.html}{Proceedings of the
  43rd International Conference on Machine Learning}}, volume 306 of
  \emph{Proceedings of Machine Learning Research}, pp.\  32129--32154, 2026.

\bibitem[Gatmiry et~al.(2024)Gatmiry, Saunshi, Reddi, Jegelka, and
  Kumar]{p241008292}
Gatmiry, K., Saunshi, N., Reddi, S.~J., Jegelka, S., and Kumar, S.
\newblock {Can Looped Transformers Learn to Implement Multi-step Gradient
  Descent for In-context Learning?}
\newblock In
  \emph{\href{https://proceedings.mlr.press/v235/gatmiry24b.html}{Proceedings
  of the 41st International Conference on Machine Learning}}, volume 235 of
  \emph{Proceedings of Machine Learning Research}, pp.\  15130--15152, 2024.
\newblock \href{https://arxiv.org/abs/2410.08292v1}{arXiv:2410.08292v1}.

\bibitem[Geiping et~al.(2025)Geiping, McLeish, Jain, Kirchenbauer, Singh,
  Bartoldson, Kailkhura, Bhatele, and Goldstein]{p250205171}
Geiping, J., McLeish, S., Jain, N., Kirchenbauer, J., Singh, S., Bartoldson,
  B.~R., Kailkhura, B., Bhatele, A., and Goldstein, T.
\newblock {Scaling up Test-Time Compute with Latent Reasoning: A Recurrent
  Depth Approach}.
\newblock In
  \emph{\href{https://proceedings.neurips.cc/paper_files/paper/2025/hash/3b01972cf31e6fa0fe29e4b8b5c2a0a1-Abstract-Conference.html}{Advances
  in Neural Information Processing Systems}}, volume~38, pp.\  41340--41391,
  2025.
\newblock \href{https://arxiv.org/abs/2502.05171v2}{arXiv:2502.05171v2}.

\bibitem[Giannou et~al.(2023)Giannou, Rajput, Sohn, Lee, Lee, and
  Papailiopoulos]{p230113196}
Giannou, A., Rajput, S., Sohn, J.-y., Lee, K., Lee, J.~D., and Papailiopoulos,
  D.
\newblock {Looped Transformers as Programmable Computers}.
\newblock In
  \emph{\href{https://proceedings.mlr.press/v202/giannou23a.html}{Proceedings
  of the 40th International Conference on Machine Learning}}, volume 202 of
  \emph{Proceedings of Machine Learning Research}, pp.\  11398--11442, 2023.
\newblock \href{https://arxiv.org/abs/2301.13196v1}{arXiv:2301.13196v1}.

\bibitem[Goyal et~al.(2026)Goyal, Agrawal, Anil, Jain, Paul, and
  Kusupati]{p260409168}
Goyal, S., Agrawal, S., Anil, G.~G., Jain, P., Paul, S., and Kusupati, A.
\newblock {ELT: Elastic Looped Transformers for Visual Generation}.
\newblock In
  \emph{\href{https://link.springer.com/chapter/10.1007/978-3-032-37324-3_17}{Computer
  Vision -- ECCV 2026}}, volume 17056 of \emph{Lecture Notes in Computer
  Science}, pp.\  308--326, 2026.
\newblock \href{https://arxiv.org/abs/2604.09168v3}{arXiv:2604.09168v3}.

\bibitem[{Grau Garc{\'i}a} et~al.(2026){Grau Garc{\'i}a}, {Padr{\'e}s
  Masdemont}, Grillo, Ros-Giralt, Behboodi, and {Conchello
  Vendrell}]{p261011472}
{Grau Garc{\'i}a}, G., {Padr{\'e}s Masdemont}, A., Grillo, N., Ros-Giralt, J.,
  Behboodi, A., and {Conchello Vendrell}, V.
\newblock {From Chain-of-Thought to Loops: Non-Autoregressive Latent Reasoning
  via Looped Transformers}.
\newblock \href{https://arxiv.org/abs/2610.11472v1}{arXiv:2610.11472v1}, 2026.

\bibitem[Graves(2016)]{p160308983}
Graves, A.
\newblock {Adaptive Computation Time for Recurrent Neural Networks}.
\newblock \href{https://arxiv.org/abs/1603.08983v6}{arXiv:1603.08983v6}, 2016.

\bibitem[Gu et~al.(2019)Gu, Wang, and Zhao]{p190511006}
Gu, J., Wang, C., and Zhao, J.
\newblock {Levenshtein Transformer}.
\newblock In
  \emph{\href{https://proceedings.neurips.cc/paper_files/paper/2019/hash/675f9820626f5bc0afb47b57890b466e-Abstract.html}{Advances
  in Neural Information Processing Systems}}, volume~32, pp.\  11149--11159,
  2019.
\newblock \href{https://arxiv.org/abs/1905.11006v2}{arXiv:1905.11006v2}.

\bibitem[Guilhot et~al.(2026)Guilhot, Blayney, and Dong]{p261212889}
Guilhot, Q., Blayney, H., and Dong, X.
\newblock {Depth Is Not Enough: Compositional Generalization in Looped
  Transformers}.
\newblock \href{https://arxiv.org/abs/2612.12889v1}{arXiv:2612.12889v1}, 2026.

\bibitem[G{\"u}lbahar et~al.(2026)G{\"u}lbahar, Edman, and Fraser]{p260826973}
G{\"u}lbahar, S., Edman, L., and Fraser, A.
\newblock {Squeezing More from Limited Data with Recursive Transformers}.
\newblock \href{https://arxiv.org/abs/2608.26973v1}{arXiv:2608.26973v1}, 2026.

\bibitem[Hao et~al.(2026)Hao, Yue, Wu, Gao, Lai, Wang, Ni, Du, and
  Li]{p261112293}
Hao, C., Yue, W., Wu, Y., Gao, B., Lai, T., Wang, M., Ni, Y., Du, H., and Li,
  Y.
\newblock {Depth as a Candidate Source: Portfolio Allocation for Recurrent
  Test-Time Scaling in Large Language Models}.
\newblock \href{https://arxiv.org/abs/2611.12293v1}{arXiv:2611.12293v1}, 2026.

\bibitem[Hao et~al.(2025)Hao, Sukhbaatar, Su, Li, Hu, Weston, and
  Tian]{p241206769}
Hao, S., Sukhbaatar, S., Su, D., Li, X., Hu, Z., Weston, J., and Tian, Y.
\newblock {Training Large Language Models to Reason in a Continuous Latent
  Space}.
\newblock In
  \emph{\href{https://proceedings.colm.cc/paper_files/paper/2025/hash/ed032b08a8822c3635cdcd961012ce60-Abstract-Conference.html}{Conference
  on Language Models}}, 2025.
\newblock \href{https://arxiv.org/abs/2412.06769v4}{arXiv:2412.06769v4}.

\bibitem[He et~al.(2026{\natexlab{a}})He, Han, Yu, Huang, Zhang, Wang, and
  Zhang]{p261215467}
He, Y., Han, B., Yu, A., Huang, Y., Zhang, X., Wang, B., and Zhang, S.
\newblock {MixLoop: Mixed-Depth Serving of Looped Language Models via
  Model-System Co-Design}.
\newblock \href{https://arxiv.org/abs/2612.15467v1}{arXiv:2612.15467v1},
  2026{\natexlab{a}}.

\bibitem[He et~al.(2026{\natexlab{b}})He, Xie, Zheng, Gao, Wang, Hsu, Wang, Lu,
  Li, and Huang]{p261114947}
He, Y., Xie, Y., Zheng, Y., Gao, Y., Wang, L., Hsu, Y.-C., Wang, Y., Lu, M.,
  Li, D., and Huang, X.
\newblock {One Block Is Enough: LoopMR for Accelerated MRI Reconstruction}.
\newblock \href{https://arxiv.org/abs/2611.14947v2}{arXiv:2611.14947v2},
  2026{\natexlab{b}}.

\bibitem[Ho et~al.(2020)Ho, {Duong Nguyen}, Sugawara, and Aizawa]{ho2020}
Ho, X., {Duong Nguyen}, A.-K., Sugawara, S., and Aizawa, A.
\newblock {Constructing A Multi-hop QA Dataset for Comprehensive Evaluation of
  Reasoning Steps}.
\newblock In
  \emph{\href{https://aclanthology.org/2020.coling-main.580/}{Proceedings of
  the 28th International Conference on Computational Linguistics}}, pp.\
  6609--6625, 2020.

\bibitem[Howlader et~al.(2026)Howlader, Roy, Islam, and Le]{p260806727}
Howlader, K., Roy, T., Islam, M.~T., and Le, W.
\newblock {bioMoR: Biology-Guided Mixture-of-Recursions for Effective Genomic
  Learning}.
\newblock \href{https://arxiv.org/abs/2608.06727v2}{arXiv:2608.06727v2}, 2026.

\bibitem[Hu \& Zhang(2026)Hu and Zhang]{p261119827}
Hu, Z. and Zhang, Y.
\newblock {When Does Reusing Layers Help Multimodal Embeddings?}
\newblock \href{https://arxiv.org/abs/2611.19827v1}{arXiv:2611.19827v1}, 2026.

\bibitem[Huang et~al.(2026{\natexlab{a}})Huang, Shi, Chen, Wen, Liu, Xing, and
  Ma]{p261023036}
Huang, B., Shi, C., Chen, J., Wen, S., Liu, Z., Xing, E., and Ma, X.
\newblock {Towards Looped Models Done Right, Part I: Topology, Input Injection,
  Recurrent-State Design}.
\newblock \href{https://arxiv.org/abs/2610.23036v1}{arXiv:2610.23036v1},
  2026{\natexlab{a}}.

\bibitem[Huang et~al.(2026{\natexlab{b}})Huang, Liu, Zhang, Chao, Zheng, and
  Cao]{p261122728}
Huang, W., Liu, Z., Zhang, Y., Chao, F., Zheng, X., and Cao, L.
\newblock {LoopZip: Visual Token Compression for Efficient Looped
  Vision-Language Models}.
\newblock \href{https://arxiv.org/abs/2611.22728v3}{arXiv:2611.22728v3},
  2026{\natexlab{b}}.

\bibitem[Jaegle et~al.(2021)Jaegle, Gimeno, Brock, Zisserman, Vinyals, and
  Carreira]{p210303206}
Jaegle, A., Gimeno, F., Brock, A., Zisserman, A., Vinyals, O., and Carreira, J.
\newblock {Perceiver: General Perception with Iterative Attention}.
\newblock In
  \emph{\href{https://proceedings.mlr.press/v139/jaegle21a/jaegle21a.pdf}{Proceedings
  of the 38th International Conference on Machine Learning}}, volume 139 of
  \emph{Proceedings of Machine Learning Research}, pp.\  4651--4664, 2021.

\bibitem[Jazbec et~al.(2023)Jazbec, Allingham, Zhang, and
  Nalisnick]{jazbec2023}
Jazbec, M., Allingham, J.~U., Zhang, D., and Nalisnick, E.
\newblock {Towards Anytime Classification in Early-Exit Architectures by
  Enforcing Conditional Monotonicity}.
\newblock In
  \emph{\href{https://proceedings.neurips.cc/paper_files/paper/2023/hash/af2d9fb5bcee19ef2dfa70d843520c97-Abstract-Conference.html}{Advances
  in Neural Information Processing Systems}}, volume~36, pp.\  56138--56168,
  2023.

\bibitem[Jazbec et~al.(2024)Jazbec, Timans, {Had{\v z}i Veljkovi{\'c}},
  Sakmann, Zhang, Naesseth, and Nalisnick]{jazbec2024}
Jazbec, M., Timans, A., {Had{\v z}i Veljkovi{\'c}}, T., Sakmann, K., Zhang, D.,
  Naesseth, C.~A., and Nalisnick, E.
\newblock {Fast yet Safe: Early-Exiting with Risk Control}.
\newblock In
  \emph{\href{https://proceedings.neurips.cc/paper_files/paper/2024/hash/ea5a63f7ddb82e58623693fd1f4933f7-Abstract-Conference.html}{Advances
  in Neural Information Processing Systems}}, volume~37, pp.\  129825--129854,
  2024.

\bibitem[Jeddi et~al.(2026)Jeddi, Ciccone, and Taati]{p260211451}
Jeddi, A., Ciccone, M., and Taati, B.
\newblock {LoopFormer: Elastic-Depth Looped Transformers for Latent Reasoning
  via Shortcut Modulation}.
\newblock In
  \emph{\href{https://proceedings.iclr.cc/paper_files/paper/2026/hash/4edfc7fb472789e31de455f8735ecbc3-Abstract-Conference.html}{International
  Conference on Learning Representations}}, pp.\  47529--47546, 2026.
\newblock \href{https://arxiv.org/abs/2602.11451v1}{arXiv:2602.11451v1}.

\bibitem[Jha et~al.(2026)Jha, Liao, Vernon, Chandar, and Fournier]{p261026747}
Jha, S., Liao, Q., Vernon, R., Chandar, S., and Fournier, Q.
\newblock {recAMPLIFY: Large-Scale Pretraining of Recursive Protein Language
  Models}.
\newblock \href{https://arxiv.org/abs/2610.26747v1}{arXiv:2610.26747v1}, 2026.

\bibitem[Jolicoeur-Martineau(2025)]{p251004871}
Jolicoeur-Martineau, A.
\newblock {Less is More: Recursive Reasoning with Tiny Networks}.
\newblock \href{https://arxiv.org/abs/2510.04871v1}{arXiv:2510.04871v1}, 2025.

\bibitem[Jung et~al.(2026)Jung, Jung, Koh, and Choi]{p261129171}
Jung, Y., Jung, S., Koh, L.~N., and Choi, Y.
\newblock {What Makes Recurrence Generalize Across Lengths?}
\newblock \href{https://arxiv.org/abs/2611.29171v1}{arXiv:2611.29171v1}, 2026.

\bibitem[Kaloga et~al.(2026)Kaloga, Kumar, Sheikh, Khalil, Motlicek, and
  Kodrasi]{p260604678}
Kaloga, Y., Kumar, S., Sheikh, S.~A., Khalil, D., Motlicek, P., and Kodrasi, I.
\newblock {Test-Time Compute Scaling for ASR with Depth-Conditioned Looped
  Transformers}.
\newblock \href{https://arxiv.org/abs/2606.04678v2}{arXiv:2606.04678v2}, 2026.

\bibitem[Kim et~al.(2026{\natexlab{a}})Kim, Lee, Cho, Han, Han, and
  Kim]{p261010381}
Kim, H., Lee, J., Cho, S., Han, D., Han, I., and Kim, S.
\newblock {ResidualQuant: KV Cache Quantization for Looped Transformers with
  2-Bit Residuals}.
\newblock \href{https://arxiv.org/abs/2610.10381v2}{arXiv:2610.10381v2},
  2026{\natexlab{a}}.

\bibitem[Kim et~al.(2026{\natexlab{b}})Kim, Odyurt, and
  Yousefzadeh]{p260813141}
Kim, J., Odyurt, U., and Yousefzadeh, A.
\newblock {MergeOver: Post-Training Token Merging for Recursive Vision
  Transformers}.
\newblock \href{https://arxiv.org/abs/2608.13141v1}{arXiv:2608.13141v1},
  2026{\natexlab{b}}.

\bibitem[Knupp et~al.(2026)Knupp, Metzen, Bohn, Groh, and Kersting]{p260121582}
Knupp, J., Metzen, J.~H., Bohn, J., Groh, G., and Kersting, K.
\newblock {Depth-Recurrent Attention Mixture (Dreamer): Giving Latent Reasoning
  the Attention it Deserves}.
\newblock In
  \emph{\href{https://neurips.cc/virtual/2026/poster/150663}{Conference on
  Neural Information Processing Systems}}, 2026.
\newblock \href{https://arxiv.org/abs/2601.21582v2}{arXiv:2601.21582v2}.

\bibitem[Kolawole et~al.(2026)Kolawole, Jim, Busoye, and Smith]{p261139471}
Kolawole, S., Jim, P., Busoye, O.~M., and Smith, V.
\newblock {Intelligence per Iteration: Auditing the Inference Cost of Looped
  Models on Edge Devices}.
\newblock \href{https://arxiv.org/abs/2611.39471v2}{arXiv:2611.39471v2}, 2026.

\bibitem[Labovich(2026)]{p260415259}
Labovich, A.
\newblock {Stability and Generalization in Looped Transformers}.
\newblock In
  \emph{\href{https://neurips.cc/virtual/2026/loc/sydney/poster/154011}{Conference
  on Neural Information Processing Systems}}, 2026.
\newblock \href{https://arxiv.org/abs/2604.15259v3}{arXiv:2604.15259v3}.

\bibitem[Lan et~al.(2020)Lan, Chen, Goodman, Gimpel, Sharma, and
  Soricut]{p190911942}
Lan, Z., Chen, M., Goodman, S., Gimpel, K., Sharma, P., and Soricut, R.
\newblock {ALBERT: A Lite BERT for Self-supervised Learning of Language
  Representations}.
\newblock In
  \emph{\href{https://iclr.cc/virtual_2020/poster_H1eA7AEtvS.html}{International
  Conference on Learning Representations}}, pp.\  11574--11590, 2020.
\newblock \href{https://arxiv.org/abs/1909.11942v6}{arXiv:1909.11942v6}.

\bibitem[Le et~al.(2026)Le, Doan, Dao, Xuan, Nguyen, Long, Nguyen, Tran, Dao,
  Liu, Metaxas, Chen, Lin, and Van]{p261135712}
Le, M., Doan, T.~G., Dao, B.-N., Xuan, M.~C., Nguyen, B.~A., Long, P.~C.,
  Nguyen, H.~H., Tran, Q., Dao, Q., Liu, Y., Metaxas, D.~N., Chen, J., Lin,
  Y.~C., and Van, L.~N.
\newblock {Looped Transformers: Architecture, Training, and Inference}.
\newblock \href{https://arxiv.org/abs/2611.35712v2}{arXiv:2611.35712v2}, 2026.

\bibitem[Lee \& Park(2026)Lee and Park]{p260700774}
Lee, S.~I. and Park, J.
\newblock {Soft Mixture-of-Recursions: Going Deeper with Recursive Vision
  Transformers}.
\newblock \href{https://arxiv.org/abs/2607.00774v2}{arXiv:2607.00774v2}, 2026.

\bibitem[{Lee Seung-woo} \& Qi(2026){Lee Seung-woo} and Qi]{p261006949}
{Lee Seung-woo} and Qi, B.
\newblock {AdaLoop: Adaptive-Depth Latent Reasoning for Audio Language Models}.
\newblock \href{https://arxiv.org/abs/2610.06949v1}{arXiv:2610.06949v1}, 2026.

\bibitem[Li et~al.(2026{\natexlab{a}})Li, Li, Cao, Wang, Shen, Li, and
  Yin]{p261126275}
Li, H., Li, P., Cao, M., Wang, X., Shen, L., Li, D., and Yin, L.
\newblock {dLoop: Looped Diffusion Language Models via Recurrent Latent
  Refinement}.
\newblock \href{https://arxiv.org/abs/2611.26275v1}{arXiv:2611.26275v1},
  2026{\natexlab{a}}.

\bibitem[Li et~al.(2026{\natexlab{b}})Li, Muhtar, He, Su, Yin, and
  Liu]{p261011570}
Li, P., Muhtar, D., He, D., Su, G., Yin, L., and Liu, S.
\newblock {Scaling to Tens of Thousands of Test-Time Iterations with
  Loop-Native Attention Residuals}.
\newblock \href{https://arxiv.org/abs/2610.11570v2}{arXiv:2610.11570v2},
  2026{\natexlab{b}}.

\bibitem[Li \& Lu(2026)Li and Lu]{p261130205}
Li, R. and Lu, D.
\newblock {PackLoop: Row-Packed Self-Speculative Decoding for Looped Language
  Models under Concurrency}.
\newblock \href{https://arxiv.org/abs/2611.30205v1}{arXiv:2611.30205v1}, 2026.

\bibitem[Lin et~al.(2014)Lin, Dou, Kuriki, and Huang]{lin2014}
Lin, G.~D., Dou, X., Kuriki, S., and Huang, J.-S.
\newblock {Recent developments on the construction of bivariate distributions
  with fixed marginals}.
\newblock
  \emph{\href{https://link.springer.com/article/10.1186/2195-5832-1-14}{Journal
  of Statistical Distributions and Applications}}, 1:\penalty0 14, 2014.

\bibitem[Liu et~al.(2026)Liu, Zhang, He, Ma, Rao, and Jin]{p261209152}
Liu, C., Zhang, Y., He, Y., Ma, Y., Rao, A., and Jin, Y.
\newblock {LoopHR: Efficient High-Resolution Image Generation via Detail-Aware
  Loop Allocation}.
\newblock \href{https://arxiv.org/abs/2612.09152v1}{arXiv:2612.09152v1}, 2026.

\bibitem[Lu et~al.(2026{\natexlab{a}})Lu, Li, Ni, Tang, Kong, Yang, Guo, and
  Gao]{p261105150}
Lu, D., Li, R., Ni, Z., Tang, Y., Kong, X., Yang, J., Guo, J., and Gao, L.
\newblock {What Sets the Serving Speed of Looped Language Models? Measurements
  and Optimizations Graded by Exactness}.
\newblock \href{https://arxiv.org/abs/2611.05150v1}{arXiv:2611.05150v1},
  2026{\natexlab{a}}.

\bibitem[Lu et~al.(2026{\natexlab{b}})Lu, Ni, and Li]{p261034427}
Lu, D., Ni, Z., and Li, R.
\newblock {ScaleRLT: Exact Log-Probabilities and Fast Deferred Rollouts for
  Reinforcement Learning on Looped Transformers}.
\newblock \href{https://arxiv.org/abs/2610.34427v1}{arXiv:2610.34427v1},
  2026{\natexlab{b}}.

\bibitem[Lu et~al.(2025)Lu, Yang, Lee, Li, and Liu]{p250702199}
Lu, W., Yang, Y., Lee, K., Li, Y., and Liu, E.
\newblock {Latent Chain-of-Thought? Decoding the Depth-Recurrent Transformer}.
\newblock \href{https://arxiv.org/abs/2507.02199v2}{arXiv:2507.02199v2}, 2025.

\bibitem[Lu et~al.(2026{\natexlab{c}})Lu, Huang, Wang, Wen, Chen, Yu, Meng,
  Deng, Zhao, Lin, Kan, Chen, Liang, and Liu]{lu2026}
Lu, X., Huang, Z., Wang, Y., Wen, C., Chen, H., Yu, Y., Meng, J., Deng, B.,
  Zhao, R., Lin, H., Kan, Y., Chen, W., Liang, L., and Liu, Q.
\newblock {Looped Transformers: Architectures, Reusable Computation, and
  Evidence}.
\newblock
  \href{https://www.preprints.org/manuscript/202611.3082/v1}{Preprints.org,
  202611.3082v1}, 2026{\natexlab{c}}.

\bibitem[Luo \& Yu(2026)Luo and Yu]{p260921383}
Luo, X. and Yu, F.
\newblock {Prediction Dynamics in Depth-Recurrent Language Models}.
\newblock \href{https://arxiv.org/abs/2609.21383v1}{arXiv:2609.21383v1}, 2026.

\bibitem[Mazurek et~al.(2026)Mazurek, Presta, and Byra]{p261034563}
Mazurek, S., Presta, A., and Byra, M.
\newblock {Recursive CLIP: Vision-Language Distillation with Looped Transformer
  Blocks}.
\newblock \href{https://arxiv.org/abs/2610.34563v1}{arXiv:2610.34563v1}, 2026.

\bibitem[McLeish et~al.(2026)McLeish, Li, Kirchenbauer, Kalra, Bartoldson,
  Kailkhura, Schwarzschild, Geiping, Goldstein, and Goldblum]{p251107384}
McLeish, S., Li, A., Kirchenbauer, J., Kalra, D.~S., Bartoldson, B.~R.,
  Kailkhura, B., Schwarzschild, A., Geiping, J., Goldstein, T., and Goldblum,
  M.
\newblock {Teaching Pretrained Language Models to Think Deeper with Retrofitted
  Recurrence}.
\newblock In
  \emph{\href{https://proceedings.colm.cc/paper_files/paper/2026/hash/50ee6db59fca8643dc625829d4a0eab9-Abstract-Conference.html}{Conference
  on Language Models}}, 2026.
\newblock \href{https://arxiv.org/abs/2511.07384v1}{arXiv:2511.07384v1}.

\bibitem[Merin(2026)]{p261028871}
Merin, A.~S.
\newblock {How Much Gradient Does Truncated Backprop Lose in Looped
  Transformers?}
\newblock \href{https://arxiv.org/abs/2610.28871v1}{arXiv:2610.28871v1}, 2026.

\bibitem[Merrill \& Sabharwal(2025)Merrill and Sabharwal]{p250303961}
Merrill, W. and Sabharwal, A.
\newblock {A Little Depth Goes a Long Way: The Expressive Power of Log-Depth
  Transformers}.
\newblock In
  \emph{\href{https://proceedings.neurips.cc/paper_files/paper/2025/hash/88dd7aa6979e352fda7c4952ca8eac59-Abstract-Conference.html}{Advances
  in Neural Information Processing Systems}}, volume~38, pp.\  95315--95339,
  2025.
\newblock \href{https://arxiv.org/abs/2503.03961v3}{arXiv:2503.03961v3}.

\bibitem[Mishra et~al.(2026)Mishra, {Padr{\'e}s Masdemont}, {Conchello
  Vendrell}, {Ros Giralt}, Behboodi, and Massoli]{p261009013}
Mishra, A., {Padr{\'e}s Masdemont}, A., {Conchello Vendrell}, V., {Ros Giralt},
  J., Behboodi, A., and Massoli, F.~V.
\newblock {Enabling Dynamic Computation in Looped LMs}.
\newblock \href{https://arxiv.org/abs/2610.09013v1}{arXiv:2610.09013v1}, 2026.

\bibitem[Mu et~al.(2026)Mu, Guan, and Lin]{p261209641}
Mu, Y., Guan, W., and Lin, F.
\newblock {Now, Not Next: Current-Correctness Supervision for Adaptive
  Computation}.
\newblock \href{https://arxiv.org/abs/2612.09641v1}{arXiv:2612.09641v1}, 2026.

\bibitem[Mu \& Wang(2026)Mu and Wang]{p261034639}
Mu, Z. and Wang, Z.
\newblock {Cross-Loop Query Handoff: How Later Loops Redirect Two-Hop Retrieval
  in the Ouro Looped Language Models}.
\newblock \href{https://arxiv.org/abs/2610.34639v1}{arXiv:2610.34639v1}, 2026.

\bibitem[Olszowiec et~al.(2026)Olszowiec, Tomaszewska, {\.Z}elaszczyk, Byra,
  and Chung]{p261018127}
Olszowiec, P., Tomaszewska, P., {\.Z}elaszczyk, M., Byra, M., and Chung, N.~C.
\newblock {Monitoring latent reasoning in looped language models}.
\newblock \href{https://arxiv.org/abs/2610.18127v1}{arXiv:2610.18127v1}, 2026.

\bibitem[O'Neill \& Reid(2026)O'Neill and Reid]{p260715456}
O'Neill, J. and Reid, F.
\newblock {Looped Latent Attention: Cross-Loop KV Compression for Looped
  Transformers}.
\newblock \href{https://arxiv.org/abs/2607.15456v2}{arXiv:2607.15456v2}, 2026.

\bibitem[Ong et~al.(2025)Ong, Almahairi, Wu, Chiang, Wu, Gonzalez, Kadous, and
  Stoica]{p240618665}
Ong, I., Almahairi, A., Wu, V., Chiang, W.-L., Wu, T., Gonzalez, J.~E., Kadous,
  M.~W., and Stoica, I.
\newblock {RouteLLM: Learning to Route LLMs with Preference Data}.
\newblock In
  \emph{\href{https://proceedings.iclr.cc/paper_files/paper/2025/file/5503a7c69d48a2f86fc00b3dc09de686-Paper-Conference.pdf}{International
  Conference on Learning Representations}}, pp.\  34433--34448, 2025.

\bibitem[Pagadala(2026)]{p261102333}
Pagadala, M.~R.
\newblock {When Does Adaptive Halting Win? Selection Rules Matter in Looped
  Language Models}.
\newblock \href{https://arxiv.org/abs/2611.02333v1}{arXiv:2611.02333v1}, 2026.

\bibitem[Pan et~al.(2026)Pan, {Rota Bul{\`o}}, Keetha, Zauss, Zhang,
  Lopez-Antequera, Hedman, Kontschieder, and Sch{\"o}nberger]{p261210865}
Pan, L., {Rota Bul{\`o}}, S., Keetha, N., Zauss, D., Zhang, Y.,
  Lopez-Antequera, M., Hedman, P., Kontschieder, P., and Sch{\"o}nberger, J.
\newblock {Structure-from-Motion by Looping a Feedforward Transformer}.
\newblock \href{https://arxiv.org/abs/2612.10865v1}{arXiv:2612.10865v1}, 2026.

\bibitem[Pfau et~al.(2024)Pfau, Merrill, and Bowman]{p240415758}
Pfau, J., Merrill, W., and Bowman, S.~R.
\newblock {Let's Think Dot by Dot: Hidden computation in transformer language
  models}.
\newblock In
  \emph{\href{https://proceedings.colm.cc/paper_files/paper/2024/hash/a20c4234e65654396bc1066032dbeabb-Abstract-Conference.html}{Conference
  on Language Models}}, 2024.
\newblock \href{https://arxiv.org/abs/2404.15758v1}{arXiv:2404.15758v1}.

\bibitem[Piterbarg et~al.(2026)Piterbarg, McLeish, Pai, and
  Keigwin]{p261014252}
Piterbarg, A., McLeish, S., Pai, D., and Keigwin, B.
\newblock {Adaptive-Depth Is a Finishing Stage}.
\newblock \href{https://arxiv.org/abs/2610.14252v1}{arXiv:2610.14252v1}, 2026.

\bibitem[Popescu et~al.(2026{\natexlab{a}})Popescu, {S{\'a}ez de Oc{\'a}riz
  Borde}, and Li{\`o}]{p260720519}
Popescu, A.~C., {S{\'a}ez de Oc{\'a}riz Borde}, H., and Li{\`o}, P.
\newblock {Adaptive Depth in Looped Transformers: Diagnosing Learned Halting
  Gates and Trajectory Readouts}.
\newblock \href{https://arxiv.org/abs/2607.20519v2}{arXiv:2607.20519v2},
  2026{\natexlab{a}}.

\bibitem[Popescu et~al.(2026{\natexlab{b}})Popescu, {S{\'a}ez de Oc{\'a}riz
  Borde}, and Li{\`o}]{p260818171}
Popescu, A.~C., {S{\'a}ez de Oc{\'a}riz Borde}, H., and Li{\`o}, P.
\newblock {Looped Language Models Improve Compositional Tool Calling}.
\newblock \href{https://arxiv.org/abs/2608.18171v2}{arXiv:2608.18171v2},
  2026{\natexlab{b}}.

\bibitem[Prairie et~al.(2026)Prairie, Novack, Berg-Kirkpatrick, and
  Fu]{p260412946}
Prairie, H., Novack, Z., Berg-Kirkpatrick, T., and Fu, D.~Y.
\newblock {Parcae: Scaling Laws For Stable Looped Language Models}.
\newblock In
  \emph{\href{https://proceedings.colm.cc/paper_files/paper/2026/hash/881259965dacb9f42967aae84a157283-Abstract-Conference.html}{Conference
  on Language Models}}, 2026.
\newblock \href{https://arxiv.org/abs/2604.12946v1}{arXiv:2604.12946v1}.

\bibitem[Qian et~al.(2026)Qian, Gong, Xu, Li, Wang, Liu, Qian, Pei, Xu, Luo,
  Wang, Yang, Liu, Ma, Yan, and Han]{p260938426}
Qian, Z., Gong, Z., Xu, Z., Li, H., Wang, Z., Liu, H., Qian, L., Pei, X., Xu,
  P., Luo, F., Wang, M., Yang, X., Liu, S., Ma, Y., Yan, J., and Han, J.
\newblock {LoopVL: Recurrent Visual Intelligence}.
\newblock \href{https://arxiv.org/abs/2609.38426v2}{arXiv:2609.38426v2}, 2026.

\bibitem[Qiu et~al.(2026)Qiu, Acikalin, Lovelace, Belardi, Mulchandani, Gomes,
  and Weinberger]{p260918176}
Qiu, E.~S., Acikalin, U.~U., Lovelace, J., Belardi, C., Mulchandani, A.~B.,
  Gomes, C.~P., and Weinberger, K.~Q.
\newblock {MoRE: Mixture of Reused Experts}.
\newblock In
  \emph{\href{https://proceedings.colm.cc/paper_files/paper/2026/hash/52a599ccd90f6830ef316c65a60de0a7-Abstract-Conference.html}{Conference
  on Language Models}}, 2026.
\newblock \href{https://arxiv.org/abs/2609.18176v2}{arXiv:2609.18176v2}.

\bibitem[Rolland et~al.(2026)Rolland, Carvalho, and Abad]{p260609357}
Rolland, T., Carvalho, C., and Abad, A.
\newblock {Rethinking Depth: A study of the Recursive-Transformer for Speech
  Recognition}.
\newblock \href{https://arxiv.org/abs/2606.09357v1}{arXiv:2606.09357v1}, 2026.

\bibitem[Saunshi et~al.(2025)Saunshi, Dikkala, Li, Kumar, and
  Reddi]{p250217416}
Saunshi, N., Dikkala, N., Li, Z., Kumar, S., and Reddi, S.~J.
\newblock {Reasoning with Latent Thoughts: On the Power of Looped
  Transformers}.
\newblock In
  \emph{\href{https://proceedings.iclr.cc/paper_files/paper/2025/hash/2676109d49d1eb26d6bc584a8f556305-Abstract-Conference.html}{International
  Conference on Learning Representations}}, pp.\  14855--14881, 2025.

\bibitem[Schuster et~al.(2022)Schuster, Fisch, Gupta, Dehghani, Bahri, Tran,
  Tay, and Metzler]{schuster2022}
Schuster, T., Fisch, A., Gupta, J., Dehghani, M., Bahri, D., Tran, V.~Q., Tay,
  Y., and Metzler, D.
\newblock {Confident Adaptive Language Modeling}.
\newblock In
  \emph{\href{https://proceedings.neurips.cc/paper_files/paper/2022/hash/6fac9e316a4ae75ea244ddcef1982c71-Abstract-Conference.html}{Advances
  in Neural Information Processing Systems}}, volume~35, pp.\  17456--17472,
  2022.

\bibitem[Schwarzschild et~al.(2021)Schwarzschild, Borgnia, Gupta, Huang,
  Vishkin, Goldblum, and Goldstein]{p210604537}
Schwarzschild, A., Borgnia, E., Gupta, A., Huang, F., Vishkin, U., Goldblum,
  M., and Goldstein, T.
\newblock {Can You Learn an Algorithm? Generalizing from Easy to Hard Problems
  with Recurrent Networks}.
\newblock In
  \emph{\href{https://proceedings.neurips.cc/paper_files/paper/2021/hash/3501672ebc68a5524629080e3ef60aef-Abstract.html}{Advances
  in Neural Information Processing Systems}}, volume~34, pp.\  6695--6706,
  2021.
\newblock \href{https://arxiv.org/abs/2106.04537v2}{arXiv:2106.04537v2}.

\bibitem[Schwethelm et~al.(2026{\natexlab{a}})Schwethelm, R{\"u}ckert, and
  Kaissis]{p260421106}
Schwethelm, K., R{\"u}ckert, D., and Kaissis, G.
\newblock {How Much Is One Recurrence Worth? Iso-Depth Scaling Laws for Looped
  Language Models}.
\newblock In
  \emph{\href{https://neurips.cc/virtual/2026/loc/sydney/poster/150418}{Conference
  on Neural Information Processing Systems}}, 2026{\natexlab{a}}.
\newblock \href{https://arxiv.org/abs/2604.21106v4}{arXiv:2604.21106v4}.

\bibitem[Schwethelm et~al.(2026{\natexlab{b}})Schwethelm, R{\"u}ckert, and
  Kaissis]{p260809444}
Schwethelm, K., R{\"u}ckert, D., and Kaissis, G.
\newblock {Depth-adaptive Inference of Looped Language Models via Continuous
  Depth Batching}.
\newblock \href{https://arxiv.org/abs/2608.09444v2}{arXiv:2608.09444v2},
  2026{\natexlab{b}}.

\bibitem[Sesodia et~al.(2026)Sesodia, Sock, Torr, and {Schroeder de
  Witt}]{p261024135}
Sesodia, M., Sock, J., Torr, P., and {Schroeder de Witt}, C.
\newblock {Inside the Loop: A Mechanistic Study of Looped Transformers on
  Permutation Traversal}.
\newblock In
  \emph{\href{https://neurips.cc/virtual/2026/loc/sydney/poster/150577}{Conference
  on Neural Information Processing Systems}}, 2026.
\newblock \href{https://arxiv.org/abs/2610.24135v2}{arXiv:2610.24135v2}.

\bibitem[Sharma \& Vu(2026)Sharma and Vu]{p260624898}
Sharma, R. and Vu, T.
\newblock {Dense Supervision Is Not Enough: The Readout Blind Spot in Looped
  Language Models}.
\newblock \href{https://arxiv.org/abs/2606.24898v1}{arXiv:2606.24898v1}, 2026.

\bibitem[Shen et~al.(2022)Shen, Liu, and Xing]{p211105297}
Shen, Z., Liu, Z., and Xing, E.
\newblock {Sliced Recursive Transformer}.
\newblock In
  \emph{\href{https://link.springer.com/chapter/10.1007/978-3-031-20053-3_42}{Computer
  Vision -- ECCV 2022}}, volume 13684 of \emph{Lecture Notes in Computer
  Science}, pp.\  727--744, 2022.
\newblock \href{https://arxiv.org/abs/2111.05297v3}{arXiv:2111.05297v3}.

\bibitem[Shu et~al.(2026)Shu, Qiu, Zhu, Chen, Liu, and Yang]{p260202156}
Shu, W.-J., Qiu, X., Zhu, R.-J., Chen, H.~H., Liu, Y., and Yang, H.
\newblock {LoopViT: Scaling Visual ARC with Looped Transformers}.
\newblock In
  \emph{\href{https://aclanthology.org/2026.findings-emnlp.1005/}{Findings of
  the Association for Computational Linguistics: EMNLP 2026}}, pp.\
  21271--21280, 2026.

\bibitem[Sturm et~al.(2026)Sturm, Azizi, Luckow, and Groh]{p261207682}
Sturm, J., Azizi, A., Luckow, A., and Groh, G.
\newblock {Loop2Vec: Depth-Recurrent LLMs as Reasoning Retrievers}.
\newblock \href{https://arxiv.org/abs/2612.07682v1}{arXiv:2612.07682v1}, 2026.

\bibitem[Sutskever et~al.(2014)Sutskever, Vinyals, and Le]{p14093215}
Sutskever, I., Vinyals, O., and Le, Q.~V.
\newblock {Sequence to Sequence Learning with Neural Networks}.
\newblock In
  \emph{\href{https://proceedings.neurips.cc/paper_files/paper/2014/hash/5a18e133cbf9f257297f410bb7eca942-Abstract.html}{Advances
  in Neural Information Processing Systems}}, volume~27, pp.\  3104--3112,
  2014.
\newblock \href{https://arxiv.org/abs/1409.3215v3}{arXiv:1409.3215v3}.

\bibitem[Takase \& Kiyono(2023)Takase and Kiyono]{takase2023}
Takase, S. and Kiyono, S.
\newblock {Lessons on Parameter Sharing across Layers in Transformers}.
\newblock In
  \emph{\href{https://aclanthology.org/2023.sustainlp-1.5/}{Proceedings of the
  Fourth Workshop on Simple and Efficient Natural Language Processing
  (SustaiNLP)}}, pp.\  78--90, 2023.

\bibitem[Tan et~al.(2023)Tan, Shen, Chen, Courville, and Gan]{sut2023}
Tan, S., Shen, Y., Chen, Z., Courville, A., and Gan, C.
\newblock {Sparse Universal Transformer}.
\newblock In
  \emph{\href{https://aclanthology.org/2023.emnlp-main.12/}{Proceedings of the
  2023 Conference on Empirical Methods in Natural Language Processing}}, pp.\
  169--179, 2023.

\bibitem[Tang et~al.(2026)Tang, Jiang, Chang, Zhang, Chen, Li, Fan, Li, Liu,
  and Qin]{p260319714}
Tang, G., Jiang, S., Chang, H., Zhang, Z., Chen, N., Li, Y., Fan, H., Li, J.,
  Liu, M., and Qin, B.
\newblock {LoopRPT: Reinforcement Pre-Training for Looped Language Models}.
\newblock In
  \emph{\href{https://neurips.cc/virtual/2026/poster/150580}{Conference on
  Neural Information Processing Systems}}, 2026.
\newblock \href{https://arxiv.org/abs/2603.19714v2}{arXiv:2603.19714v2}.

\bibitem[Trivedi et~al.(2022)Trivedi, Balasubramanian, Khot, and
  Sabharwal]{trivedi2022}
Trivedi, H., Balasubramanian, N., Khot, T., and Sabharwal, A.
\newblock {♫ MuSiQue: Multihop Questions via Single-hop Question
  Composition}.
\newblock \emph{\href{https://aclanthology.org/2022.tacl-1.31/}{Transactions of
  the Association for Computational Linguistics}}, 10:\penalty0 539--554, 2022.

\bibitem[Tur et~al.(2026)Tur, Naghiyev, Fang, Tsai, Duan, Fox, and
  Krishna]{p260207845}
Tur, Y., Naghiyev, J., Fang, H., Tsai, W.-C., Duan, J., Fox, D., and Krishna,
  R.
\newblock {Recurrent-Depth VLA: Implicit Test-Time Compute Scaling of
  Vision-Language-Action Models via Latent Iterative Reasoning}.
\newblock \href{https://arxiv.org/abs/2602.07845v1}{arXiv:2602.07845v1}, 2026.

\bibitem[Vaswani et~al.(2017)Vaswani, Shazeer, Parmar, Uszkoreit, Jones, Gomez,
  Kaiser, and Polosukhin]{p170603762}
Vaswani, A., Shazeer, N., Parmar, N., Uszkoreit, J., Jones, L., Gomez, A.~N.,
  Kaiser, {\L}., and Polosukhin, I.
\newblock {Attention Is All You Need}.
\newblock In
  \emph{\href{https://proceedings.neurips.cc/paper/2017/hash/3f5ee243547dee91fbd053c1c4a845aa-Abstract.html}{Advances
  in Neural Information Processing Systems}}, volume~30, pp.\  5999--6009,
  2017.
\newblock \href{https://arxiv.org/abs/1706.03762v7}{arXiv:1706.03762v7}.

\bibitem[Wang \& An(2026)Wang and An]{p261131977}
Wang, C. and An, S.
\newblock {Distill to Loop: Turning Pretrained Diffusion Transformers into
  Looped Models with Adjustable Depth}.
\newblock \href{https://arxiv.org/abs/2611.31977v1}{arXiv:2611.31977v1}, 2026.

\bibitem[Wang et~al.(2025)Wang, Li, Sun, Chen, Liu, Wu, Lu, Song, and {Abbasi
  Yadkori}]{p250621734}
Wang, G., Li, J., Sun, Y., Chen, X., Liu, C., Wu, Y., Lu, M., Song, S., and
  {Abbasi Yadkori}, Y.
\newblock {Hierarchical Reasoning Model}.
\newblock \href{https://arxiv.org/abs/2506.21734v4}{arXiv:2506.21734v4}, 2025.

\bibitem[Wang et~al.(2026{\natexlab{a}})Wang, Balappanawar, and
  Zhang]{p261002741}
Wang, H., Balappanawar, I.~B., and Zhang, H.
\newblock {On the Chain-of-Thought Monitorability of Looped Language Models}.
\newblock \href{https://arxiv.org/abs/2610.02741v1}{arXiv:2610.02741v1},
  2026{\natexlab{a}}.

\bibitem[Wang(2026)]{p261209976}
Wang, R.
\newblock {Depth as a Unified Knob: Hidden-State Rotation Co-Governs Reasoning
  and Safety in Loop LMs}.
\newblock \href{https://arxiv.org/abs/2612.09976v1}{arXiv:2612.09976v1}, 2026.

\bibitem[Wang et~al.(2026{\natexlab{b}})Wang, Li, Zhu, Zhang, Huang, Yan, and
  Li]{p260618524}
Wang, S., Li, B., Zhu, T., Zhang, G., Huang, W., Yan, S., and Li, J.
\newblock {Loop-$\mu$P: Residual Scaling and Hyperparameter Transfer in Looped
  Transformers}.
\newblock \href{https://arxiv.org/abs/2606.18524v3}{arXiv:2606.18524v3},
  2026{\natexlab{b}}.

\bibitem[Wang et~al.(2026{\natexlab{c}})Wang, Zhang, Luo, Wu, Liu, Liu, Huang,
  Yan, and Li]{p260901343}
Wang, S., Zhang, G., Luo, K., Wu, Y., Liu, S., Liu, J., Huang, W., Yan, S., and
  Li, J.
\newblock {SMELT: Scaling Laws for Compute-Matched MoE Looped Transformers}.
\newblock \href{https://arxiv.org/abs/2609.01343v3}{arXiv:2609.01343v3},
  2026{\natexlab{c}}.

\bibitem[Wang et~al.(2026{\natexlab{d}})Wang, Qi, Han, Li, and
  Wang]{p261010625}
Wang, Y., Qi, X., Han, D., Li, D., and Wang, W.
\newblock {Safe at One Loop, Risky at Another: Aligning Safety Across Recurrent
  Depths in Looped Language Models}.
\newblock \href{https://arxiv.org/abs/2610.10625v2}{arXiv:2610.10625v2},
  2026{\natexlab{d}}.

\bibitem[Wang et~al.(2026{\natexlab{e}})Wang, Qian, Li, Yao, and
  Wang]{p261010623}
Wang, Y., Qian, R., Li, Y., Yao, H., and Wang, W.
\newblock {Recurrent Self-Improvement: Dynamic Cross-Loop On-Policy
  Distillation for Looped Language Models}.
\newblock \href{https://arxiv.org/abs/2610.10623v2}{arXiv:2610.10623v2},
  2026{\natexlab{e}}.

\bibitem[Wang et~al.(2026{\natexlab{f}})Wang, Wu, Zhao, Li, and
  Luo]{p261128575}
Wang, Z., Wu, M., Zhao, J., Li, A.-S., and Luo, J.
\newblock {LoopSight: Looped Vision Transformers with Gated Prediction Memory}.
\newblock \href{https://arxiv.org/abs/2611.28575v1}{arXiv:2611.28575v1},
  2026{\natexlab{f}}.

\bibitem[Wang et~al.(2026{\natexlab{g}})Wang, Xiong, Zhang, Zhu, Jiang, Xiao,
  Zeng, Chen, Liu, Hu, Chen, Wang, Liu, Lian, LV, Zhao, Gao, Huang, Shen, and
  You]{p261017877}
Wang, Z., Xiong, A., Zhang, J., Zhu, X., Jiang, Y., Xiao, Y., Zeng, Z., Chen,
  Z., Liu, X., Hu, H., Chen, P., Wang, K., Liu, Z., Lian, S., LV, Y., Zhao, F.,
  Gao, H., Huang, Z., Shen, B., and You, Y.
\newblock {LoopREG: Representation Supervision Enables Test-Time Recurrent
  Depth in Diffusion Transformers}.
\newblock \href{https://arxiv.org/abs/2610.17877v1}{arXiv:2610.17877v1},
  2026{\natexlab{g}}.

\bibitem[Wei et~al.(2022)Wei, Wang, Schuurmans, Bosma, Ichter, Xia, Chi, Le,
  and Zhou]{p220111903}
Wei, J., Wang, X., Schuurmans, D., Bosma, M., Ichter, B., Xia, F., Chi, E.~H.,
  Le, Q.~V., and Zhou, D.
\newblock {Chain-of-Thought Prompting Elicits Reasoning in Large Language
  Models}.
\newblock In
  \emph{\href{https://proceedings.neurips.cc/paper/2022/hash/9d5609613524ecf4f15af0f7b31abca4-Abstract-Conference.html}{Advances
  in Neural Information Processing Systems}}, volume~35, pp.\  24824--24837,
  2022.
\newblock \href{https://arxiv.org/abs/2201.11903v6}{arXiv:2201.11903v6}.

\bibitem[Weng et~al.(2026)Weng, Li, Zhao, Luo, Diao, Chen, Tan, Zhou, and
  Zhao]{p261206316}
Weng, H., Li, B., Zhao, T., Luo, D., Diao, Z., Chen, X., Tan, F., Zhou, H., and
  Zhao, H.
\newblock {LoopDrive: Compact End-to-End Autonomous Driving with Selectively
  Looped Transformers}.
\newblock \href{https://arxiv.org/abs/2612.06316v1}{arXiv:2612.06316v1}, 2026.

\bibitem[Williams et~al.(2026)Williams, Russakovsky, and Tureci]{p260210520}
Williams, J., Russakovsky, O., and Tureci, E.
\newblock {Prioritize the Process, Not Just the Outcome: Rewarding Latent
  Thought Trajectories Improves Reasoning in Looped Language Models}.
\newblock In
  \emph{\href{https://proceedings.mlr.press/v306/williams26b.html}{Proceedings
  of the 43rd International Conference on Machine Learning}}, volume 306 of
  \emph{Proceedings of Machine Learning Research}, pp.\  135054--135093, 2026.

\bibitem[Wu et~al.(2025)Wu, Chen, Luo, Yan, Yu, Xia, Zhang, Zhan, Zhong, Zhou,
  Qiao, and Bin]{p251024824}
Wu, B., Chen, M., Luo, X., Yan, S., Yu, Q., Xia, F., Zhang, T., Zhan, H.,
  Zhong, Z., Zhou, X., Qiao, S., and Bin, X.
\newblock {Parallel Loop Transformer for Efficient Test-Time Computation
  Scaling}.
\newblock \href{https://arxiv.org/abs/2510.24824v1}{arXiv:2510.24824v1}, 2025.

\bibitem[Wu et~al.(2026)Wu, Heo, and Tan]{p261032246}
Wu, T.-H., Heo, M., and Tan, K.
\newblock {Do Halting Heads Really Save Compute in Looped Language Models?}
\newblock \href{https://arxiv.org/abs/2610.32246v1}{arXiv:2610.32246v1}, 2026.

\bibitem[Xie et~al.(2026)Xie, Niu, He, Qiu, Zheng, Wu, Chong, and
  He]{p261212433}
Xie, Q., Niu, F., He, J., Qiu, H., Zheng, Q., Wu, X., Chong, B., and He, T.
\newblock {Expressivity Gains and Frozen-KV Bottlenecks in Looped
  Transformers}.
\newblock \href{https://arxiv.org/abs/2612.12433v1}{arXiv:2612.12433v1}, 2026.

\bibitem[Xiong et~al.(2026)Xiong, Chen, Shao, Su, Jin, Luo, Yang, and
  Liu]{p261026030}
Xiong, X., Chen, S., Shao, Z., Su, Y., Jin, W., Luo, P., Yang, Z., and Liu, X.
\newblock {Truncate or Not? A Scaling Study of Looped Transformers with
  Truncated Backpropagation}.
\newblock \href{https://arxiv.org/abs/2610.26030v2}{arXiv:2610.26030v2}, 2026.

\bibitem[Xu \& Sato(2025)Xu and Sato]{p241001405}
Xu, K. and Sato, I.
\newblock {On Expressive Power of Looped Transformers: Theoretical Analysis and
  Enhancement via Timestep Encoding}.
\newblock In
  \emph{\href{https://proceedings.mlr.press/v267/xu25x.html}{Proceedings of the
  42nd International Conference on Machine Learning}}, volume 267 of
  \emph{Proceedings of Machine Learning Research}, pp.\  69613--69646, 2025.
\newblock \href{https://arxiv.org/abs/2410.01405v7}{arXiv:2410.01405v7}.

\bibitem[Xu \& Sato(2026)Xu and Sato]{p250519245}
Xu, K. and Sato, I.
\newblock {A Formal Comparison Between Chain of Thought and Latent Thought}.
\newblock In
  \emph{\href{https://proceedings.mlr.press/v306/xu26ar.html}{Proceedings of
  the 43rd International Conference on Machine Learning}}, volume 306 of
  \emph{Proceedings of Machine Learning Research}, pp.\  141657--141685, 2026.

\bibitem[Xu et~al.(2026)Xu, Gao, Wang, Li, Chen, Guo, Yang, and
  Zhang]{p260209080}
Xu, R., Gao, Y., Wang, L., Li, J., Chen, W., Guo, Q., Yang, M., and Zhang, S.
\newblock {Looping Back to Move Forward: Recursive Transformers for Efficient
  and Flexible Large Multimodal Models}.
\newblock \href{https://arxiv.org/abs/2602.09080v1}{arXiv:2602.09080v1}, 2026.

\bibitem[Yang et~al.(2026{\natexlab{a}})Yang, Guo, Zhang, Zheng, Du, Li, Wu,
  Song, Xing, Cai, Huang, Hao, Tao, Liu, Zhao, Tang, Lv, Zhou, and
  Dai]{p260618023}
Yang, J., Guo, S., Zhang, W., Zheng, T., Du, Y., Li, H.-S., Wu, J., Song, Y.,
  Xing, Y., Cai, Q., Huang, Z., Hao, C., Tao, R., Liu, X., Zhao, W.~X., Tang,
  M., Lv, W., Zhou, M., and Dai, B.
\newblock {LoopCoder-v2: Only Loop Once for Efficient Test-Time Computation
  Scaling}.
\newblock \href{https://arxiv.org/abs/2606.18023v1}{arXiv:2606.18023v1},
  2026{\natexlab{a}}.

\bibitem[Yang et~al.(2026{\natexlab{b}})Yang, Wang, Liu, Zhuang, Xu, Deng,
  Zhou, and Li]{p261136219}
Yang, J., Wang, Y., Liu, P., Zhuang, X., Xu, W., Deng, J., Zhou, W., and Li, H.
\newblock {Looped-WAM: Efficient Robotic Manipulation via Looped World Action
  Modeling}.
\newblock \href{https://arxiv.org/abs/2611.36219v1}{arXiv:2611.36219v1},
  2026{\natexlab{b}}.

\bibitem[Yang et~al.(2026{\natexlab{c}})Yang, Zhang, Guo, Li, Jing, Ye, Liu,
  Song, Wu, Liu, Zheng, L, Lin, Hao, Tao, Xing, Wang, Tang, Liu, Li, Liu, Lv,
  and Dai]{ploopcoder2026}
Yang, J., Zhang, W., Guo, S., Li, Y., Jing, L., Ye, Z., Liu, S., Song, Y., Wu,
  J., Liu, C., Zheng, T., L, L., Lin, X., Hao, C., Tao, R., Xing, Y., Wang, J.,
  Tang, M., Liu, A., Li, Z., Liu, X., Lv, W., and Dai, B.
\newblock {LoopCoder: Scaling Code Intelligence via Looped Language Models}.
\newblock In
  \emph{\href{https://aclanthology.org/2026.findings-acl.796.pdf}{Findings of
  the Association for Computational Linguistics: ACL 2026}}, pp.\
  16209--16223, 2026{\natexlab{c}}.

\bibitem[Yang et~al.(2024)Yang, Lee, Nowak, and Papailiopoulos]{p231112424}
Yang, L., Lee, K., Nowak, R., and Papailiopoulos, D.
\newblock {Looped Transformers are Better at Learning Learning Algorithms}.
\newblock In
  \emph{\href{https://proceedings.iclr.cc/paper_files/paper/2024/hash/b8402301e7f06bdc97a31bfaa653dc32-Abstract-Conference.html}{International
  Conference on Learning Representations}}, pp.\  42195--42214, 2024.
\newblock \href{https://arxiv.org/abs/2311.12424v3}{arXiv:2311.12424v3}.

\bibitem[Yang \& Liu(2026)Yang and Liu]{p260929812}
Yang, W. and Liu, S.
\newblock {FlashLoop: Fast and Memory-Efficient Looped Transformers via Lazy
  Updates}.
\newblock \href{https://arxiv.org/abs/2609.29812v2}{arXiv:2609.29812v2}, 2026.

\bibitem[Yang et~al.(2026{\natexlab{d}})Yang, Han, Zhang, Wei, Shao, Guo, and
  Li]{p260526733}
Yang, X.-W., Han, Z., Zhang, X.-H., Wei, W.-D., Shao, J.-J., Guo, L.-Z., and
  Li, Y.-F.
\newblock {Stabilizing Recurrent Dynamics for Test-Time Scalable Latent
  Reasoning in Looped Language Models}.
\newblock In
  \emph{\href{https://proceedings.mlr.press/v306/yang26t.html}{Proceedings of
  the 43rd International Conference on Machine Learning}}, volume 306 of
  \emph{Proceedings of Machine Learning Research}, pp.\  144670--144682,
  2026{\natexlab{d}}.
\newblock \href{https://arxiv.org/abs/2605.26733v1}{arXiv:2605.26733v1}.

\bibitem[Ye et~al.(2026{\natexlab{a}})Ye, Xu, Zhang, Mei, and
  Patel]{p261125210}
Ye, D., Xu, J., Zhang, W., Mei, Y., and Patel, V.~M.
\newblock {Recurrent Vision Language Models Solve the Shell Game}.
\newblock \href{https://arxiv.org/abs/2611.25210v1}{arXiv:2611.25210v1},
  2026{\natexlab{a}}.

\bibitem[Ye et~al.(2026{\natexlab{b}})Ye, Hu, Fang, Wang, and Yan]{p261030824}
Ye, W., Hu, A., Fang, H., Wang, T., and Yan, J.
\newblock {Loop to Look Better: Learning Adaptive Depth for Question-Guided
  Perception in Vision-Language Models}.
\newblock \href{https://arxiv.org/abs/2610.30824v1}{arXiv:2610.30824v1},
  2026{\natexlab{b}}.

\bibitem[You et~al.(2026)You, Fu, Feng, Lv, Ning, Ding, and Wang]{p260935748}
You, Y., Fu, T., Feng, A., Lv, X., Ning, X., Ding, N., and Wang, Y.
\newblock {Improving Test-Time Scaling with Adaptive Looped Transformers}.
\newblock \href{https://arxiv.org/abs/2609.35748v1}{arXiv:2609.35748v1}, 2026.

\bibitem[Zeng et~al.(2026{\natexlab{a}})Zeng, Song, Huang, Wang, Li, He, Wang,
  Li, and Lin]{p250520674}
Zeng, B., Song, S., Huang, S., Wang, Y., Li, H., He, Z., Wang, X., Li, Z., and
  Lin, Z.
\newblock {PonderLM: Pretraining Language Models to Ponder in Continuous
  Space}.
\newblock In
  \emph{\href{https://proceedings.iclr.cc/paper_files/paper/2026/hash/94572a66c6b0710c5263f15d8ef6b463-Abstract-Conference.html}{International
  Conference on Learning Representations}}, pp.\  91874--91893,
  2026{\natexlab{a}}.
\newblock \href{https://arxiv.org/abs/2505.20674v3}{arXiv:2505.20674v3}.

\bibitem[Zeng et~al.(2026{\natexlab{b}})Zeng, Wei, Yang, Li, Cao, Lin, and
  Luo]{p261213385}
Zeng, B., Wei, J., Yang, B., Li, Z., Cao, S., Lin, Z., and Luo, F.
\newblock {Scaling Looped Language Models: Regularization and Efficiency in
  Depth}.
\newblock \href{https://arxiv.org/abs/2612.13385v1}{arXiv:2612.13385v1},
  2026{\natexlab{b}}.

\bibitem[Zhang(2026)]{p260530757}
Zhang, H.
\newblock {Chain-of-Thought and Compressed Looped Transformers: A Memory-Budget
  Separation}.
\newblock \href{https://arxiv.org/abs/2605.30757v1}{arXiv:2605.30757v1}, 2026.

\bibitem[Zhang et~al.(2026)Zhang, Li, Chen, Zhuo, and Li]{p261034157}
Zhang, H., Li, Y., Chen, L., Zhuo, C., and Li, Z.
\newblock {LoopGR: Parameter-Efficient Scaling for Generative Recommendation
  via Recurrent Depth}.
\newblock \href{https://arxiv.org/abs/2610.34157v1}{arXiv:2610.34157v1}, 2026.

\bibitem[Zhang \& Chen(2026)Zhang and Chen]{p261121921}
Zhang, T. and Chen, F.
\newblock {Latent Fact Composition under Next-Token Training}.
\newblock \href{https://arxiv.org/abs/2611.21921v1}{arXiv:2611.21921v1}, 2026.

\bibitem[Zhao et~al.(2020)Zhao, Ni, Leung, Joty, Chng, and Ma]{zhao2020ust}
Zhao, Y., Ni, C., Leung, C.-C., Joty, S., Chng, E.~S., and Ma, B.
\newblock {Universal Speech Transformer}.
\newblock In
  \emph{\href{https://www.isca-archive.org/interspeech_2020/zhao20i_interspeech.html}{Interspeech
  2020}}, pp.\  5021--5025, 2020.

\bibitem[Zhao et~al.(2026)Zhao, Xu, Hu, Liu, Sun, and Yang]{p261016368}
Zhao, Z., Xu, Z., Hu, X., Liu, L., Sun, G., and Yang, D.
\newblock {LoopQuant: Accurate and Efficient Post-Training Quantization for
  Looped Transformers}.
\newblock \href{https://arxiv.org/abs/2610.16368v1}{arXiv:2610.16368v1}, 2026.

\bibitem[Zheng et~al.(2026)Zheng, Zhang, Yan, Cao, Zhang, Wang, Zhang, Lee,
  Kim, Yang, and Shen]{p261008830}
Zheng, P., Zhang, C., Yan, J., Cao, S., Zhang, J., Wang, X., Zhang, J., Lee,
  J., Kim, T.-H., Yang, Y., and Shen, H.~T.
\newblock {MoR-MLLM: Mixture of Recursions for Efficient Multimodal Large
  Language Models}.
\newblock \emph{\href{https://doi.org/10.1109/TMM.2026.3744102}{IEEE
  Transactions on Multimedia}}, 28:\penalty0 18101--18113, 2026.
\newblock \href{https://arxiv.org/abs/2610.08830v1}{arXiv:2610.08830v1}.

\bibitem[Zhou \& Lu(2026)Zhou and Lu]{p261025998}
Zhou, K. and Lu, P.
\newblock {Internalizing Chain-of-thought into Looped Transformers}.
\newblock \href{https://arxiv.org/abs/2610.25998v2}{arXiv:2610.25998v2}, 2026.

\bibitem[Zhou et~al.(2026{\natexlab{a}})Zhou, Yang, Wang, Li, and
  Jia]{p261125369}
Zhou, K., Yang, W., Wang, Z., Li, Y., and Jia, W.
\newblock {Fold the Loop: Decoding-Time KV Memory for Looped Vision-Language
  Models}.
\newblock \href{https://arxiv.org/abs/2611.25369v2}{arXiv:2611.25369v2},
  2026{\natexlab{a}}.

\bibitem[Zhou et~al.(2026{\natexlab{b}})Zhou, Zhang, Huang, Li, Chen, and
  Wang]{p261019768}
Zhou, P., Zhang, H., Huang, Y., Li, C., Chen, M., and Wang, Y.
\newblock {Learning to Compute Is Not Learning to Retain or Reuse in Looped
  Transformers}.
\newblock \href{https://arxiv.org/abs/2610.19768v1}{arXiv:2610.19768v1},
  2026{\natexlab{b}}.

\bibitem[Zhu et~al.(2025)Zhu, Wang, Hua, Zhang, Li, Que, Wei, Wen, Yin, Xing,
  Li, Shi, Ma, Li, Kergan, Smith, Qu, Hui, Wu, Min, Huang, Zhou, Ye, Liu, Yang,
  Shi, Lin, Zhao, Cai, Zhang, Huang, Bengio, and Eshraghian]{p251025741}
Zhu, R.-J., Wang, Z., Hua, K., Zhang, T., Li, Z., Que, H., Wei, B., Wen, Z.,
  Yin, F., Xing, H., Li, L., Shi, J., Ma, K., Li, S., Kergan, T., Smith, A.,
  Qu, X., Hui, M., Wu, B., Min, Q., Huang, H., Zhou, X., Ye, W., Liu, J., Yang,
  J., Shi, Y., Lin, C., Zhao, E., Cai, T., Zhang, G., Huang, W., Bengio, Y.,
  and Eshraghian, J.
\newblock {Scaling Latent Reasoning via Looped Language Models}.
\newblock \href{https://arxiv.org/abs/2510.25741v6}{arXiv:2510.25741v6}, 2025.

\bibitem[Zhuang et~al.(2026)Zhuang, Wang, Razzak, and Liu]{p260936636}
Zhuang, X., Wang, S., Razzak, I., and Liu, W.
\newblock {What Makes Recurrence Effective in Looped Language Models?}
\newblock \href{https://arxiv.org/abs/2609.36636v1}{arXiv:2609.36636v1}, 2026.

\end{thebibliography}
\end{document}